\documentclass[11pt,letterpaper]{article}
\usepackage[margin=1in]{geometry}
\usepackage[T1]{fontenc}
\usepackage{times}
\usepackage{microtype}
\usepackage{amsmath,amssymb,mathtools,mathrsfs,dsfont,bm}
\usepackage{graphicx}
\usepackage{xcolor}
\usepackage{booktabs,colortbl,threeparttable,tabularx}
\usepackage{siunitx}
\usepackage{subcaption}
\usepackage{etoc}
\usepackage{placeins}
\usepackage{tikz}
\usetikzlibrary{arrows.meta,calc,positioning,shapes,patterns}
\usepackage[authoryear,round]{natbib}
\usepackage{xurl}
\usepackage{hyperref}
\usepackage[capitalize,noabbrev]{cleveref}

\definecolor{linkblue}{HTML}{174E75}
\hypersetup{
  colorlinks=true,allcolors=linkblue,
  pdftitle={BeliefFlow: Continuous-Time BP-Structured Neural Decoding for LDPC Codes},
  pdfauthor={Alan J.X. Guo, Wenjia Fan, Wufei Huang, Leyao Xu}
}
\definecolor{vcblue}{HTML}{0072B2}   %
\definecolor{cvorange}{HTML}{D55E00} %
\definecolor{ink}{HTML}{25313C}
\definecolor{edgegray}{HTML}{B9C1C9}
\definecolor{channelgray}{HTML}{66727D}
\definecolor{panelbg}{HTML}{FFFFFF}
\definecolor{panelborder}{HTML}{DDE2E7}

\tikzset{
  panel/.style={
    draw=panelborder,
    fill=panelbg,
    rounded corners=2.2mm,
    line width=0.55pt
  },
  varnode/.style={
    circle,
    draw=ink,
    fill=white,
    line width=0.8pt,
    minimum size=6.2mm,
    inner sep=0pt,
    font=\large
  },
  operatornode/.style={
    rectangle,
    rounded corners=1.2mm,
    draw=ink,
    fill=white,
    line width=0.8pt,
    minimum width=7.5mm,
    minimum height=7.5mm,
    inner xsep=1mm,
    inner ysep=0.5mm,
    font=\footnotesize\sffamily
  },
  checknode/.style={
    rectangle,
    rounded corners=0.5pt,
    draw=ink,
    fill=white,
    line width=0.8pt,
    minimum size=6.0mm,
    inner sep=0pt,
    font=\large
  },
  tanneredge/.style={draw=edgegray,line width=0.65pt},
  crossedge/.style={
    preaction={draw=panelbg,line width=2.2pt},
    draw=edgegray,
    line width=0.65pt
  },
  msgvc/.style={
    -{Latex[length=2.1mm,width=1.45mm]},
    draw=vcblue,
    line width=1.15pt
  },
  msgcv/.style={
    -{Latex[length=2.1mm,width=1.45mm]},
    draw=cvorange,
    line width=1.15pt
  },
  msgvcfaint/.style={
    -{Latex[length=1.7mm,width=1.15mm]},
    draw=vcblue!38!panelbg,
    line width=0.72pt
  },
  msgcvfaint/.style={
    -{Latex[length=1.7mm,width=1.15mm]},
    draw=cvorange!38!panelbg,
    line width=0.72pt
  },
  msgvcselected/.style={
    msgvc
  },
  msgcvselected/.style={
    msgcv
  },
  tannervcfaint/.style={
    -{Latex[harpoon,length=1.7mm,width=1.15mm]},
    draw=vcblue!60!panelbg,
    line width=0.72pt
  },
  tannercvfaint/.style={
    -{Latex[harpoon,length=1.7mm,width=1.15mm]},
    draw=cvorange!60!panelbg,
    line width=0.72pt
  },
  tannervcselected/.style={
    -{Latex[harpoon,length=2.1mm,width=1.45mm]},
    draw=vcblue,
    line width=1.15pt
  },
  tannercvselected/.style={
    -{Latex[harpoon,length=2.1mm,width=1.45mm]},
    draw=cvorange,
    line width=1.15pt
  },
  tannerlabelvc/.style={
    font=\large,
    text=vcblue,
    fill=panelbg,
    inner sep=0.35pt
  },
  tannerlabelcv/.style={
    font=\large,
    text=cvorange,
    fill=panelbg,
    inner sep=0.35pt
  },
  channel/.style={
    -{Latex[length=1.9mm,width=1.35mm]},
    draw=black,
    line width=0.9pt
  },
  paneltitle/.style={font=\bfseries\large,text=ink},
  panellabel/.style={font=\bfseries\large,text=ink},
  smallnote/.style={font=\footnotesize,text=channelgray},
  formula/.style={
    draw=none,
    fill=none,
    inner sep=0pt,
    text=ink,
    font=\footnotesize
  }
}

\newcommand{\faintmessagepair}[2]{%
  \draw[tannercvfaint,transform canvas={yshift=1pt}]
    (#1) -- (#2);%
  \draw[tannervcfaint,transform canvas={yshift=-1pt}]
    (#2) -- (#1);%
}

\newcommand{\selectedmessagepair}[4]{%
  \draw[tannercvselected,transform canvas={yshift=1.4pt}]
    (#1) -- node[pos=0.8,sloped,above=0.4mm,tannerlabelcv]
    {$m_{#3\to #4}$} (#2);%
  \draw[tannervcselected,transform canvas={yshift=-1.4pt}]
    (#2) -- node[pos=0.2,sloped,above=-4 mm,tannerlabelvc]
    {$m_{#4\to #3}$} (#1);%
}

\title{\bfseries BeliefFlow: Continuous-Time BP-Structured\\
  Neural Decoding for LDPC Codes}
\author{
  Alan J.X. Guo$^{1,2,\dagger,*}$ \quad
  Wenjia Fan$^{1,\dagger}$ \quad
  Wufei Huang$^{1}$ \quad
  Leyao Xu$^{1}$ \\[0.5em]
  \small $^{1}$Center for Applied Mathematics, KL-AAGDM, Tianjin University, Tianjin 300072, China\\
  \small $^{2}$State Key Laboratory of Synthetic Biology, Tianjin University, Tianjin 300072, China\\[0.2em]
  \small\texttt{\{jiaxiang.guo, fanwenjia\}@tju.edu.cn}\\
  \small $^{\dagger}$Equal contribution. \qquad $^{*}$Corresponding author.
}
\date{}

\begin{document}

\maketitle

\begin{abstract}
Belief propagation (BP) decodes low-density parity-check (LDPC) codes through sparse local message passing.
Recent Transformer-based decoders achieve strong performance
using parity-aware attention without explicitly implementing BP's update rules.
This raises the question of whether strong performance can be achieved while
retaining BP's computational structure.
We introduce BeliefFlow, which evolves vector-valued Tanner-edge states in
continuous time using a shared neural vector field.
Its local operators combine attention-based aggregation over destination-excluded neighborhoods with gated,
element-wise box-plus operations.
Training uses duration-aware loss reweighting to emphasize difficult examples,
while randomized perturbations generate diverse retry trajectories at inference.
Across six LDPC codes, the 0.34M-parameter
decoder leads the comparison in 17 of 18 code/SNR settings,
based on reported $-\ln(\mathrm{BER})$ scores or lower bounds.
These results show that expressive local
updates and perturbation-based retries can deliver strong performance
within a BP-structured architecture.
\end{abstract}
\section{Introduction}
\label{sec:introduction}

Low-density parity-check (LDPC) codes combine sparse parity constraints with
scalable Tanner-graph inference. Belief propagation (BP) exploits this structure
and provides strong decoding performance at moderate complexity
\citep{gallager1962ldpc,kschischang2001factor,richardson2001design}. For
finite-length codes, however, cycles make incoming messages statistically
dependent, and a finite iteration budget may end before loopy BP reaches a
valid codeword.

Neural BP addresses these failures by unrolling BP into a differentiable
network and learning weights or corrections
\citep{nachmani2016learning,nachmani2018deep}.
Later work introduced neural
min-sum rules, hypernetworks, and graph neural decoders while retaining an
explicit message-passing graph
\citep{nachmani2019hypergraph,kwak2023boosting,cammerer2022gnn}.

Recently,
Transformer~\citep{vaswani2017attention} decoders have reported strong performance by using
the parity-check matrix mainly as a mask or conditioning signal while replacing BP
updates with generic learned interactions
\citep{choukroun2022ecct,choukroun2024foundation,park2025crossmpt,
lei2025consistency,helvits2026score}.

This contrast raises a question: \textit{does BP's computational structure limit learned decoding,
or can richer local operators improve its performance?} A single
model cannot settle this question universally. It can, however, test whether a
competitive decoder must abandon BP's computational skeleton. We approach this
test with \textbf{BeliefFlow}, which retains directed Tanner-edge states,
destination-excluded aggregation neighborhoods, and a BP-style check-neighborhood interaction while
learning richer vector-valued local updates.

BeliefFlow represents each check-to-variable state by a vector and models its
evolution with an ordinary differential equation (ODE). The learned vector field
first forms variable-to-check features by attention-weighted aggregation over
destination-excluded check neighbors. It then applies a gated, element-wise aggregation
over destination-excluded variable neighbors. A channel-conditioned readout maps the
terminal edge state to bit logits. The construction retains the BP graph prior
while replacing conventional scalar updates with learned vector operators.

The main contributions are:
\begin{itemize}
  \item A neural vector field is formulated on directed Tanner edges,
  with vector-valued messages and learned aggregation over BP's destination-excluded neighborhoods.
  \item A duration-aware loss reweighting scheme is proposed to emphasize
  difficult samples based on the cumulative time during
  which the parity-and-confidence test is not satisfied.
  \item A perturbation-based retry strategy is proposed using random node-feature assignments
  to generate diverse decoding trajectories without persistent Tanner-node
  identities.
  \item Across six LDPC codes, we evaluate decoding accuracy, solver choice,
  integration time, component ablations, and cross-code transfer against conventional and neural baselines.
\end{itemize}

Experiments suggest that
the 0.34M-parameter BeliefFlow decoder leads the comparison in 17 of 18 code/SNR settings by
reported $-\ln(\mathrm{BER})$ scores or lower bounds.
Zero-shot experiments further show that the learned local updates can transfer across code
lengths and rates without retraining, with performance varying across source-target code pairs.

\section{Related work}
\label{sec:related-work}

\subsection{BP-based LDPC decoding}

LDPC decoding is built on sparse Tanner-graph inference
\citep{gallager1962ldpc,tanner1981recursive,kschischang2001factor}. Classical
refinements preserve scalar log-likelihood messages while modifying the update
law or its dynamics: min-sum and its normalized or offset corrections trade
complexity against approximation error
\citep{fossorier1999reduced,chen2002density,chen2005reduced}, whereas layered,
serial, and residual schedules and successive relaxation accelerate or
stabilize convergence
\citep{hocevar2004layered,sharon2007serial,vilacasado2010ids,
hemati2006analog}. These methods improve a hand-specified BP/MS map rather than
learning the representation carried by each Tanner edge.

Continuous-time formulations also predate neural ODEs. Analog sum-product
circuits were studied by \citet{loeliger2001probability};
\citet{hemati2006analog} expressed LDPC BP/MS as first-order nonlinear
differential equations and related Euler discretization to successive
relaxation; and \citet{mostafa2016continuous} mapped LDPC BP to an untrained
continuous-time recurrent neural network whose connectivity is fixed by the
parity-check matrix.
Gradient-flow decoding instead evolves a codeword-domain state under a
parity-aware potential~\citep{wadayama2025gradient}.
In this work, BeliefFlow learns continuous-time dynamics for vector-valued Tanner-edge messages,
with element-wise box-plus interactions over check-node neighborhoods.

\subsection{Learning-based channel decoding}

Model-driven neural decoders learn within an iterative message-passing graph.
Weighted and recurrent BP learn edge or iteration corrections, including
parameter sharing and successive relaxation
\citep{nachmani2016learning,nachmani2018deep}; neural min-sum, hypernetwork,
pruning, and error-floor-oriented variants further improve accuracy or
implementation cost
\citep{lugosch2017noms,nachmani2019hypergraph,buchberger2021pruning,
kwak2023boosting}. General belief-propagation neural networks, protograph
decoders, and channel-decoding GNNs learn shared vector operators across graph
locations or codes
\citep{kuck2020bpnn,dai2021protograph,cammerer2022gnn,tian2023scalable}.
These methods organize inference as a finite sequence of discrete
message-passing steps.
In this work, BeliefFlow combines BP-structured message passing
with learned continuous-time dynamics.

A parallel line replaces explicit BP updates with more general code-aware
interactions. Syndrome-based networks and transformer decoders such as ECCT,
FECCT, CrossMPT, and EfficientMPT condition recurrent or attention
operators on parity structure
\citep{bennatan2018syndrome,choukroun2022ecct,choukroun2024foundation,
park2025crossmpt,park2026efficientmpt}. Diffusion and flow decoders instead
treat decoding as codeword-space denoising: DDECC performs iterative reverse
diffusion, Syndrome-Flow (ECCFM) learns a soft-syndrome-parameterized one-step
consistency map, and SB-ECC follows a parity-guided score-based
probability-flow ODE
\citep{choukroun2023denoising,lei2025consistency,helvits2026score}.
These methods use parity-check information to guide learned decoding
through syndrome features or parity-aware attention mechanisms,
but do not explicitly implement BP's message-update rules.

\section{Background}
\subsection{Problem statement}
Let $\mathscr{C}$ be a binary linear $(n,k)$ code with parity-check matrix
$H\in\{0,1\}^{m\times n}$. A message $\bm u\in\{0,1\}^{k}$ is encoded as a
codeword $\bm x\in\mathscr{C}$ satisfying $H\bm x=\bm 0$ over $\mathrm{GF}(2)$.
Binary phase-shift keying (BPSK) maps each coded bit to
$s_v=1-2x_v\in\{+1,-1\}$. Transmission over an additive white Gaussian noise
(AWGN) channel gives
\begin{equation}\textstyle
  \bm y=\bm s+\bm w,
  \qquad \bm w\sim\mathcal N(\bm 0,\sigma^2 I_n).
\end{equation}
When $\sigma^2$ is known, the channel log-likelihood ratio (LLR) is
\begin{equation}
  L_v=\log\frac{p(y_v\mid x_v=0)}{p(y_v\mid x_v=1)}
      =\frac{2y_v}{\sigma^2}.
\end{equation}
A decoder maps $\bm y$ to bit estimates
$\hat{\bm x}\in\{0,1\}^{n}$.
We say that a predicted codeword $\hat{\bm x}$ is parity-valid if it satisfies $H\hat{\bm x}=\bm0$
over $\mathrm{GF}(2)$, while it may not be the same as the true codeword.

\subsection{Belief propagation and its continuous-time analog}

The Tanner graph $\mathcal G=(\mathcal V,\mathcal C,\mathcal E)$ is bipartite,
with one variable node $v\in\mathcal V$ per column of $H$, one check node
$c\in\mathcal C$ per row, and $(c,v)\in\mathcal E$ if and only if $H_{cv}=1$.
We write $\mathcal N(v)$ and $\mathcal N(c)$ for the corresponding neighbor
sets. In flooding BP, check-to-variable messages are initialized to zero and
the two extrinsic updates are
\begin{equation}\textstyle
  m_{v\to c}^{(\ell+1)}
  =L_v+\sum_{c'\in\mathcal N(v)\setminus\{c\}}
      m_{c'\to v}^{(\ell)},\quad
  m_{c\to v}^{(\ell+1)}
  =2\operatorname{atanh}\!\left[
      \prod_{v'\in\mathcal N(c)\setminus\{v\}}
      \tanh\!\left({m_{v'\to c}^{(\ell+1)}}/{2}\right)
    \right].
  \label{eq:bp-c-v}
\end{equation}
After an iteration, the posterior LLR and hard decision are given by
\begin{equation}\textstyle
  L_v^{\mathrm{post}}
  =L_v+\sum_{c\in\mathcal N(v)}m_{c\to v},
  \qquad
  \hat x_v=\mathds 1\!\left[L_v^{\mathrm{post}}<0\right].
\end{equation}

Analog implementations of sum-product and MAP decoding were studied before
neural ODEs
\citep{hagenauer1999decoding,loeliger2001probability,moerz2000analog}.
\citet{hemati2006analog} and \citet{xiao2009comments} subsequently described asynchronous LDPC decoding by
first-order nonlinear dynamics and
extended the associated relaxation analysis.
In the LLR domain, a representative
continuous relaxation is
\begin{align}\textstyle
\tau_{v\to c}\frac{\mathrm{d} m_{v\to c}(t)}{\mathrm{d}t}
&\textstyle=\left[L_v+\sum_{c'\in\mathcal N(v)\setminus\{c\}}
  m_{c'\to v}(t)\right]-m_{v\to c}(t),\nonumber\\\textstyle
\tau_{c\to v}\frac{\mathrm{d}m_{c\to v}(t)}{\mathrm{d}t}
&\textstyle=2\operatorname{atanh}\!\left[
  \prod_{v'\in\mathcal N(c)\setminus\{v\}}
  \tanh\!\left({m_{v'\to c}(t)}/{2}\right)\right]-m_{c\to v}(t),
\label{eq:continuous-bp}
\end{align}
where the $\tau$ terms are positive time constants.

\section{BeliefFlow: continuous-time neural dynamics on Tanner edges}
BeliefFlow replaces each scalar check-to-variable message by a vector-valued
Tanner-edge state. Stacking directed states in a fixed edge order gives
\begin{equation}\label{eq:edge-message}\textstyle
  \bm M_{\mathcal C\to\mathcal V}(t)
  :=\left[\bm m_{c\to v}(t)^{\mathsf T}\right]_{(c,v)\in\mathcal E}
  \in\mathbb R^{|\mathcal E|\times d_m}.
\end{equation}
The raw channel observations $\bm{y}:=[y_v]_{v\in\mathcal{V}}\in\mathbb R^{n\times 1}$
are embedded independently at the variable nodes by a multi-layer perceptron (MLP)
\begin{equation}\label{eq:mapping}\textstyle
  \widetilde{\bm Y}
  :=\left[\tilde{\bm y}_v^{\mathsf T}\right]_{v\in\mathcal V}
  =\operatorname{MLP}_{\mathrm{map}}(\bm y)
  \in\mathbb R^{n\times d_m}.
\end{equation}
The dynamics are the following ODE:
\begin{equation}\label{eq:dynamics}
    \left\{
    \begin{aligned}
        &\textstyle\frac{\mathrm{d} \bm{M}_{\mathcal{C}\to \mathcal{V}}(t)}{\mathrm{d} t} = f_{\theta}(\bm{M}_{\mathcal{C}\to \mathcal{V}}(t); \widetilde{\bm{Y}})-\bm{M}_{\mathcal{C}\to \mathcal{V}}(t),\\
        &\textstyle\bm{M}_{\mathcal{C}\to \mathcal{V}}(0) = \bm{0},\quad t\in (0, T].
    \end{aligned}
    \right.
\end{equation}
Here $f_\theta$ is the shared neural update target defined in \cref{subsec:neural_message_propagation}; the ODE vector field is $f_\theta(\bm M;\widetilde{\bm Y})-\bm M$.
For each decoding attempt, the graph and random feature assignment are fixed and omitted from the notation.
The terminal
state is gathered at each variable node and demapped to an LLR-like logit,
\begin{equation}\label{eq:demap}\textstyle
  \hat L_v(T)=\operatorname{MLP}_{\mathrm{demap}}\!\left(
  \tilde{\bm y}_v+\sum_{c\in\mathcal N(v)}\bm m_{c\to v}(T)\right).
\end{equation}
The same readout applies at any time $t$.
Positive $\hat L_v(t)$ favors bit zero, and $\hat x_v(t)=\mathds1[\hat L_v(t)<0]$.

Applying forward Euler with a fixed step size $\Delta t$ to \cref{eq:dynamics} yields
\begin{equation}\label{eq:euler-relaxed}\textstyle
  \bm M_{\mathcal{C}\to \mathcal{V}}^{(\ell+1)}
  =(1-\Delta t)\bm M_{\mathcal{C}\to \mathcal{V}}^{(\ell)}+
  \Delta t f_\theta(\bm M_{\mathcal{C}\to \mathcal{V}}^{(\ell)};\widetilde{\bm Y}).
\end{equation}
For $0<\Delta t<1$, this corresponds to a relaxed residual update
toward the learned BP-structured update target.
The continuous-time formulation defines the learned message dynamics independently of
a particular numerical discretization~\citep{chen2018neuralode}.
This allows the integration horizon, step size, and solver to be varied while
keeping the learned parameters fixed.
The cumulative time spent failing the parity-and-confidence test
can also serve as a proxy for decoding difficulty, enabling loss
reweighting to emphasize harder training examples.

\subsection{BP-structured neural message-propagation function}\label{subsec:neural_message_propagation}

\begin{figure}[htb!]
    \centering
    \resizebox{\linewidth}{!}{%
    \begin{tikzpicture}[x=1cm,y=1cm,line cap=round,line join=round]
    \begin{scope}[yshift=6.7cm]
    \node[paneltitle,anchor=north,font=\bfseries\Large,text=ink] at (11.07,6.7)
    {Standard Belief Propagation Message Passing};
    \path[panel] (0,1.2) rectangle (7.29,6.);
    \path[panel] (7.39,1.2) rectangle (14.68,6.);
    \path[panel] (14.78,1.2) rectangle (22.08,6.);
    \begin{scope}[xshift=0.025cm] %
        \node[panellabel,anchor=north west] at (0.18,5.92) {(a)/(A)};
        \node[paneltitle,anchor=north] at (3.60,5.91) {Tanner graph};

        \node[font=\small,text=ink,yshift=-3.1cm] at (3.30,4.85)
        { \setlength{\arraycolsep}{3pt}
            \renewcommand{\arraystretch}{0.6}
            $H=\begin{bmatrix}
            1&1&1&0\\[0.2mm]
            1&1&0&1\\[0.2mm]
            0&1&1&1
        \end{bmatrix}$};

        \begin{scope}[yshift=0.6cm]
        \node[smallnote] at (0.90,4.32) {check nodes};
        \node[smallnote] at (6.25,4.72) {variable nodes};
        \node[checknode] (ca1) at (0.85,3.75) {$c_1$};
        \node[checknode] (ca2) at (0.85,2.95) {$c_2$};
        \node[checknode] (ca3) at (0.85,2.15) {$c_3$};

        \node[varnode] (va1) at (6.35,4.15) {$v_1$};
        \node[varnode] (va2) at (6.35,3.35) {$v_2$};
        \node[varnode] (va3) at (6.35,2.55) {$v_3$};
        \node[varnode] (va4) at (6.35,1.75) {$v_4$};

        \faintmessagepair{$(ca1.east)+(0.1,0.2)$}{$(va1.west)+(-0.1,0.1)$}
        \faintmessagepair{$(ca1.east)+(0.1,-0.2)$}{$(va3.west)+(-0.1,0.1)$}
        \faintmessagepair{$(ca2.east)+(0.1,0.2)$}{$(va1.west)+(-0.1,-0.1)$}
        \faintmessagepair{$(ca2.east)+(0.1,0.)$}{$(va2.west)+(-0.1,0.0)$}
        \faintmessagepair{$(ca2.east)+(0.1,-0.2)$}{$(va4.west)+(-0.1,0.1)$}
        \faintmessagepair{$(ca3.east)+(0.1,0.2)$}{$(va2.west)+(-0.1,-0.2)$}
        \faintmessagepair{$(ca3.east)+(0.1,-0.)$}{$(va3.west)+(-0.1,-0.1)$}
        \faintmessagepair{$(ca3.east)+(0.1,-0.2)$}{$(va4.west)+(-0.1,-0.1)$}
        \selectedmessagepair{$(ca1.east)+(0.1,0)$}{$(va2.west)+(-0.1,0.2)$}{c_1}{v_2}
        \end{scope}
    \end{scope}

    \begin{scope}[xshift=7.44cm]
        \node[panellabel,anchor=north west] at (0.18,5.92) {(b)};
        \node[paneltitle,anchor=north] at (3.60,5.91)
        {variable-to-check update};

        \node[formula,align=center,yshift=-2.6cm,font=\small] at (3.50,4.6) {$
        \begin{aligned}\textstyle
            {\color{vcblue} m_{v_2\to c_1}}
            &\textstyle= L_{v_2}+\sum_{c'\in \mathcal{N}(v_2)\setminus\{c_1\}}
            {\color{cvorange} m_{c'\to v_2}}\\[-0.mm]
            &\textstyle=L_{v_2}
            +{\color{cvorange} m_{c_2\to v_2}}
            +{\color{cvorange} m_{c_3\to v_2}}
        \end{aligned}
        $};

        \begin{scope}[yshift=1.1cm]
        \node[checknode] (bc2) at (0.95,3.6) {$c_2$};
        \node[checknode] (bc3) at (0.95,2.0) {$c_3$};
        \node[operatornode,align=center,font=\large] (add) at (3.0,2.8) {$+$};
        \node[varnode]   (bv2) at (4.2,2.8) {$v_2$};
        \node[checknode] (bc1) at (6.15,2.8) {$c_1$};

        \draw[msgcv] ($(bc2.east)+(0.1,0.0)$) -- ($(add.west)+(-0.1,0.1)$)
            node[pos=0.50,above=0.25mm,font=\small,text=cvorange, sloped]
            {$m_{c_2\to v_2}$};
        \draw[msgcv] ($(bc3.east)+(0.1,0.0)$) -- ($(add.west)+(-0.1,-0.1)$)
            node[pos=0.50,above=0.25mm,font=\small,text=cvorange, sloped]
            {$m_{c_3\to v_2}$};
        \draw[msgcv] ($(add.east)+(0.1,0.0)$) -- ($(bv2.west)+(-0.1,-0)$);
        \draw[msgvc] ($(bv2.east)+(0.1,0.0)$) -- ($(bc1.west)+(-0.1,0.0)$)
            node[pos=0.50,above=0.25mm,font=\small,text=vcblue,sloped]
            {$m_{v_2\to c_1}$};
        \draw[channel] (4.2,1.75) -- ($(bv2.south)+(0.,-0.1)$)
            node[pos=0.50,right=0.25mm,font=\small,text=black]
            {$+L_{v_2}$};
        \end{scope}

    \end{scope}

    \begin{scope}[xshift=14.855cm]
    \node[panellabel,anchor=north west] at (0.18,5.92) {(c)};
    \node[paneltitle,anchor=north] at (3.60,5.91)
        {check-to-variable update};

    \node[formula,align=center,yshift=-2.6cm,font=\footnotesize] at (3.60,4.6) {$
        \begin{aligned}
        {\color{cvorange}m_{c_1\to v_2}}
        &\!\textstyle =\! \boxplus_{v'\in\mathcal N(c_1)\setminus\{v_2\}}
        {\color{vcblue}m_{v'\to c_1}}\\
        &\!\textstyle = \!2\operatorname{atanh}\!\left(
        \tanh\!\left(\frac{\color{vcblue}m_{v_1\to c_1}}{2}\right)
        \tanh\!\left(\frac{\color{vcblue}m_{v_3\to c_1}}{2}\right)
        \right)
        \end{aligned}$};
    \begin{scope}[yshift=1.1cm]
        \node[varnode]   (cv1) at (0.95,3.6) {$v_1$};
        \node[varnode]   (cv3) at (0.95,2.0) {$v_3$};
        \node[operatornode,align=center,font=\large] (boxplus) at (3.0,2.8) {$\boxplus$};
        \node[checknode] (cc1) at (4.20,2.8) {$c_1$};
        \node[varnode]   (cv2) at (6.15,2.8) {$v_2$};

        \draw[msgvc] ($(cv1.east)+(0.1,0.0)$) -- ($(boxplus.west)+(-0.1,0.1)$)
        node[pos=0.50,above=0.25mm,font=\small,text=vcblue,sloped]
        {$m_{v_1\to c_1}$};
        \draw[msgvc] ($(cv3.east)+(0.1,0.0)$) -- ($(boxplus.west)+(-0.1,-0.1)$)
        node[pos=0.50,above=0.25mm,font=\small,text=vcblue,sloped]
        {$m_{v_3\to c_1}$};
        \draw[msgcv] ($(boxplus.east)+(0.1,0.0)$) -- ($(cc1.west)+(-0.1,-0)$);
        \draw[msgcv] ($(cc1.east)+(0.1,0.0)$) -- ($(cv2.west)+(-0.1,0.0)$)
        node[midway,above=-0.25mm,font=\small,text=cvorange,sloped]
        {$m_{c_1\to v_2}$};
    \end{scope}

    \end{scope}
    \end{scope}

    \begin{scope}[yshift=0.6cm]
    \node[paneltitle,anchor=north,font=\bfseries\Large,text=ink] at (11.07,7.3)
    {BP-structured Neural Message-Propagation Function
    $f_{\theta}(\bm{M}_{\mathcal{C}\to \mathcal{V}}(t); \widetilde{\bm{Y}})$};
    \path[panel] (0,0.2) rectangle (10.99,6.5);
    \path[panel] (11.09,0.2) rectangle (22.08,6.5);

    \begin{scope}[xshift=0.035cm]
    \node[panellabel,anchor=north west] at (0.18,6.42) {(B)};
    \node[paneltitle,anchor=north] at (5.5,6.42)
        {variable-to-check update};
    \begin{scope}[yshift=-3.1cm]
        \node[formula,align=center,font=\small] at (5.45,4.6) {$
        \begin{aligned}\textstyle
            {\color{vcblue} \tilde{\bm{m}}_{v_2\to c_1}}
            =&\, \textstyle \tilde{\bm{y}}_{v_2}\! +\! \mathrm{FC}([\mathrm{RP}(v_2);\mathrm{RP}(c_1)])\! +\! \sum_{c'\in \mathcal{N}(v_2)\setminus\{c_1\}} \alpha_{c_1,c'}{\color{cvorange}
            \bm{V}_{c'\to v_2}};
            \\
            {\color{vcblue} \bm{m}_{v_2\to c_1}} =&\, \textstyle {\color{vcblue} \tilde{\bm{m}}_{v_2\to c_1}}
            + \mathrm{FFN}({\color{vcblue} \tilde{\bm{m}}_{v_2\to c_1}});
            \\
            \alpha_{c_1,c'}
            =&\, \textstyle
            \operatorname{softmax}_{
                c'\in\mathcal N(v_2)\setminus\{c_1\}
            }
            \left\{
            {
                \bm Q_{c_1\to v_2}^{\mathsf T}
                \bm K_{c'\to v_2}
            }/
            {\sqrt{d_k}}
            \right\};\\
            \bm{Q}_{c\to v}=&\,\textstyle\bm W_Q\bm m_{c\to v},\quad
            \bm{K}_{c\to v}=\bm W_K\bm m_{c\to v}, \quad
            {\color{cvorange} \bm{V}_{c\to v}}\textstyle=\bm W_V {\color{cvorange} \bm m_{c\to v}}.
        \end{aligned}
        $};
    \end{scope}
    \begin{scope}[yshift=1.6cm]
    \node[checknode] (bc2) at (0.7,3.6) {$c_2$};
    \node[checknode] (bc3) at (0.7,2.0) {$c_3$};
    \node[operatornode,align=center] (stk) at (3.6,2.8)
    {$\mathrm{Attention}$ $\mathrm{Sum}$\\[-0.4mm]
        $\bm q=\bm m_{c_1\to v_2}$};
    \node[varnode]   (bv2) at (5.7,2.8) {$v_2$};
    \node[operatornode,align=center] (ffn) at (7.1,2.8) {$\mathrm{FFN}$};
    \node[operatornode,align=center,font=\large] (add1) at (8.3,2.8) {$+$};
    \node[checknode] (bc1) at (10.2,2.8) {$c_1$};

    \node (posv2) at (5.7,1.5)
    {\small$\tilde{\bm{y}}_{v_2}+ \mathrm{FC}([\mathrm{RP}(v_2);\mathrm{RP}(c_1)])$};

    \draw[msgcv] ($(bc2.east)+(0.1,0.0)$) -- ($(stk.west)+(-0.1,0.1)$)
        node[pos=0.50,above=0.25mm,font=\small,text=cvorange, sloped]
        {$\bm{m}_{c_2\to v_2}$};
    \draw[msgcv] ($(bc3.east)+(0.1,0.0)$) -- ($(stk.west)+(-0.1,-0.1)$)
        node[pos=0.50,above=0.25mm,font=\small,text=cvorange, sloped]
        {$\bm{m}_{c_3\to v_2}$};
    \draw[msgvc] ($(stk.east)+(0.1,0.0)$) -- ($(bv2.west)+(-0.1,0.0)$);
    \draw[msgvc] ($(bv2.east)+(0.1,0.0)$) -- ($(ffn.west)+(-0.1,0.0)$);

    \draw[msgvc] ($(bv2.east)+(0.3,0.0)$) -- ($(bv2.east)+(0.3,0.77)$)
    -- ($(add1.center)+(0.,0.77)$)
    node[pos=0.50,above=0.25mm,font=\small,text=vcblue,sloped]
        {$\tilde{\bm{m}}_{v_2\to c_1}$}
    -- ($(add1.north)+(0.,0.1)$);

    \draw[msgvc] ($(ffn.east)+(0.1,0.0)$) -- ($(add1.west)+(-0.1,0.0)$);

    \draw[msgvc] ($(add1.east)+(0.1,0.0)$) -- ($(bc1.west)+(-0.1,0.0)$)
        node[pos=0.50,above=0.25mm,font=\small,text=vcblue,sloped]
        {$\bm{m}_{v_2\to c_1}$};
    \draw[channel] (5.7,1.75) -- ($(bv2.south)+(0.,-0.1)$)
        node[pos=0.50,right=0.25mm,font=\small,text=black]
        {$+$};
    \end{scope}
    \end{scope}

    \begin{scope}[xshift=11.195cm]
    \node[panellabel,anchor=north west] at (0.18,6.42) {(C)};
    \node[paneltitle,anchor=north] at (5.5,6.42)
        {check-to-variable update};
    \begin{scope}[yshift=-3.1cm]
        \node[formula,align=center,font=\small] at (5.45,4.6) {$
        \begin{aligned}
        {\color{cvorange}\bm{m}_{c_1\to v_2}}
        &\textstyle=
        \mathop{\boxplus}_{v'\in\mathcal N(c_1)\setminus\{v_2\}}\left(
        {\color{vcblue}\widetilde{\bm{V}}_{v'\to c_1}}\right);\\
        \alpha'_{v_2,v}&\textstyle= 2\operatorname{sigmoid}
        \left({
            \bm Q_{v_2\to c_1}^{\mathsf T}
            \bm K_{v\to c_1}
            }
        \right);\\
        \bm{Q}_{v\to c}&\textstyle=\bm W'_Q\bm m_{v\to c},\quad
        \bm{K}_{v\to c} =\bm W'_K\bm m_{v\to c},\quad
        {\color{vcblue}\bm{V}_{v\to c}}=\bm W'_V{\color{vcblue}\bm m_{v\to c}}; \\
        {\color{vcblue} \widetilde{\bm{V}}_{v\to c}} &\textstyle=
        \operatorname{sgn}({\color{vcblue}\bm{V}_{v\to c}})\odot\max(|\alpha'_{v_2,v}{\color{vcblue}\bm{V}_{v\to c}}|-\beta,0)
        \end{aligned}$};
    \end{scope}
    \begin{scope}[yshift=1.6cm]
        \node[varnode]   (cv1) at (0.7,3.6) {$v_1$};
        \node[varnode]   (cv3) at (0.7,2.0) {$v_3$};
        \node[operatornode,align=center]  (gate1) at (3.5,3.6) {$\mathrm{sigmoid\, gate}$\\$\alpha'_{v_2,v_1}$};
        \node[operatornode,align=center]  (gate2) at (3.5,2.0) {$\mathrm{sigmoid\, gate}$\\$\alpha'_{v_2,v_3}$};
        \node[operatornode,align=center]  (offset1) at (5,3.6) {$\mathrm{offset}$\\$\beta$};
        \node[operatornode,align=center]  (offset2) at (5,2.0) {$\mathrm{offset}$\\$\beta$};
        \node (mv2c1) at (3.5,2.8) {\small$\bm{m}_{v_2\to c_1}$};
        \node[operatornode,align=center,font=\large] (boxplus1) at (7.2,2.8) {$\boxplus$};
        \node[checknode] (cc1) at (8.4,2.8) {$c_1$};
        \node[varnode]   (cv2) at (10.2,2.8) {$v_2$};

        \draw[msgvc] ($(cv1.east)+(0.1,0.0)$) -- ($(gate1.west)+(-0.1,0.)$)
        node[pos=0.50,above=0.25mm,font=\small,text=vcblue,sloped]
        {$\bm{m}_{v_1\to c_1}$};
        \draw[msgvc] ($(cv3.east)+(0.1,0.0)$) -- ($(gate2.west)+(-0.1,-0.)$)
        node[pos=0.50,above=0.25mm,font=\small,text=vcblue,sloped]
        {$\bm{m}_{v_3\to c_1}$};
        \draw[channel] ($(mv2c1.north)+(0.,-0.)$) -- ($(gate1.south)+(-0.,0.)$);
        \draw[channel] ($(mv2c1.south)+(0.,0.0)$) -- ($(gate2.north)+(-0.,0.)$);

        \draw[msgvc] ($(offset1.east)+(0.1,0.0)$) -- ($(boxplus1.west)+(-0.1,0.1)$)
        node[pos=0.50,above=0.25mm,font=\small,text=vcblue,sloped]
        {$\widetilde{\bm{V}}_{v_1\to c_1}$};
        \draw[msgvc] ($(offset2.east)+(0.1,0.0)$) -- ($(boxplus1.west)+(-0.1,-0.1)$)
        node[pos=0.50,below=0.25mm,font=\small,text=vcblue,sloped]
        {$\widetilde{\bm{V}}_{v_3\to c_1}$};
        \draw[msgcv] ($(boxplus1.east)+(0.1,0.0)$) -- ($(cc1.west)+(-0.1,-0.)$);

        \draw[msgcv] ($(cc1.east)+(0.1,0.0)$) -- ($(cv2.west)+(-0.1,0.0)$)
        node[midway,above=-0.25mm,font=\small,text=cvorange,sloped]
        {$\bm{m}_{c_1\to v_2}$};
    \end{scope}
    \end{scope}
    \end{scope}
    \end{tikzpicture}%
    }
\caption{
Standard BP (top) and BeliefFlow's neural update target $f_\theta(\bm{M}_{\mathcal C\to\mathcal V};\widetilde{\bm Y})$ (bottom).
Both stages aggregate over destination-excluded neighborhoods,
with attention and gates conditioned on the destination edge.
RP denotes random node-feature assignments from either frozen or learnable banks.
The bottom-right output is an update target, rather than the integrated state at the next step.}
\label{fig:neural_continuous_time_message_propagation}
\vspace{-0.5em}
\end{figure}
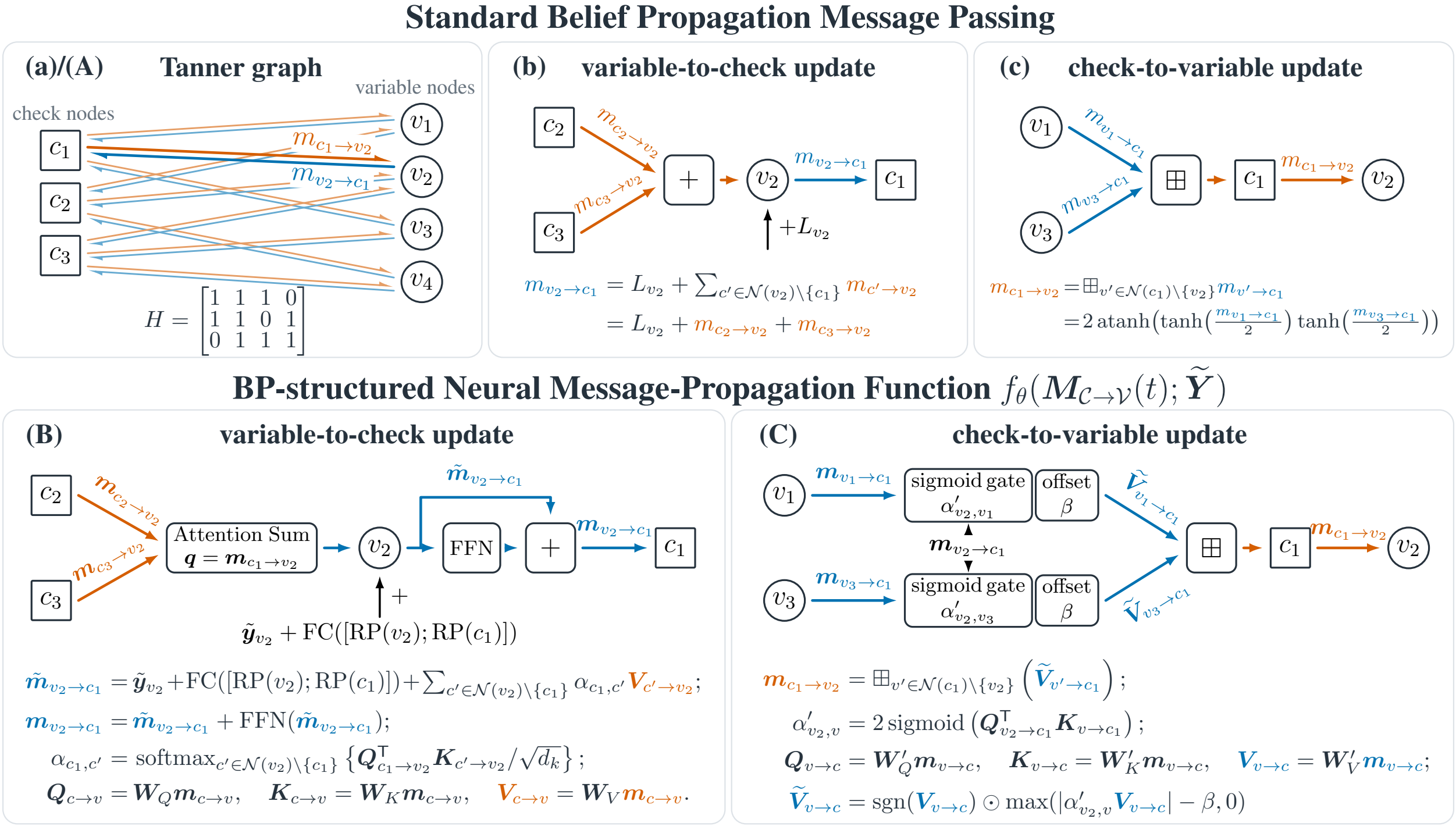

The BP-structured message-propagation function
$f_{\theta}(\bm{M}_{\mathcal C\to\mathcal V}(t);\widetilde{\bm Y})$
is illustrated alongside standard BP in \cref{fig:neural_continuous_time_message_propagation}.
It retains BP's directed edge states and destination-excluded aggregation
neighborhoods, while replacing scalar updates with attention-based
vector aggregation and gated box-plus interactions.

For an edge $e=(c,v)$, the aggregation neighborhoods exclude the destination incidence:
\begin{equation}\textstyle
\mathcal E_v(e)=\{(c',v)\in\mathcal E:c'\ne c\},\qquad
\mathcal E_c(e)=\{(c,v')\in\mathcal E:v'\ne v\}.
\end{equation}
The variable-to-check stage replaces the unweighted sum in \cref{eq:bp-c-v} with sparse multi-head attention~\citep{vaswani2017attention}.
For destination $(c,v)$, the query comes from $\bm m_{c\to v}$; keys and values come from $\mathcal E_v(e)$.
The aggregated values are added to the channel embedding and
an edge feature derived from the node features at both endpoints.
A residual feed-forward network (FFN) then produces the intermediate
variable-to-check feature $\bm m_{v\to c}$.

The check-to-variable stage aggregates transformed variable-to-check features over $\mathcal E_c(e)$.
Each input receives an independent sigmoid gate conditioned on the destination query.
Unlike softmax weights, these gates do not impose a sum-to-one constraint.
The gated inputs are combined element-wise using box-plus operator
\begin{equation}\textstyle
x\boxplus y
 =2\operatorname{atanh}\!\left[\tanh(x/2)\tanh(y/2)\right]
 =\operatorname{sgn}(x)\operatorname{sgn}(y)\min(|x|,|y|)
 +\log\frac{1+e^{-|x+y|}}{1+e^{-|x-y|}}.
\end{equation}
After gating, a learnable scalar offset $\beta$ is subtracted
from the absolute value of each component, with negative
results clipped to zero, as shown in
\cref{fig:neural_continuous_time_message_propagation}.
Normalization and numerical implementation details are provided
in \cref{app:implementation}.
This construction retains a BP-structured message propagation mechanism while
allowing learned feature transformations.

\subsection{Random feature perturbations}
Loops in finite-length Tanner graphs can induce correlated BP
messages~\citep{kschischang2001factor,xiao2004graph}.
BeliefFlow uses random feature perturbations (RP) to vary its learned
dynamics across decoding attempts.
Separate variable-node and check-node feature banks are initialized
with independent standard-normal entries.
During both training and inference, feature vectors are sampled
without replacement from the respective banks for each sample
and decoding attempt.
The resulting node-feature assignments remain fixed throughout
integration.
A linear projection maps the concatenated endpoint features to an
edge contribution added alongside $\tilde{\bm y}_v$.
We evaluate frozen and learnable variants of this perturbation mapping.
The frozen variant retains the initial bank and projection parameters,
whereas the learnable variant optimizes both jointly with the decoder.
At inference, both variants keep these parameters fixed and resample
only the node-feature assignments.
The frozen variant is the default, motivated by its generally stronger
zero-shot cross-code performance in \cref{sec:generalization}.

The single-attempt ablation does not show a consistent benefit from adding a feature bank alone.
Both frozen and learnable banks improve the reported results when combined with retries.
We therefore interpret the perturbations primarily as a source of retry diversity, rather than evidence of learned cycle suppression.
Perturbation-based BP decoders also vary decoding trajectories to mitigate failures~\citep{varnica2007augmented,leducprimeau2012dithered,lee2020multi,gao2022noise}.
Here, feature reassignment perturbs the neural update target without changing the channel observation or model parameters.
The retry ablation in \cref{subsec:ablation} evaluates this combined inference mechanism.

\section{Training and decoding procedures}
\subsection{Capped-horizon training and trajectory statistics}
We integrate BeliefFlow with the differentiable solvers in \texttt{torchdiffeq}~\citep{chen2018neuralode,chen2021eventfn}.
Let $T$ denote the maximum integration horizon and let $\bm M_i(t)$ denote sample $i$'s message state.
Using the readout in \cref{eq:demap} at time $t$, define the acceptance indicator
\begin{equation}\label{eq:pcs}\textstyle
A_i(t)=\mathds1\!\left[
\min_v|\hat L_{iv}(t)|>\gamma_{\mathrm{conf}}\ \text{and}\ H\hat{\bm x}_i(t)=\bm0
\right],\qquad
\gamma_{\mathrm{conf}}=\log\frac{0.5+\delta}{0.5-\delta},
\end{equation}
where $0<\delta<0.5$ specifies the minimum required deviation
of the sigmoid outputs from $0.5$.

During training, the trajectory and its accumulated statistics satisfy
  \begin{equation}\label{augmented-dynamic}
    \left\{
    \begin{aligned}
        &\textstyle\frac{\mathrm{d} \bm{M}_{i}(t)}{\mathrm{d} t}
        = f_{\theta}(\bm{M}_{i}(t);
        \widetilde{\bm{Y}}_i)-\bm{M}_{i}(t), \\
        &\textstyle
        \frac{\mathrm{d} D_i(t)}{\mathrm{d} t} = 1-A_i(t), \quad
        \frac{\mathrm{d} E_i(t )}{\mathrm{d} t} = \frac{1}{|\mathcal E|d_m}\left\|\frac{\mathrm{d} \bm{M}_{i}(t)}{\mathrm{d} t}\right\|_F^2, \\
        &\textstyle \bm{M}_{i}(0) = \bm{0}, \quad D_i(0) = 0, \quad E_i(0) = 0,
    \end{aligned}\qquad 0\le t<T .
    \right.
\end{equation}
At the training horizon $T$, the accumulated statistics are
  \begin{equation}\textstyle
    D_i(T)=\int_0^T [1-A_i(t)]\,\mathrm{d}t,\qquad
    E_i(T)=\frac{1}{|\mathcal E|d_m}\int_0^{T}
    \left\|\frac{\mathrm{d}\bm M_i(t)}{\mathrm{d}t}\right\|_F^2
    \,\mathrm{d}t.
  \end{equation}

\subsection{Duration-aware loss reweighting}
Easy received words can dominate an unweighted training objective at high SNR.
The accumulated duration $D_i(T)$ serves as a difficulty proxy,
with the following override for incorrectly decoded training words:
\begin{equation}
d_i=\begin{cases}
D_i(T),&\hat{\bm x}_i(T)=\bm x_i,\\
T,&\hat{\bm x}_i(T)\ne\bm x_i.
\end{cases}
\end{equation}
For a batch of size $B$, the exponential moving average (EMA) is recorded
\begin{equation}\label{eq:ema}\textstyle
\bar d_k=\rho\bar d_{k-1}+(1-\rho)\frac1B\sum_{i=1}^B d_i,
\qquad 0\le\rho<1.
\end{equation}
Because positive $\hat L$ favors bit zero, the bit-one logit supplied to binary cross-entropy is $-\hat L$.
Writing $\mathrm{BCE}_{\mathrm{logits}}$ for binary cross-entropy averaged over bits, the training objective is
\begin{equation}\label{eq:totalloss}\textstyle
\mathcal L=\frac1B\sum_{i=1}^B\left[
\frac{d_i}{\bar d_k+\epsilon}\,
\mathrm{BCE}_{\mathrm{logits}}\!\left(-\hat{\bm L}_i(T),\bm x_i\right)
+\lambda\frac{E_i(T)}{T}\right],
\end{equation}
where the first term reweights the prediction loss and the second penalizes
the mean squared message velocity over the training
horizon~\citep{finlay2020regularization}.

\subsection{Retry-based decoding}
At inference, each trajectory is frozen once its readout satisfies
the parity-and-confidence test in \cref{eq:pcs}.
If the initial attempt times out, the decoder launches
$N_{\mathrm{retry}}$ candidates in parallel.
Each candidate starts from zero messages with a newly sampled
assignment of bank features.
Shared integration stops when at least $K$ candidates are accepted
or the maximum horizon is reached.
The final prediction is obtained by bitwise majority voting
over all accepted retry candidates.
If none are accepted, all retry candidates vote using their
predictions at the integration horizon.

\section{Experiments}
\subsection{Experimental setup}
The main experiments cover the six LDPC codes listed in \cref{tab:main_comparison}.
Uniformly sampled information vectors are encoded, BPSK-modulated,
and transmitted over AWGN channels.
To prevent identical messages from
appearing in both partitions of training and testing sets,
each message is assigned
to one of seven buckets using its deterministic hash modulo $7$.
Bucket $0$ is used for testing and the remaining buckets for training.
Preliminary results on longer codes are provided in \cref{app:long-code}.

The default hyperparameters are set as follows: dimension of the message features $d_m=128$,
number of attention heads $h=8$, and the kinetic-energy regularization weight $\lambda=1$ from \cref{eq:totalloss}.
Each random feature bank contains $N_{\mathrm{bank}}=128$ entries, supporting
feature assignments for the code sizes evaluated in \cref{sec:generalization}.

\textbf{Training.}
All training trajectories are integrated with
RK4 up to $T_{\mathrm{train}}=5$ using a step size of
$\Delta t=0.1$, corresponding to $50$ integration steps.
Samples are generated over AWGN channels
with SNRs sampled uniformly from $\{2,3,4,5,6,7\}\,\mathrm{dB}$.
Samples whose preliminary hard decisions pass the parity checks are excluded from training.
Training uses $800$ epochs, each with $100\times 256$ samples.

\textbf{Testing.}
Default testing uses a maximum horizon $T_{\mathrm{test}}=20$. It uses RK4 solver with step size $\Delta t=0.1$,
giving at most $200$ integration steps per attempt.
After a timed-out
initial attempt, BeliefFlow evaluates at most $N_{\mathrm{retry}}=256$ random
feature assignments, with candidate-count stopping threshold $K=20$.
For most of the experimental settings, we report the negative natural logarithm
of the bit error rate (BER): $-\ln(\mathrm{BER})$, where higher values indicate
better decoding performance.
It is calculated by collecting $100$ frame errors or
processing $10^8$ codewords, whichever occurs first.

\subsection{Comparative experiments}\label{subsec:comparative}
We compare BeliefFlow with flooding BP as a conventional baseline and SR-MS-LLR as
a successive-relaxation approximation to classical
continuous-time min-sum decoding \citep{hemati2006analog,xiao2009comments}.
AR-BP represents neural BP \citep{nachmani2021autoregressive},
while SB-ECC, a score-based decoder, serves as a state-of-the-art (SOTA) neural decoding baseline \citep{helvits2026score}.

We evaluate BP and SR-MS-LLR using our
implementations. BP uses at most $200$ iterations with parity-based early
stopping. SR-MS-LLR follows \citet{xiao2009comments}, with relaxation factor
$\beta=0.5$ and at most $200$ flooding iterations.
The AR-BP and SB-ECC entries are taken from the cited papers;
pretrained weights were unavailable for our evaluation.
We also trained SB-ECC using the authors' implementation with
the default $6$-layered Transformer blocks and evaluated it with
$34$ decoding steps. Its performance was comparable to or slightly
worse than the published results with $10$ decoding steps.
We therefore retain the published SB-ECC values in the main table.

\begin{table}[htb!]
  \centering
  \begin{threeparttable}
  \caption{
  Comparison with existing methods in terms of $-\ln(\mathrm{BER})$ at
  $E_b/N_0\in\{4,5,6\}\,\mathrm{dB}$. Higher values indicate better
  decoding performance.
  Bold and underlined entries indicate the largest and second-largest displayed scores or bounds.}
  \label{tab:main_comparison}
  \small
  \setlength{\tabcolsep}{2pt}
  \renewcommand{\arraystretch}{0.98}
    \begin{tabular}{r*{15}{c}}
      \toprule
      & \multicolumn{6}{c}{Conventional decoders}
      & \multicolumn{9}{c}{Neural decoders} \\
      \cmidrule(lr){2-7}\cmidrule(lr){8-16}
      & \multicolumn{3}{c}{BP}
      & \multicolumn{3}{c}{SR-MS-LLR}
      & \multicolumn{3}{c}{AR-BP}
      & \multicolumn{3}{c}{SB-ECC}
      & \multicolumn{3}{c}{\textbf{BeliefFlow}} \\
      \cmidrule(lr){2-4}\cmidrule(lr){5-7}
      \cmidrule(lr){8-10}\cmidrule(lr){11-13}
      \cmidrule(lr){14-16}
      Code($n,k$)
      & 4 & 5 & 6
      & 4 & 5 & 6
      & 4 & 5 & 6
      & 4 & 5 & 6
      & 4 & 5 & 6
      \\
      \midrule
      LDPC$(49,24)$
      & 6.23 & 9.11 & 12.56
      & 6.35 & 8.99 & 12.03
      & 6.58 & 9.39 & 12.39
      & \underbar{7.74} & \underbar{10.88} & \textbf{14.63}
      & \textbf{8.11} & \textbf{11.19} & \underbar{14.54} \\
      LDPC$(121,60)$
      & 5.83 & 9.57 & 14.64
      & 6.03 & 9.87 & 15.39
      & {5.22}& {8.31} & {13.07}
      & \underbar{6.33} & \underbar{10.38} & \underbar{16.38}
      & \textbf{8.24} & \textbf{13.10} & \textbf{20.82} \\
      LDPC$(121,70)$
      & 7.27 & 11.44 & 17.72
      & 7.59 & 12.22 & 17.87
      & {6.45} & {10.01} & {14.77}
      & \underbar{7.75} & \underbar{12.69} & \underbar{19.24}
      & \textbf{9.39} & \textbf{14.24} & \textbf{19.32}      \\
      LDPC$(121,80)$
      & 8.13 & 12.86 & 18.23
      & 8.54 & 12.88 & 18.82
      & {7.22} & {11.03} & {15.90}
      & \underbar{8.84} & \underbar{14.02} & \underbar{20.42}
      & \textbf{10.03} & \textbf{15.19} & $\geq\!\textrm{\textbf{22.12}}^{\dagger}$ \\
      MacKay$(96,48)$
      & 8.52 & 11.90 & 15.49
      & 8.80 & 12.28 & 15.80
      & {7.43} & {10.65} & {14.65}
      & \underbar{8.97} & \underbar{12.82} & \underbar{16.25}
      & \textbf{10.20} & \textbf{13.33} & \textbf{16.34} \\
      CCSDS$(128,64)$
      & 8.28 & 13.23 & 19.17
      & \underbar{9.14} & \underbar{14.17} & \underbar{19.84}
      & {7.25} & {10.99} & {16.36}
      & 8.60 & 13.43 & 19.20
      & \textbf{10.77} & \textbf{16.28}  &$\geq\!\textrm{\textbf{22.18}}^{\dagger}$\\
      \bottomrule
    \end{tabular}%
      \begin{tablenotes}[flushleft]
        \footnotesize
        \item[$\dagger$] No bit errors were observed over
        $1.0\times10^{8}$ decoded codewords.
        Assuming independent bit errors, the reported value is
        the one-sided $95\%$ lower confidence bound on
        $-\ln(\mathrm{BER})$, as derived in \cref{app:zero-error-bound}.

      \end{tablenotes}
    \end{threeparttable}
\end{table}

As suggested in~\cref{tab:main_comparison}, BeliefFlow has reported higher scores or bounds
than the listed baselines in 17 of 18 settings.
At $6\,\mathrm{dB}$ on LDPC$(49,24)$, its score is $14.54$, slightly inferior to SB-ECC's $14.63$.

\subsection{Ablation study and hyperparameter tuning}\label{subsec:ablation}

\subsubsection{Effect of perturbations and retry decoding}
\Cref{tab:ablation-rpe} separates feature-bank choice from retry decoding.
No bank, F-bank, and L-bank use one attempt, with no bank, a frozen bank, and a learnable bank, respectively.
BF-F and BF-L add retries with the frozen-bank and learnable-bank variants.
BF-F is the default decoder.

Retries improve every reported BF-F/F-bank and BF-L/L-bank comparison.
Adding a frozen or learnable bank without retries has mixed effects relative to No bank,
with degradation in most settings.
Thus, the bank's main observed benefit arises in combination with retries,
rather than from a uniform single-attempt improvement.
Frozen and learnable banks yield broadly comparable performance with/without retries.
CCSDS$(128,64)$ is an exception: BF-L exceeds BF-F by $0.59$ and $1.17$ at $4$ and $5\,\mathrm{dB}$,
respectively.
However, the cross-code comparison in \cref{sec:generalization} favors the frozen bank in most
available transfer settings, motivating our default choice.
The single-attempt variants already exceed the reported
SB-ECC scores in several settings.
These results demonstrate competitive decoding performance
without retries, with retries providing further gains.

\begin{table}[htb!]
  \centering
  \begin{minipage}[t]{1\linewidth}
  \caption{Ablation study of random feature perturbations and retry decoding.
  $-\ln(\mathrm{BER})$ is reported.}\label{tab:ablation-rpe}
  \small
  \setlength{\tabcolsep}{3 pt}
  \renewcommand{\arraystretch}{0.95}
  \resizebox{1\linewidth}{!}{
  \begin{tabular}{rcccccccccc|cccc}
    \toprule
    & \multicolumn{2}{c}{SR-MS-LLR}
    & \multicolumn{2}{c}{SB-ECC}
    & \multicolumn{2}{c}{No bank}
    & \multicolumn{2}{c}{F-bank}
    & \multicolumn{2}{c}{L-bank}
    & \multicolumn{2}{c}{BF-F}
    & \multicolumn{2}{c}{BF-L}
    \\
    \cmidrule(lr){2-3}
    \cmidrule(lr){4-5}
    \cmidrule(lr){6-7}
    \cmidrule(lr){8-9}
    \cmidrule(lr){10-11}
    \cmidrule(lr){12-13}
    \cmidrule(lr){14-15}
    Code$(n,k)$& 4 & 5
    & 4 & 5
    & 4 & 5
    & 4 & 5
    & 4 & 5
    & 4 & 5
    & 4 & 5 \\
    \midrule

    LDPC$(49,24)$
      & 6.35 & 8.99
      & \textbf{7.74} & \textbf{10.88}
      & 7.33 & 10.25
      & {7.39} & {10.32}
      & 7.29 & 10.08
      & 8.11 & 11.19
      & 8.05 & 11.01\\

    LDPC$(121,60)$
      & 6.03 & 9.87
      & {6.33} & {10.38}
      & \textbf{6.47} & \textbf{10.70}
      & 5.83 & 9.42
      & 6.13 & 10.01
      & 8.24 & 13.10
      & 7.65 & 12.29\\

    LDPC$(121,70)$
      & 7.59 & 12.22
      & \textbf{7.75} & \textbf{12.69}
      & 7.68 & 12.52
      & 7.70 & 12.12
      & 7.64 & 12.06
      & 9.39 & 14.24
      & 9.42 & 14.38\\

    LDPC$(121,80)$
      & 8.54 & 12.88
      & 8.84 & 14.02
      & \textbf{9.32} & \textbf{14.30}
      & 8.84 & 13.50
      & 8.89 & 13.65
      & 10.03 & 15.19
      & 10.10 & 15.43 \\

    MacKay$(96,48)$
      & 8.80 & 12.28
      & 8.97 & 12.82
      & \textbf{9.59} & 12.92
      & 9.29 & 12.81
      & 9.36 & \textbf{13.00}
      & 10.20 & 13.33
      & 10.20 & 13.37\\

    CCSDS$(128,64)$
      & 9.14 & 14.17
      & 8.60 & 13.43
      & \textbf{9.47} & \textbf{15.09}
      & 8.70 & 13.40
      & 9.02 & 13.52
      & 10.77 & 16.28
      & 11.36 & 17.45\\
    \bottomrule
  \end{tabular}}
\end{minipage}
\vspace{0. in}
\end{table}

\subsubsection{Effect of duration-aware loss reweighting}
\begin{table}[htbp!]
    \definecolor{heathigh}{HTML}{D55E00}
  \definecolor{heatlow}{HTML}{0072B2}
  \newcommand{\relheat}[2]{%
    \pgfmathsetmacro{\relscore}{#1/#2}%
    \pgfmathtruncatemacro{\heatpct}{min(80,round(250*abs(\relscore-1)))}%
    \ifdim\relscore pt<1pt
      \edef\heatcolor{heatlow!\heatpct!white}%
    \else
      \edef\heatcolor{heathigh!\heatpct!white}%
    \fi
    \expandafter\cellcolor\expandafter{\heatcolor}%
      #1%
  }
  \centering
  \small
  \begin{threeparttable}
  \caption{Ablation study of DLR.
  Results are reported as $-\ln(\mathrm{BER})$.
  Cell colors indicate relative differences between
  training without/with DLR.}
    \label{tab:ablation-ctr}
    \setlength{\tabcolsep}{6pt}
    \begin{tabular}{rcccccc}
      \toprule
      & \multicolumn{3}{c}{without DLR}
      & \multicolumn{3}{c}{with DLR} \\
      \cmidrule(lr){2-4}\cmidrule(lr){5-7}
      Code$(n,k)$ & 4 & 5 & 6 & 4 & 5 & 6 \\
      \midrule
      LDPC$(49,24)$   & \relheat{8.10}{8.11}  & \relheat{10.78}{11.19} & \relheat{13.93}{14.54} & 8.11  & 11.19 & 14.54\\
      LDPC$(121,60)$  & \relheat{7.80}{8.24}  & \relheat{12.51}{13.10} & \relheat{18.89}{20.82} &  8.24 & 13.10 & 20.82 \\
      LDPC$(121,70)$  & \relheat{9.14}{9.39}  & \relheat{14.06}{14.24}  & \relheat{18.86}{19.32} &  9.39 & 14.24 & 19.32\\
      LDPC$(121,80)$  & \relheat{9.95}{10.03} &  \relheat{14.58}{15.19} & \relheat{21.42}{22.12} &  10.03 & 15.19 & $\geq\!\textrm{{22.12}}^{\dagger}$\\
      MacKay$(96,48)$ & \relheat{10.12}{10.20} & \relheat{12.63}{13.33} & \relheat{15.18}{16.34}  & 10.20 & 13.33 & 16.34\\
      CCSDS$(128,64)$ & \relheat{11.18}{10.77} & \relheat{17.20}{16.28} & $\geq\!\textrm{{22.18}}^{\dagger}$ & 10.77 & 16.28 & $\geq\!\textrm{{22.18}}^{\dagger}$\\
      \bottomrule
    \end{tabular}
    \begin{tablenotes}[flushleft]
        \footnotesize
        \item[$\dagger$] No errors were observed.
        $95\%$ lower confidence bound is reported.
      \end{tablenotes}
    \end{threeparttable}
\end{table}

Duration-aware loss reweighting (DLR) emphasizes difficult training
words to address the imbalance between easy and difficult examples.
As shown in \cref{tab:ablation-ctr}, DLR improves the reported
scores or lower bounds for five of the six codes across
$E_b/N_0\in\{4,5,6\}\,\mathrm{dB}$, with the largest gains at
$6\,\mathrm{dB}$.
For example, on LDPC$(121,60)$, the gain in $-\ln(\mathrm{BER})$
increases from $0.44$ at $4\,\mathrm{dB}$ to $1.93$ at $6\,\mathrm{dB}$.
This trend is consistent with the motivation for DLR:
increasing the relative contribution of difficult training
examples when easy examples become more prevalent at higher SNRs.
For CCSDS $(128,64)$, DLR yields lower scores at $4$ and $5\,\mathrm{dB}$,
while both variants record zero errors at $6\,\mathrm{dB}$.

\subsubsection{Solver sensitivity}

Using the same RK4-trained weights for each code, we test the decoders with
Euler, RK4~\citep{hairer1993solving}, and
DOPRI5~\citep{dormand1980family} at
$E_b/N_0\in\{4,5\}\,\mathrm{dB}$ in \cref{tab:solver-comparison}.
Euler achieves scores comparable to RK4 with fewer
function evaluations as in \cref{tab:solver-nfe}, while DOPRI5
yields lower scores in several settings despite requiring
more evaluations.
These results demonstrate the flexibility to switch from RK4
to Euler at inference while maintaining decoding performance.

\Cref{tab:solver-nfe} reports the average number of function evaluations (NFE) per decoding attempt.
RK4 uses four evaluations per step; DOPRI5's cost depends on adaptive step acceptance and initialization.
The mean of the per-setting NFE ratios relative to Euler is approximately $3.19$ for RK4 and $8.30$ for DOPRI5.
RK4 takes fewer steps on average, but incurs more function evaluations than Euler.

\begin{table}[htb!]
  \definecolor{heathigh}{HTML}{D55E00}
  \definecolor{heatlow}{HTML}{0072B2}
  \newcommand{\relheat}[2]{%
    \pgfmathsetmacro{\relscore}{#1/#2}%
    \pgfmathtruncatemacro{\heatpct}{min(80,round(250*abs(\relscore-1)))}%
    \ifdim\relscore pt<1pt
      \edef\heatcolor{heatlow!\heatpct!white}%
    \else
      \edef\heatcolor{heathigh!\heatpct!white}%
    \fi
    \expandafter\cellcolor\expandafter{\heatcolor}%
      #1%
  }
  \newcommand{\diagheat}[1]{\cellcolor{white}\textbf{#1}}
    \centering
    \begin{minipage}[t]{0.48\textwidth}
    \captionsetup{justification=raggedright}
      \centering
      \caption{Comparison of ODE solvers in terms of
      $-\ln(\mathrm{BER})$ at
      $E_b/N_0\in\{4,5\}\,\mathrm{dB}$.
      Cell colors indicate relative differences to the default (RK4).}\label{tab:solver-comparison}
      \setlength{\tabcolsep}{1.7pt}
      \resizebox{\linewidth}{!}{%
      \begin{tabular}{r*{6}{c}}
        \toprule
        & \multicolumn{2}{c}{Euler}
        & \multicolumn{2}{c}{RK4}
        & \multicolumn{2}{c}{DOPRI5} \\
        \cmidrule(lr){2-3}
        \cmidrule(lr){4-5}
        \cmidrule(lr){6-7}
        Code$(n,k)$
        & 4 & 5
        & 4 & 5
        & 4 & 5 \\
        \midrule
        LDPC$(49,24)$
        & \relheat{8.14}{8.11} & \relheat{10.98}{11.19}
        & \relheat{8.11}{8.11} & \relheat{11.19}{11.19}
        & \relheat{7.88}{8.11} & \relheat{10.53}{11.19} \\
        LDPC$(121,60)$
        & \relheat{7.96}{8.24} & \relheat{12.93}{13.10}
        & \relheat{8.24}{8.24} & \relheat{13.10}{13.10}
        & \relheat{8.26}{8.24} & \relheat{12.90}{13.10}      \\
        LDPC$(121,70)$
        & \relheat{9.25}{9.39} & \relheat{14.26}{14.24}
        & \relheat{9.39}{9.39} & \relheat{14.24}{14.24}
        & \relheat{9.46}{9.39} & \relheat{13.98}{14.24} \\
        LDPC$(121,80)$
        & \relheat{10.02}{10.03} & \relheat{15.03}{15.19}
        & \relheat{10.03}{10.03} & \relheat{15.19}{15.19}
        & \relheat{9.71}{10.03}  & \relheat{13.88}{15.19} \\
        \addlinespace[1pt]
        MacKay$(96,48)$
        & \relheat{10.06}{10.20} & \relheat{13.14}{13.33}
        & \relheat{10.20}{10.20} & \relheat{13.33}{13.33}
        & \relheat{9.71}{10.20}  & \relheat{12.54}{13.33} \\
        CCSDS$(128,64)$
        & \relheat{10.43}{10.77} & \relheat{15.90}{16.28}
        & \relheat{10.77}{10.77} & \relheat{16.28}{16.28}
        & \relheat{10.85}{10.77} & \relheat{14.82}{16.28} \\
        \bottomrule
      \end{tabular}}\par
    \end{minipage}
    \hfill
    \begin{minipage}[t]{0.48\textwidth}
    \captionsetup{justification=raggedright}
    \centering
    \caption{Average number of NFE per decoding attempt
    at $E_b/N_0\in\{4,5\}\,\mathrm{dB}$.
    Lower values indicate fewer vector-field evaluations.}
    \label{tab:solver-nfe}
    \setlength{\tabcolsep}{1.7pt}
    \resizebox{\linewidth}{!}{%
    \begin{tabular}{r*{6}{c}}
      \toprule
      & \multicolumn{2}{c}{Euler}
      & \multicolumn{2}{c}{RK4}
      & \multicolumn{2}{c}{DOPRI5} \\
      \cmidrule(lr){2-3}
      \cmidrule(lr){4-5}
      \cmidrule(lr){6-7}
      Code$(n,k)$
      & 4 & 5
      & 4 & 5
      & 4 & 5 \\
      \midrule
      LDPC$(49,24)$
        & 7.94 & 3.99
        & 28.62 & 16.26
        & 55.38 & 47.58 \\
      LDPC$(121,60)$
        & 20.55 & 4.82
        & 55.81 & 16.01
        & 72.53 & 54.11 \\
      LDPC$(121,70)$
        & 7.63 & 3.09
        & 25.40 & 13.98
        & 56.03 & 48.68 \\
      LDPC$(121,80)$
        & 11.42 & 9.07
        & 32.24 & 27.97
        & 56.20 & 52.27\\
      \addlinespace[1pt]
      MacKay$(96,48)$
        & 7.77 & 5.07
        & 21.10 & 16.33
        & 53.28 & 49.06\\
      CCSDS$(128,64)$
        & 10.88 & 6.77
        & 24.41 & 17.57
        & 68.39 & 63.84\\
      \bottomrule
    \end{tabular}}\par
  \end{minipage}
  \end{table}

\subsubsection{Integration time \texorpdfstring{$T$}{T} and step size \texorpdfstring{$\Delta t$}{Δt}}
\begin{table}[htb!]
    \centering
    \definecolor{heathigh}{HTML}{D55E00}
    \definecolor{heatlow}{HTML}{0072B2}
    \providecommand{\relheat}[2]{}
    \renewcommand{\relheat}[2]{%
      \pgfmathsetmacro{\relscore}{#1/#2}%
      \pgfmathtruncatemacro{\heatpct}{min(80,round(250*abs(\relscore-1)))}%
      \ifdim\relscore pt<1pt
        \edef\heatcolor{heatlow!\heatpct!white}%
      \else
        \edef\heatcolor{heathigh!\heatpct!white}%
      \fi
      \expandafter\cellcolor\expandafter{\heatcolor}#1%
    }
    \begin{minipage}[t]{0.48\textwidth}
    \captionsetup{justification=raggedright}
    \caption{Effect of integration time $T$ at $\Delta t=0.1$.
    Results are $-\ln(\mathrm{BER})$.
    Cell colors indicate relative differences to the default ($T=20$).}\label{tab:T}
    \label{tab:integration-time}
    \small
    \setlength{\tabcolsep}{2.2pt}
    \renewcommand{\arraystretch}{0.98}
    \resizebox{1\linewidth}{!}{%
    \begin{tabular}{r*{8}{c}}
      \toprule
      $T=$ & 0.5 & 1 & 2.5 & 5 & 10 & \textbf{20} & 40 & 80 \\
      \midrule
      LDPC$(49,24)$
        & \relheat{4.63}{8.11}
        & \relheat{5.75}{8.11}
        & \relheat{7.06}{8.11}
        & \relheat{7.62}{8.11}
        & \relheat{7.95}{8.11}
        & \cellcolor{white}\textbf{8.11}
        & \relheat{8.11}{8.11}
        & \relheat{8.11}{8.11} \\

      LDPC$(121,60)$
        & \relheat{4.64}{8.24}
        & \relheat{6.46}{8.24}
        & \relheat{7.21}{8.24}
        & \relheat{7.58}{8.24}
        & \relheat{7.84}{8.24}
        & \cellcolor{white}\textbf{8.24}
        & \relheat{8.44}{8.24}
        & \relheat{8.67}{8.24} \\

      LDPC$(121,70)$
        & \relheat{5.88}{9.39}
        & \relheat{7.36}{9.39}
        & \relheat{8.82}{9.39}
        & \relheat{9.10}{9.39}
        & \relheat{9.23}{9.39}
        & \cellcolor{white}\textbf{9.39}
        & \relheat{9.51}{9.39}
        & \relheat{9.67}{9.39} \\

      LDPC$(121,80)$
        & \relheat{4.36}{10.03}
        & \relheat{7.32}{10.03}
        & \relheat{9.43}{10.03}
        & \relheat{9.86}{10.03}
        & \relheat{10.04}{10.03}
        & \cellcolor{white}\textbf{10.03}
        & \relheat{10.07}{10.03}
        & \relheat{10.11}{10.03} \\

      MacKay$(96,48)$
        & \relheat{5.85}{10.20}
        & \relheat{8.05}{10.20}
        & \relheat{9.59}{10.20}
        & \relheat{9.92}{10.20}
        & \relheat{10.11}{10.20}
        & \cellcolor{white}\textbf{10.20}
        & \relheat{10.18}{10.20}
        & \relheat{10.21}{10.20} \\

      CCSDS$(128,64)$
        & \relheat{4.98}{10.77}
        & \relheat{8.33}{10.77}
        & \relheat{9.71}{10.77}
        & \relheat{10.44}{10.77}
        & \relheat{10.70}{10.77}
        & \cellcolor{white}\textbf{10.77}
        & \relheat{10.95}{10.77}
        & \relheat{11.02}{10.77} \\
      \bottomrule
    \end{tabular}}
  \end{minipage}
  \hfill
  \begin{minipage}[t]{0.48\textwidth}
    \captionsetup{justification=raggedright}
    \caption{Effect of step size $\Delta t$ at $T=20$.
    Results are $-\ln(\mathrm{BER})$.
    Cell colors indicate relative differences to the default ($\Delta t=0.1$).}\label{tab:dt}
    \label{tab:step-size}
    \small
    \setlength{\tabcolsep}{2.2pt}
    \renewcommand{\arraystretch}{0.98}
    \resizebox{\linewidth}{!}{%
    \begin{tabular}{r*{8}{c}}
      \toprule
      $\Delta t=$ & 0.025 & 0.05 & \textbf{0.1} & 0.2 & 0.4 & 0.6 & 0.8 & 1 \\
      \midrule
      LDPC$(49,24)$
        & \relheat{8.06}{8.11}
        & \relheat{8.15}{8.11}
        & \cellcolor{white}\textbf{8.11}
        & \relheat{8.12}{8.11}
        & \relheat{7.98}{8.11}
        & \relheat{7.73}{8.11}
        & \relheat{7.26}{8.11}
        & \relheat{6.90}{8.11} \\

      LDPC$(121,60)$
        & \relheat{8.27}{8.24}
        & \relheat{8.14}{8.24}
        & \cellcolor{white}\textbf{8.24}
        & \relheat{8.25}{8.24}
        & \relheat{8.24}{8.24}
        & \relheat{7.90}{8.24}
        & \relheat{7.43}{8.24}
        & \relheat{6.39}{8.24} \\

      LDPC$(121,70)$
        & \relheat{9.44}{9.39}
        & \relheat{9.40}{9.39}
        & \cellcolor{white}\textbf{9.39}
        & \relheat{9.33}{9.39}
        & \relheat{9.06}{9.39}
        & \relheat{8.64}{9.39}
        & \relheat{8.19}{9.39}
        & \relheat{7.61}{9.39} \\

      LDPC$(121,80)$
        & \relheat{10.05}{10.03}
        & \relheat{10.04}{10.03}
        & \cellcolor{white}\textbf{10.03}
        & \relheat{10.01}{10.03}
        & \relheat{9.98}{10.03}
        & \relheat{9.41}{10.03}
        & \relheat{8.38}{10.03}
        & \relheat{7.98}{10.03} \\

      MacKay$(96,48)$
        & \relheat{10.17}{10.20}
        & \relheat{10.13}{10.20}
        & \cellcolor{white}\textbf{10.20}
        & \relheat{10.12}{10.20}
        & \relheat{10.16}{10.20}
        & \relheat{9.73}{10.20}
        & \relheat{8.84}{10.20}
        & \relheat{8.39}{10.20} \\

      CCSDS$(128,64)$
        & \relheat{10.82}{10.77}
        & \relheat{10.85}{10.77}
        & \cellcolor{white}\textbf{10.77}
        & \relheat{10.78}{10.77}
        & \relheat{10.18}{10.77}
        & \relheat{9.05}{10.77}
        & \relheat{8.41}{10.77}
        & \relheat{7.53}{10.77} \\
      \bottomrule
    \end{tabular}}
  \end{minipage}
\end{table}
While training uses $T_{\mathrm{train}}=5$ and $\Delta t=0.1$,
we evaluate different maximum integration horizons at test time
while keeping the step size fixed.
\Cref{tab:T} reports the results for all six codes at
$E_b/N_0=4\,\mathrm{dB}$.
The scores improve rapidly as the integration horizon increases
and generally approach a plateau around $T=10$.
This trend is consistent with BP-like iterative decoding, where
additional message-passing rounds can improve performance
before the gains saturate.

With the integration horizon fixed at $T=20$, we evaluate
decoding performance across different inference step sizes $\Delta t$.
As suggested in \cref{tab:dt}, smaller step sizes yield performance
similar to the default $\Delta t=0.1$, while increasing
$\Delta t$ to $0.4$ results in modest score reductions.
Further increases to $\Delta t=0.8$ and $1.0$ lead to substantial
performance degradation.
These results indicate robustness to moderate deviations from
the step size used during training.
In particular, $\Delta t=0.4$ reduces the maximum step count
per attempt to one quarter of the default, with modest
score reductions.

\subsection{Zero-shot cross-code generalization}\label{sec:generalization}
Shared local operators allow BeliefFlow to be evaluated on new
Tanner graphs without changing the learned weights.
Random assignments from separate variable- and check-node
feature banks support codes with up to $N_{\mathrm{bank}}$ nodes of each
type ($N_{\mathrm{bank}}=128$ by default).
\Cref{tab:cross-code-generalization,tab:cross-code-generalization-learnable-bank}
report zero-shot transfer with frozen and learnable banks at
$E_b/N_0=4\,\mathrm{dB}$, with training codes in columns and
test codes in rows.
Diagonal entries give the matched-code scores.

The frozen bank transfer results in \Cref{tab:cross-code-generalization} reveal two groups of codes:
\{LDPC$(49,24)$, LDPC$(121,60)$, LDPC$(121,70)$,
LDPC$(121,80)$\} and \{MacKay$(96,48)$, CCSDS$(128,64)$\}.
Transfer is stronger within each group than across groups.
For the first group, this pattern is consistent with the shared
array-based LDPC construction \citep{fan2001array}.
Zero-shot transfer may also outperform matched-code baselines:
the decoder trained on LDPC$(121,60)$ achieves scores of
$10.01$ and $10.32$ on LDPC$(121,70)$ and LDPC$(121,80)$,
respectively, exceeding the matched-code scores of $9.39$ and $10.03$.
\Cref{tab:cross-code-generalization-learnable-bank} reports
zero-shot transfer results for the learnable-bank variant.
The overall transfer pattern resembles that of the frozen-bank
variant, but transfer performance is slightly weaker.
This may reflect greater specialization of the learned
node features to the training code.

\begin{table}[htb!]
  \definecolor{heathigh}{HTML}{D55E00}
  \definecolor{heatlow}{HTML}{0072B2}
  \providecommand{\relheat}[2]{}
  \renewcommand{\relheat}[2]{%
    \pgfmathsetmacro{\relscore}{#1/#2}%
    \pgfmathtruncatemacro{\heatpct}{min(80,round(125*abs(\relscore-1)))}%
    \ifdim\relscore pt<1pt
      \edef\heatcolor{heatlow!\heatpct!white}%
    \else
      \edef\heatcolor{heathigh!\heatpct!white}%
    \fi
    \expandafter\cellcolor\expandafter{\heatcolor}#1%
  }
  \newcommand{\diagheat}[1]{\cellcolor{white}\textbf{#1}}

  \centering
  \caption{
  Frozen-bank zero-shot transfer at $E_b/N_0=4\,\mathrm{dB}$
  in $-\ln(\mathrm{BER})$. Rows/columns denote test/training codes.
  Colors show relative differences from diagonal matched-code scores.}
  \label{tab:cross-code-generalization}
  \begingroup
  \small
  \resizebox{\textwidth}{!}{
  \setlength{\tabcolsep}{1.2pt}
  \renewcommand{\arraystretch}{0.98}
  \begin{tabular}{r*{6}{c}}
    \toprule
      & LDPC$(49,24)$ & LDPC$(121,60)$ & LDPC$(121,70)$ & LDPC$(121,80)$ & MacKay$(96,48)$ & CCSDS$(128,64)$ \\
    \midrule
    LDPC$(49,24)$
      & \diagheat{8.11}
      & \relheat{7.83}{8.11}
      & \relheat{7.89}{8.11}
      & \relheat{7.54}{8.11}
      & \relheat{2.99}{8.11}
      & \relheat{2.23}{8.11} \\
    LDPC$(121,60)$
      & \relheat{7.05}{8.24}
      & \diagheat{8.24}
      & \relheat{7.15}{8.24}
      & \relheat{6.37}{8.24}
      & \relheat{2.94}{8.24}
      & \relheat{1.98}{8.24} \\
    LDPC$(121,70)$
      & \relheat{8.25}{9.39}
      & \relheat{10.01}{9.39}
      & \diagheat{9.39}
      & \relheat{8.39}{9.39}
      & \relheat{3.15}{9.39}
      & \relheat{2.22}{9.39} \\
    LDPC$(121,80)$
      & \relheat{9.24}{10.03}
      & \relheat{10.32}{10.03}
      & \relheat{10.23}{10.03}
      & \diagheat{10.03}
      & \relheat{3.53}{10.03}
      & \relheat{2.57}{10.03} \\
    MacKay$(96,48)$
      & \relheat{2.72}{10.20}
      & \relheat{2.19}{10.20}
      & \relheat{1.97}{10.20}
      & \relheat{2.71}{10.20}
      & \diagheat{10.20}
      & \relheat{9.83}{10.20} \\
    CCSDS$(128,64)$
      & \relheat{2.81}{10.77}
      & \relheat{2.32}{10.77}
      & \relheat{2.04}{10.77}
      & \relheat{2.75}{10.77}
      & \relheat{8.02}{10.77}
      & \diagheat{10.77} \\
    \bottomrule
  \end{tabular}
  }
  \endgroup
\end{table}

\begin{table}[htb]
  \definecolor{heathigh}{HTML}{D55E00}
  \definecolor{heatlow}{HTML}{0072B2}
  \providecommand{\relheat}[2]{}
  \renewcommand{\relheat}[2]{%
    \pgfmathsetmacro{\relscore}{#1/#2}%
    \pgfmathtruncatemacro{\heatpct}{min(80,round(125*abs(\relscore-1)))}%
    \ifdim\relscore pt<1pt
      \edef\heatcolor{heatlow!\heatpct!white}%
    \else
      \edef\heatcolor{heathigh!\heatpct!white}%
    \fi
    \expandafter\cellcolor\expandafter{\heatcolor}#1%
  }
  \newcommand{\diagheat}[1]{\cellcolor{white}\textbf{#1}}
  \centering
  \caption{
  Learnable-bank zero-shot transfer at $E_b/N_0=4\,\mathrm{dB}$
  in $-\ln(\mathrm{BER})$. Rows/columns denote test/training codes.
  Colors show relative differences from diagonal matched-code scores.}
  \label{tab:cross-code-generalization-learnable-bank}
  \begingroup
  \small
  \resizebox{\textwidth}{!}{
  \setlength{\tabcolsep}{1.2pt}
  \renewcommand{\arraystretch}{0.98}
  \begin{tabular}{r*{6}{c}}
    \toprule
      & LDPC$(49,24)$ & LDPC$(121,60)$ & LDPC$(121,70)$ & LDPC$(121,80)$ & MacKay$(96,48)$ & CCSDS$(128,64)$ \\
    \midrule
    LDPC$(49,24)$
      & \diagheat{8.05}
      & \relheat{7.58}{8.05}
      & \relheat{7.87}{8.05}
      & \relheat{7.62}{8.05}
      & \relheat{2.72}{8.05}
      & \relheat{0.78}{8.05} \\
    LDPC$(121,60)$
      & \relheat{6.46}{7.65}
      & \diagheat{7.65}
      & \relheat{7.28}{7.65}
      & \relheat{7.00}{7.65}
      & \relheat{2.71}{7.65}
      & \relheat{0.71}{7.65} \\
    LDPC$(121,70)$
      & \relheat{7.76}{9.42}
      & \relheat{9.63}{9.42}
      & \diagheat{9.42}
      & \relheat{9.01}{9.42}
      & \relheat{2.95}{9.42}
      & \relheat{0.71}{9.42} \\
    LDPC$(121,80)$
      & \relheat{8.54}{10.10}
      & \relheat{9.92}{10.10}
      & \relheat{10.30}{10.10}
      & \diagheat{10.10}
      & \relheat{3.38}{10.10}
      & \relheat{0.71}{10.10} \\
    MacKay$(96,48)$
      & \relheat{2.49}{10.2}
      & \relheat{3.01}{10.2}
      & \relheat{2.01}{10.2}
      & \relheat{1.41}{10.2}
      & \diagheat{10.20}
      & \relheat{9.82}{10.2} \\
    CCSDS$(128,64)$
      & \relheat{2.57}{11.36}
      & \relheat{3.02}{11.36}
      & \relheat{2.12}{11.36}
      & \relheat{1.15}{11.36}
      & \relheat{7.82}{11.36}
      & \diagheat{11.36} \\
    \bottomrule
  \end{tabular}
  }
  \endgroup
\end{table}

\section{Limitations}
Repeated vector-field evaluations and retries may increase
inference cost relative to fixed-depth Transformer decoders
such as ECCT and CrossMPT.
Moreover, the current formulation of BeliefFlow is tailored
to LDPC codes with sparse Tanner graphs.
Experiments on Polar and Turbo codes yielded poor decoding
performance with this formulation.
This is consistent with reported difficulties in applying
conventional BP directly to Tanner graphs constructed from
the parity-check matrices of these codes
\citep{cammerer2018sparse,poulliat2008efficient}.

\section{Conclusion}
BeliefFlow combines continuous-time Tanner-edge dynamics with
expressive local updates and randomized retries.
Experiments on six LDPC codes demonstrate strong decoding
performance with $0.34\,\mathrm{M}$ parameters, highlighting
the potential of BP-structured neural decoding.

\subsection*{AI use statement}
\begingroup
\small
In this work, we used generative AI tools for polishing the
text and improving the overall presentation.
These tools also assisted with interpreting
experimental results, refining explanations of observed
trends, and providing feedback on experimental design
and mathematical formulations.
We have not used generative AI tools for dataset generation
or preprocessing, model implementation, or formal proofs,
and qualitative and thematic data analysis are not applicable
to this work.
We used generative AI tools to assist with implementing
baseline decoders whose original source code was unavailable.
Additionally, we used generative AI tools for literature
searches, manuscript
organization and source-code inspection, and
auxiliary verification scripts.
We have reviewed all AI-assisted work.
Specifically, we revised the suggested text and assessed
technical descriptions and interpretations against the
implementation, experimental results, and cited literature.
We take responsibility for the final content of this work,
including text, claims or artifacts produced with the aid
of generative AI.
\par\endgroup

\clearpage
\bibliographystyle{plainnat}
\bibliography{beliefflow}

\begin{thebibliography}{53}
\providecommand{\natexlab}[1]{#1}
\providecommand{\url}[1]{\texttt{#1}}
\expandafter\ifx\csname urlstyle\endcsname\relax
  \providecommand{\doi}[1]{doi: #1}\else
  \providecommand{\doi}{doi: \begingroup \urlstyle{rm}\Url}\fi

\bibitem[Bennatan et~al.(2018)Bennatan, Choukroun, and
  Kisilev]{bennatan2018syndrome}
Amir Bennatan, Yoni Choukroun, and Pavel Kisilev.
\newblock Deep learning for decoding of linear codes---a syndrome-based
  approach.
\newblock In \emph{IEEE International Symposium on Information Theory}, pages
  1595--1599, 2018.
\newblock \doi{10.1109/ISIT.2018.8437530}.
\newblock URL \url{https://arxiv.org/abs/1802.04741}.

\bibitem[Buchberger et~al.(2021)Buchberger, H{\"a}ger, Pfister, Schmalen, and
  Graell~i Amat]{buchberger2021pruning}
Andreas Buchberger, Christian H{\"a}ger, Henry~D. Pfister, Laurent Schmalen,
  and Alexandre Graell~i Amat.
\newblock Pruning and quantizing neural belief propagation decoders.
\newblock \emph{IEEE Journal on Selected Areas in Communications}, 39\penalty0
  (7):\penalty0 1957--1966, 2021.
\newblock \doi{10.1109/JSAC.2020.3041392}.
\newblock URL \url{https://arxiv.org/abs/2011.13594}.

\bibitem[Cammerer et~al.(2018)Cammerer, Ebada, Elkelesh, and ten
  Brink]{cammerer2018sparse}
Sebastian Cammerer, Moustafa Ebada, Ahmed Elkelesh, and Stephan ten Brink.
\newblock Sparse graphs for belief propagation decoding of polar codes.
\newblock In \emph{2018 IEEE International Symposium on Information Theory
  (ISIT)}, pages 1465--1469. IEEE, 2018.

\bibitem[Cammerer et~al.(2022)Cammerer, Hoydis, A{\"i}t~Aoudia, and
  Keller]{cammerer2022gnn}
Sebastian Cammerer, Jakob Hoydis, Fay{\c{c}}al A{\"i}t~Aoudia, and Alexander
  Keller.
\newblock Graph neural networks for channel decoding.
\newblock In \emph{IEEE Globecom Workshops}, pages 486--491, 2022.
\newblock \doi{10.1109/GCWkshps56602.2022.10008601}.
\newblock URL \url{https://arxiv.org/abs/2207.14742}.

\bibitem[Chen and Fossorier(2002)]{chen2002density}
Jinghu Chen and Marc P.~C. Fossorier.
\newblock Density evolution for two improved {BP}-based decoding algorithms of
  {LDPC} codes.
\newblock \emph{IEEE Communications Letters}, 6\penalty0 (5):\penalty0
  208--210, 2002.
\newblock \doi{10.1109/4234.1001666}.

\bibitem[Chen et~al.(2005)Chen, Dholakia, Eleftheriou, Fossorier, and
  Hu]{chen2005reduced}
Jinghu Chen, Ajay Dholakia, Evangelos Eleftheriou, Marc P.~C. Fossorier, and
  Xiao-Yu Hu.
\newblock Reduced-complexity decoding of {LDPC} codes.
\newblock \emph{IEEE Transactions on Communications}, 53\penalty0 (8):\penalty0
  1288--1299, 2005.
\newblock \doi{10.1109/TCOMM.2005.852852}.

\bibitem[Chen et~al.(2018)Chen, Rubanova, Bettencourt, and
  Duvenaud]{chen2018neuralode}
Ricky T.~Q. Chen, Yulia Rubanova, Jesse Bettencourt, and David Duvenaud.
\newblock Neural ordinary differential equations.
\newblock \emph{Advances in Neural Information Processing Systems}, 2018.

\bibitem[Chen et~al.(2021)Chen, Amos, and Nickel]{chen2021eventfn}
Ricky T.~Q. Chen, Brandon Amos, and Maximilian Nickel.
\newblock Learning neural event functions for ordinary differential equations.
\newblock \emph{International Conference on Learning Representations}, 2021.

\bibitem[Choukroun and Wolf(2022)]{choukroun2022ecct}
Yoni Choukroun and Lior Wolf.
\newblock Error correction code transformer.
\newblock In \emph{Advances in Neural Information Processing Systems},
  volume~35, pages 38695--38705. Curran Associates, Inc., 2022.

\bibitem[Choukroun and Wolf(2023)]{choukroun2023denoising}
Yoni Choukroun and Lior Wolf.
\newblock Denoising diffusion error correction codes.
\newblock In \emph{The Eleventh International Conference on Learning
  Representations}, 2023.

\bibitem[Choukroun and Wolf(2024)]{choukroun2024foundation}
Yoni Choukroun and Lior Wolf.
\newblock A foundation model for error correction codes.
\newblock In \emph{The Twelfth International Conference on Learning
  Representations}. OpenReview.net, 2024.
\newblock URL \url{https://openreview.net/forum?id=7KDuQPrAF3}.

\bibitem[Dai et~al.(2021)Dai, Tan, Si, Niu, Chen, Poor, and
  Cui]{dai2021protograph}
Jincheng Dai, Kailin Tan, Zhongwei Si, Kai Niu, Mingzhe Chen, H.~Vincent Poor,
  and Shuguang Cui.
\newblock Learning to decode protograph {LDPC} codes.
\newblock \emph{IEEE Journal on Selected Areas in Communications}, 39\penalty0
  (7):\penalty0 1983--1999, 2021.
\newblock \doi{10.1109/JSAC.2021.3078488}.
\newblock URL \url{https://arxiv.org/abs/2102.03828}.

\bibitem[Dormand and Prince(1980)]{dormand1980family}
J.R. Dormand and P.J. Prince.
\newblock A family of embedded runge-kutta formulae.
\newblock \emph{Journal of Computational and Applied Mathematics}, 6\penalty0
  (1):\penalty0 19--26, 1980.
\newblock ISSN 0377-0427.
\newblock \doi{https://doi.org/10.1016/0771-050X(80)90013-3}.
\newblock URL
  \url{https://www.sciencedirect.com/science/article/pii/0771050X80900133}.

\bibitem[Fan(2001)]{fan2001array}
John~L Fan.
\newblock Array codes as ldpc codes.
\newblock In \emph{Constrained Coding and Soft Iterative Decoding}, pages
  195--203. Springer, 2001.

\bibitem[Finlay et~al.(2020)Finlay, Jacobsen, Nurbekyan, and
  Oberman]{finlay2020regularization}
Chris Finlay, Joern-Henrik Jacobsen, Levon Nurbekyan, and Adam Oberman.
\newblock How to train your neural {ODE}: the world of {J}acobian and kinetic
  regularization.
\newblock In Hal~Daumé III and Aarti Singh, editors, \emph{Proceedings of the
  37th International Conference on Machine Learning}, volume 119 of
  \emph{Proceedings of Machine Learning Research}, pages 3154--3164. PMLR,
  13--18 Jul 2020.

\bibitem[Fossorier et~al.(1999)Fossorier, Mihaljevi{\'c}, and
  Imai]{fossorier1999reduced}
Marc P.~C. Fossorier, Miodrag Mihaljevi{\'c}, and Hideki Imai.
\newblock Reduced complexity iterative decoding of low-density parity-check
  codes based on belief propagation.
\newblock \emph{IEEE Transactions on Communications}, 47\penalty0 (5):\penalty0
  673--680, 1999.
\newblock \doi{10.1109/26.768759}.

\bibitem[Fossorier(2001)]{fossorier2001iterative}
Marc~PC Fossorier.
\newblock Iterative reliability-based decoding of low-density parity check
  codes.
\newblock \emph{IEEE Journal on selected Areas in Communications}, 19\penalty0
  (5):\penalty0 908--917, 2001.

\bibitem[Fossorier and Lin(1995)]{fossorier1995soft}
Marc~PC Fossorier and Shu Lin.
\newblock Soft-decision decoding of linear block codes based on ordered
  statistics.
\newblock \emph{IEEE Transactions on information Theory}, 41\penalty0
  (5):\penalty0 1379--1396, 1995.

\bibitem[Gallager(1962)]{gallager1962ldpc}
Robert~G. Gallager.
\newblock Low-density parity-check codes.
\newblock \emph{IRE Transactions on Information Theory}, 8\penalty0
  (1):\penalty0 21--28, 1962.
\newblock \doi{10.1109/TIT.1962.1057683}.

\bibitem[Gao et~al.(2022)Gao, Wang, and Tian]{gao2022noise}
Jian Gao, Hao Wang, and Kuangda Tian.
\newblock Noise-assisted list decoding for {5G} {LDPC} codes.
\newblock In \emph{2022 IEEE 96th Vehicular Technology Conference
  (VTC2022-Fall)}, pages 1--5. IEEE, 2022.

\bibitem[Hagenauer et~al.(1999)Hagenauer, Offer, Méasson, and
  Mörz]{hagenauer1999decoding}
Joachim Hagenauer, Elke Offer, Cyril Méasson, and Matthias Mörz.
\newblock Decoding and equalization with analog non-linear networks.
\newblock \emph{European Transactions on Telecommunications}, 10\penalty0
  (6):\penalty0 659--680, 1999.

\bibitem[Hairer et~al.(1993)Hairer, N{\o}rsett, and Wanner]{hairer1993solving}
Ernst Hairer, Syvert~P N{\o}rsett, and Gerhard Wanner.
\newblock \emph{Solving ordinary differential equations I: Nonstiff problems}.
\newblock Springer, 1993.

\bibitem[Helvits and Nachmani(2026)]{helvits2026score}
Alon Helvits and Eliya Nachmani.
\newblock Score based error correcting code decoder.
\newblock In \emph{Forty-third International Conference on Machine Learning},
  2026.

\bibitem[Hemati and Banihashemi(2006)]{hemati2006analog}
Saied Hemati and Amir~H. Banihashemi.
\newblock Dynamics and performance analysis of analog iterative decoding for
  low-density parity-check ({LDPC}) codes.
\newblock \emph{IEEE Transactions on Communications}, 54\penalty0 (1):\penalty0
  61--70, 2006.
\newblock \doi{10.1109/TCOMM.2005.861668}.

\bibitem[Hocevar(2004)]{hocevar2004layered}
D.~E. Hocevar.
\newblock A reduced complexity decoder architecture via layered decoding of
  {LDPC} codes.
\newblock In \emph{IEEE Workshop on Signal Processing Systems}, pages 107--112,
  2004.
\newblock \doi{10.1109/SIPS.2004.1363033}.

\bibitem[Kschischang et~al.(2001)Kschischang, Frey, and
  Loeliger]{kschischang2001factor}
Frank~R. Kschischang, Brendan~J. Frey, and Hans-Andrea Loeliger.
\newblock Factor graphs and the sum-product algorithm.
\newblock \emph{IEEE Transactions on Information Theory}, 47\penalty0
  (2):\penalty0 498--519, 2001.
\newblock \doi{10.1109/18.910572}.

\bibitem[Kuck et~al.(2020)Kuck, Chakraborty, Tang, Luo, Song, Sabharwal, and
  Ermon]{kuck2020bpnn}
Jonathan Kuck, Shuvam Chakraborty, Hao Tang, Rachel Luo, Jiaming Song, Ashish
  Sabharwal, and Stefano Ermon.
\newblock Belief propagation neural networks.
\newblock In \emph{Advances in Neural Information Processing Systems},
  volume~33, 2020.
\newblock URL
  \url{https://proceedings.neurips.cc/paper/2020/hash/07217414eb3fbe24d4e5b6cafb91ca18-Abstract.html}.

\bibitem[Kwak et~al.(2023)Kwak, Yun, Kim, Kim, and No]{kwak2023boosting}
Hee-Youl Kwak, Dae-Young Yun, Yongjune Kim, Sang-Hyo Kim, and Jong-Seon No.
\newblock Boosting learning for {LDPC} codes to improve the error-floor
  performance.
\newblock In \emph{Advances in Neural Information Processing Systems},
  volume~36, pages 22115--22131. Curran Associates, Inc., 2023.

\bibitem[Leduc-Primeau et~al.(2012)Leduc-Primeau, Hemati, Mannor, and
  Gross]{leducprimeau2012dithered}
Francois Leduc-Primeau, Saied Hemati, Shie Mannor, and Warren~J. Gross.
\newblock Dithered belief propagation decoding.
\newblock \emph{IEEE Transactions on Communications}, 60\penalty0 (8):\penalty0
  2042--2047, 2012.
\newblock \doi{10.1109/TCOMM.2012.050812.110115A}.

\bibitem[Lee et~al.(2020)Lee, Kil, Jang, Kim, Park, and Park]{lee2020multi}
Hyunjae Lee, Yong-Sung Kil, Min Jang, Sang-Hyo Kim, Ok-Sun Park, and Giyoon
  Park.
\newblock Multi-round belief propagation decoding with impulsive perturbation
  for short ldpc codes.
\newblock \emph{IEEE Wireless Communications Letters}, 9\penalty0 (9):\penalty0
  1491--1494, 2020.
\newblock \doi{10.1109/LWC.2020.2994770}.

\bibitem[Lei et~al.(2025)Lei, Lau, Zhou, Guo, and Farnia]{lei2025consistency}
Haoyu Lei, Chin~Wa Lau, Kaiwen Zhou, Nian Guo, and Farzan Farnia.
\newblock Syndrome-flow consistency model achieves one-step denoising error
  correction codes.
\newblock \emph{CoRR}, abs/2512.01389, 2025.
\newblock \doi{10.48550/arXiv.2512.01389}.
\newblock URL \url{https://arxiv.org/abs/2512.01389}.

\bibitem[Loeliger et~al.(2001)Loeliger, Lustenberger, Helfenstein, and
  Tarkoy]{loeliger2001probability}
H.-A. Loeliger, F.~Lustenberger, M.~Helfenstein, and F.~Tarkoy.
\newblock Probability propagation and decoding in analog vlsi.
\newblock \emph{IEEE Transactions on Information Theory}, 47\penalty0
  (2):\penalty0 837--843, 2001.
\newblock \doi{10.1109/18.910594}.

\bibitem[Loshchilov and Hutter(2019)]{loshchilov2018decoupled}
Ilya Loshchilov and Frank Hutter.
\newblock Decoupled weight decay regularization.
\newblock In \emph{International Conference on Learning Representations}, 2019.

\bibitem[Lugosch and Gross(2017)]{lugosch2017noms}
Loren Lugosch and Warren~J. Gross.
\newblock Neural offset min-sum decoding.
\newblock In \emph{IEEE International Symposium on Information Theory}, pages
  1361--1365, 2017.
\newblock \doi{10.1109/ISIT.2017.8006751}.
\newblock URL \url{https://arxiv.org/abs/1701.05931}.

\bibitem[Moerz et~al.(2000)Moerz, Gabara, Yan, and Hagenauer]{moerz2000analog}
M.~Moerz, T.~Gabara, R.~Yan, and J.~Hagenauer.
\newblock An analog 0.25 /spl mu/m bicmos tailbiting map decoder.
\newblock In \emph{2000 IEEE International Solid-State Circuits Conference.
  Digest of Technical Papers (Cat. No.00CH37056)}, pages 356--357, 2000.

\bibitem[Mostafa et~al.(2016)Mostafa, Oliveri, Teich, and
  Lindner]{mostafa2016continuous}
Mohamad Mostafa, Giuseppe Oliveri, Werner~G. Teich, and J{\"u}rgen Lindner.
\newblock A continuous-time recurrent neural network for joint equalization and
  decoding---analog hardware implementation aspects.
\newblock In Joao Luis~Garcia Rosa, editor, \emph{Artificial Neural
  Networks---Models and Applications}. IntechOpen, 2016.
\newblock \doi{10.5772/63387}.
\newblock URL \url{https://www.intechopen.com/chapters/52340}.

\bibitem[Nachmani and Wolf(2019)]{nachmani2019hypergraph}
Eliya Nachmani and Lior Wolf.
\newblock Hyper-graph-network decoders for block codes.
\newblock In \emph{Advances in Neural Information Processing Systems},
  volume~32. Curran Associates, Inc., 2019.

\bibitem[Nachmani and Wolf(2021)]{nachmani2021autoregressive}
Eliya Nachmani and Lior Wolf.
\newblock Autoregressive belief propagation for decoding block codes.
\newblock \emph{arXiv preprint arXiv:2103.11780}, 2021.

\bibitem[Nachmani et~al.(2016)Nachmani, Be'ery, and
  Burshtein]{nachmani2016learning}
Eliya Nachmani, Yair Be'ery, and David Burshtein.
\newblock Learning to decode linear codes using deep learning.
\newblock In \emph{54th Annual Allerton Conference on Communication, Control,
  and Computing}, pages 341--346. IEEE, 2016.
\newblock \doi{10.1109/ALLERTON.2016.7852251}.
\newblock URL \url{https://arxiv.org/abs/1607.04793}.

\bibitem[Nachmani et~al.(2018)Nachmani, Marciano, Lugosch, Gross, Burshtein,
  and Be'ery]{nachmani2018deep}
Eliya Nachmani, Elad Marciano, Loren Lugosch, Warren~J. Gross, David Burshtein,
  and Yair Be'ery.
\newblock Deep learning methods for improved decoding of linear codes.
\newblock \emph{IEEE Journal of Selected Topics in Signal Processing},
  12\penalty0 (1):\penalty0 119--131, 2018.
\newblock \doi{10.1109/JSTSP.2017.2788405}.
\newblock URL \url{https://arxiv.org/abs/1706.07043}.

\bibitem[Park et~al.(2025)Park, Kwak, Kim, Kim, and No]{park2025crossmpt}
Seong-Joon Park, Hee-Youl Kwak, Sang-Hyo Kim, Yongjune Kim, and Jong-Seon No.
\newblock Cross{MPT}: Cross-attention message-passing transformer for error
  correcting codes.
\newblock In \emph{The Thirteenth International Conference on Learning
  Representations}. OpenReview.net, 2025.
\newblock URL \url{https://openreview.net/forum?id=gFvRRCnQvX}.

\bibitem[Park et~al.(2026)Park, Park, Kwak, Kim, Kim, and
  No]{park2026efficientmpt}
Seong-Joon Park, Taewoo Park, Hee-Youl Kwak, Sang-Hyo Kim, Yongjune Kim, and
  Jong-Seon No.
\newblock Efficient message-passing transformer for error correcting codes.
\newblock In \emph{The Fourteenth International Conference on Learning
  Representations}. OpenReview.net, 2026.
\newblock URL \url{https://openreview.net/forum?id=Xk8cwnwu2e}.

\bibitem[Poulliat et~al.(2008)Poulliat, Declercq, and
  Lestable]{poulliat2008efficient}
Charly Poulliat, David Declercq, and Thierry Lestable.
\newblock Efficient decoding of turbo codes with nonbinary belief propagation.
\newblock \emph{EURASIP Journal on wireless communications and networking},
  2008\penalty0 (1):\penalty0 473613, 2008.

\bibitem[Richardson et~al.(2001)Richardson, Shokrollahi, and
  Urbanke]{richardson2001design}
Thomas~J. Richardson, M.~Amin Shokrollahi, and R{\"u}diger~L. Urbanke.
\newblock Design of capacity-approaching irregular low-density parity-check
  codes.
\newblock \emph{IEEE Transactions on Information Theory}, 47\penalty0
  (2):\penalty0 619--637, 2001.
\newblock \doi{10.1109/18.910578}.

\bibitem[Sharon et~al.(2007)Sharon, Litsyn, and Goldberger]{sharon2007serial}
Eran Sharon, Simon Litsyn, and Jacob Goldberger.
\newblock Efficient serial message-passing schedules for {LDPC} decoding.
\newblock \emph{IEEE Transactions on Information Theory}, 53\penalty0
  (11):\penalty0 4076--4091, 2007.
\newblock \doi{10.1109/TIT.2007.907507}.

\bibitem[Tanner(1981)]{tanner1981recursive}
R.~Michael Tanner.
\newblock A recursive approach to low complexity codes.
\newblock \emph{IEEE Transactions on Information Theory}, 27\penalty0
  (5):\penalty0 533--547, 1981.
\newblock \doi{10.1109/TIT.1981.1056404}.

\bibitem[Tian et~al.(2023)Tian, Yue, She, Li, and Vucetic]{tian2023scalable}
Kou Tian, Chentao Yue, Changyang She, Yonghui Li, and Branka Vucetic.
\newblock A scalable graph neural network decoder for short block codes.
\newblock In \emph{IEEE International Conference on Communications}, pages
  1268--1273, 2023.
\newblock \doi{10.1109/ICC45041.2023.10278711}.
\newblock URL \url{https://arxiv.org/abs/2211.06962}.

\bibitem[Varnica et~al.(2007)Varnica, Fossorier, and
  Kavcic]{varnica2007augmented}
Nedeljko Varnica, Marc P.~C. Fossorier, and Aleksandar Kavcic.
\newblock Augmented belief propagation decoding of low-density parity check
  codes.
\newblock \emph{IEEE Transactions on Communications}, 55\penalty0 (7):\penalty0
  1308--1317, 2007.
\newblock \doi{10.1109/TCOMM.2007.900611}.

\bibitem[Vaswani et~al.(2017)Vaswani, Shazeer, Parmar, Uszkoreit, Jones, Gomez,
  Kaiser, and Polosukhin]{vaswani2017attention}
Ashish Vaswani, Noam Shazeer, Niki Parmar, Jakob Uszkoreit, Llion Jones,
  Aidan~N Gomez, {\L}ukasz Kaiser, and Illia Polosukhin.
\newblock Attention is all you need.
\newblock \emph{Advances in neural information processing systems}, 30, 2017.

\bibitem[Vila~Casado et~al.(2010)Vila~Casado, Griot, and
  Wesel]{vilacasado2010ids}
Andres~I. Vila~Casado, Miguel Griot, and Richard~D. Wesel.
\newblock {LDPC} decoders with informed dynamic scheduling.
\newblock \emph{IEEE Transactions on Communications}, 58\penalty0
  (12):\penalty0 3470--3479, 2010.
\newblock \doi{10.1109/TCOMM.2010.101910.070303}.

\bibitem[Wadayama and Wei(2025)]{wadayama2025gradient}
Tadashi Wadayama and Lantian Wei.
\newblock Gradient flow decoding.
\newblock \emph{IEEE Access}, 13:\penalty0 131937--131956, 2025.
\newblock \doi{10.1109/ACCESS.2025.3592296}.
\newblock URL \url{https://arxiv.org/abs/2408.00293}.

\bibitem[Xiao and Banihashemi(2004)]{xiao2004graph}
Hua Xiao and A.H. Banihashemi.
\newblock Graph-based message-passing schedules for decoding ldpc codes.
\newblock \emph{IEEE Transactions on Communications}, 52\penalty0
  (12):\penalty0 2098--2105, 2004.
\newblock \doi{10.1109/TCOMM.2004.838730}.

\bibitem[Xiao and Banihashemi(2009)]{xiao2009comments}
Hua Xiao and Amir~H. Banihashemi.
\newblock Comments on successive relaxation for decoding of ldpc codes.
\newblock \emph{IEEE Transactions on Communications}, 57\penalty0
  (10):\penalty0 2846--2848, 2009.
\newblock \doi{10.1109/TCOMM.2009.10.080005}.

\end{thebibliography}
\clearpage
\appendix
\section{Appendix}

\begingroup
  \etocsettocstyle{\subsection*{Contents of the appendix}}{}
  \etocsetnexttocdepth{subsection}
  \localtableofcontents
\endgroup

\subsection{Detailed decoding performance of BeliefFlow}
\label{app:detailed-performance}

\begin{table}[htbp!]
  \centering
  \caption{Empirical BER, BLER, and block retry rate (BLRR) at
  $E_b/N_0\in\{4,5,6\}\,\mathrm{dB}$.
  BER and BLER are reported with and without retry decoding.
  BLRR is the fraction of initial attempts that time out.
  Zero entries indicate no observed errors over $1.0\times 10^8$ decoded codewords.}
  \label{tab:detailed-performance}
  \small
  \renewcommand{\arraystretch}{1.08}
  \setlength{\tabcolsep}{6pt}
  \sisetup{
    exponent-mode = scientific,
    exponent-product = \times,
    table-number-alignment = center
  }
  \begin{tabular}{@{}r*{4}{S[table-format=1.2e-2]}|S[table-format=1.2e-2]@{}}
    \toprule
    & \multicolumn{2}{c}{BER}
    & \multicolumn{2}{c}{BLER}
    & \multicolumn{1}{|c}{} \\
    \cmidrule(lr){2-3}
    \cmidrule(lr){4-5}
    Code$(n,k)$
    & {no retry} & {retry}
    & {no retry} & {retry}
    & {BLRR} \\
    \midrule
    &\multicolumn{5}{c}{$E_b/N_0=4\,\mathrm{dB}$} \\
    \addlinespace[2pt]
    LDPC$(49,24)$
    & 6.19e-04 & 3.00e-04 & 4.70e-03 & 1.94e-03 & 1.20e-02 \\
    LDPC$(121,60)$
    & 2.93e-03 & 2.63e-04 & 3.52e-02 & 2.55e-03 & 3.53e-02 \\
    LDPC$(121,70)$
    & 4.52e-04 & 8.34e-05 & 5.88e-03 & 9.27e-04 & 5.89e-03 \\
    LDPC$(121,80)$
    & 1.45e-04 & 4.42e-05 & 2.29e-03 & 5.80e-04 & 2.37e-03 \\
    MacKay$(96,48)$
    & 9.20e-05 & 3.73e-05 & 1.17e-03 & 4.28e-04 & 1.23e-03 \\
    CCSDS$(128,64)$
    & 1.66e-04 & 2.10e-05 & 1.91e-03 & 1.96e-04 & 1.91e-03 \\
    \midrule
    &\multicolumn{5}{c}{$E_b/N_0=5\,\mathrm{dB}$} \\
    \addlinespace[2pt]
    LDPC$(49,24)$
    & 3.30e-05 & 1.38e-05 & 2.56e-04 & 8.84e-05 & 9.03e-04 \\
    LDPC$(121,60)$
    & 8.07e-05 & 2.04e-06 & 1.08e-03 & 2.16e-05 & 1.09e-03 \\
    LDPC$(121,70)$
    & 5.42e-06 & 6.53e-07 & 8.48e-05 & 8.07e-06 & 8.23e-05 \\
    LDPC$(121,80)$
    & 1.37e-06 & 2.54e-07 & 2.43e-05 & 3.48e-06 & 2.44e-05 \\
    MacKay$(96,48)$
    & 2.72e-06 & 1.62e-06 & 4.54e-05 & 2.29e-05 & 3.83e-05 \\
    CCSDS$(128,64)$
    & 1.52e-06 & 8.54e-08 & 2.29e-05 & 9.60e-07 & 2.30e-05 \\
    \midrule
    &\multicolumn{5}{c}{$E_b/N_0=6\,\mathrm{dB}$} \\
    \addlinespace[2pt]
    LDPC$(49,24)$
    & 8.30e-07 & 4.84e-07 & 6.45e-06 & 3.02e-06 & 2.36e-05 \\
    LDPC$(121,60)$
    & 3.83e-07 & 9.09e-10 & 6.04e-06 & 1.00e-08 & 6.50e-06 \\
    LDPC$(121,70)$
    & 5.93e-08 & 4.05e-09 & 1.20e-06 & 5.00e-08 & 1.19e-06 \\
    LDPC$(121,80)$
    & 2.07e-09 & 0 & 1.80e-07 & 0 & 1.80e-07 \\
    MacKay$(96,48)$
    & 1.15e-07 & 8.00e-08 & 2.35e-06 & 1.24e-06 & 1.71e-06 \\
    CCSDS$(128,64)$
    & 2.22e-08 & 0 & 5.80e-07 & 0 & 5.90e-07 \\
    \bottomrule
  \end{tabular}
\end{table}

\begin{figure}[p]
    \centering
    \begin{subfigure}{0.95\linewidth}
        \centering
        \includegraphics[width=.3\linewidth]{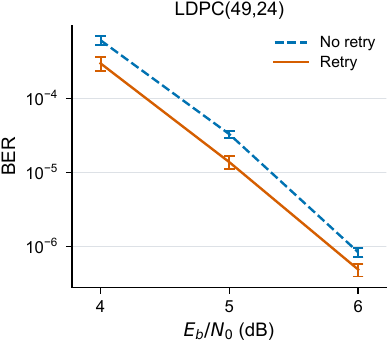}
        \includegraphics[width=.3\linewidth]{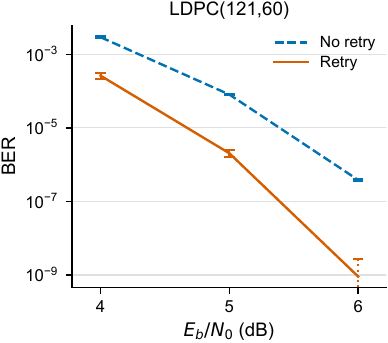}
        \includegraphics[width=.3\linewidth]{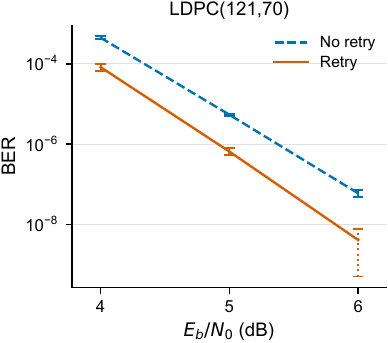}
        \includegraphics[width=.3\linewidth]{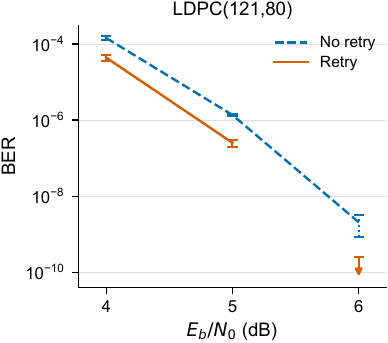}
        \includegraphics[width=.3\linewidth]{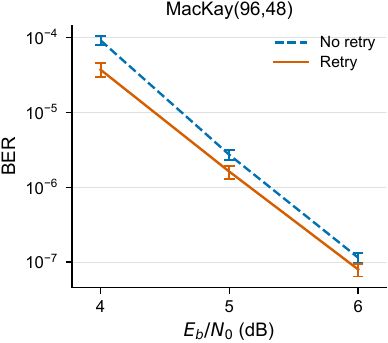}
        \includegraphics[width=.3\linewidth]{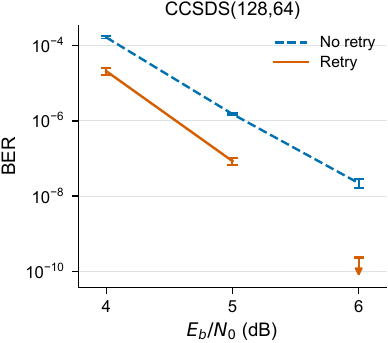}
        \caption{BER and 95\% CI with and without retry decoding.}
        \vspace{0.05 in}
    \end{subfigure}
    \begin{subfigure}{0.95\linewidth}
        \centering
        \includegraphics[width=.3\linewidth]{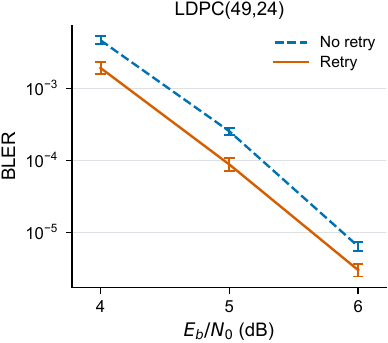}
        \includegraphics[width=.3\linewidth]{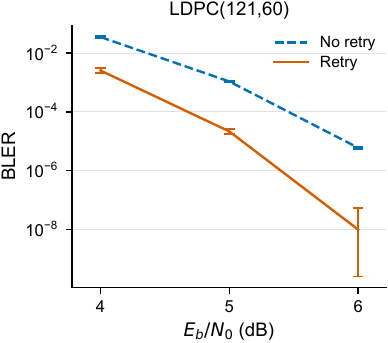}
        \includegraphics[width=.3\linewidth]{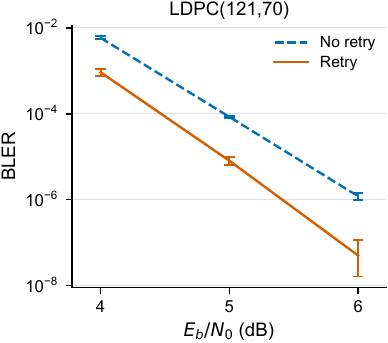}
        \includegraphics[width=.3\linewidth]{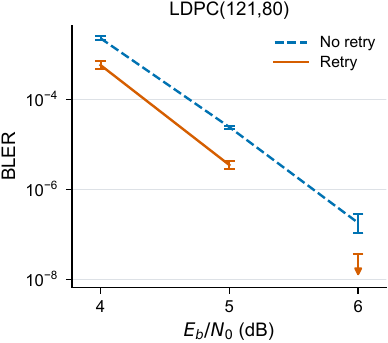}
        \includegraphics[width=.3\linewidth]{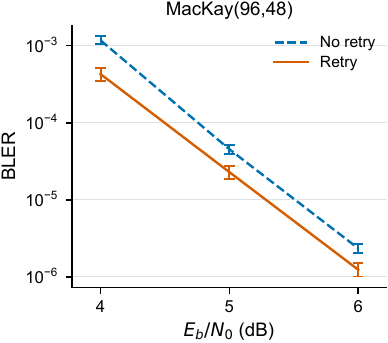}
        \includegraphics[width=.3\linewidth]{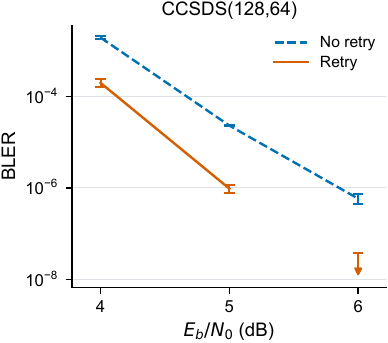}
        \caption{BLER and 95\% CI with and without retry decoding.
        }
    \end{subfigure}
    \vspace{-0.05 in}
    \caption{Decoding performance and 95\% CI of BeliefFlow on six codes at
$E_b/N_0\in\{4,5,6\}\,\mathrm{dB}$.
Blue dashed and orange solid curves denote decoding without
and with retries, respectively.}\label{fig:95CI-comparison}
\end{figure}
\clearpage

The detailed decoding performance of BeliefFlow is reported in
\cref{tab:detailed-performance}, as a supplement to the results in
\cref{tab:main_comparison}.
We report the empirical bit error rate (BER) and block error rate (BLER),
both with and without retry decoding.
We also report the block retry rate (BLRR).
BLRR is the fraction of initial attempts that time out without satisfying
the parity-and-confidence test in \cref{eq:pcs} by the maximum integration
horizon $T_{\mathrm{test}}$.
In the retry-based decoder, these samples trigger the launch of retry candidates.

\Cref{fig:95CI-comparison} shows BER and BLER with $95\%$
confidence intervals.
For nonzero BER, error bars show approximate batch-mean $t$ intervals.
Dotted error bars mark settings with few observed error events,
where the approximation may be unstable.
Intervals reaching zero extend to the lower plotting boundary.
BLER intervals are computed from frame-error counts.
When no errors are observed over $1.0\times10^8$ decoded codewords,
upper confidence limits are shown instead.
The BER limits follow \cref{app:zero-error-bound},
whereas the BLER limits are computed from the number of tested codewords.
These limits are marked by horizontal caps with downward arrows.
Arrow lengths are schematic, and all vertical axes are logarithmic.

As shown in \cref{tab:detailed-performance}, retry decoding reduces both
BER and BLER across all reported settings.
BLRR is generally similar to the BLER without retries,
but it is noticeably higher for LDPC$(49,24)$.

Differences between BLRR and BLER can arise in two ways.
First, a correctly decoded word at $T_{\mathrm{test}}$ may still fail
the confidence threshold in \cref{eq:pcs}.
This triggers a retry without a block error, increasing BLRR relative to BLER.
Second, an incorrect but valid codeword may satisfy the parity-and-confidence
test during the initial attempt.
The trajectory is then frozen and accepted without a retry,
contributing a block error without increasing BLRR.

\begin{figure}[htb!]
       \centering
       \includegraphics[width=0.37\linewidth]{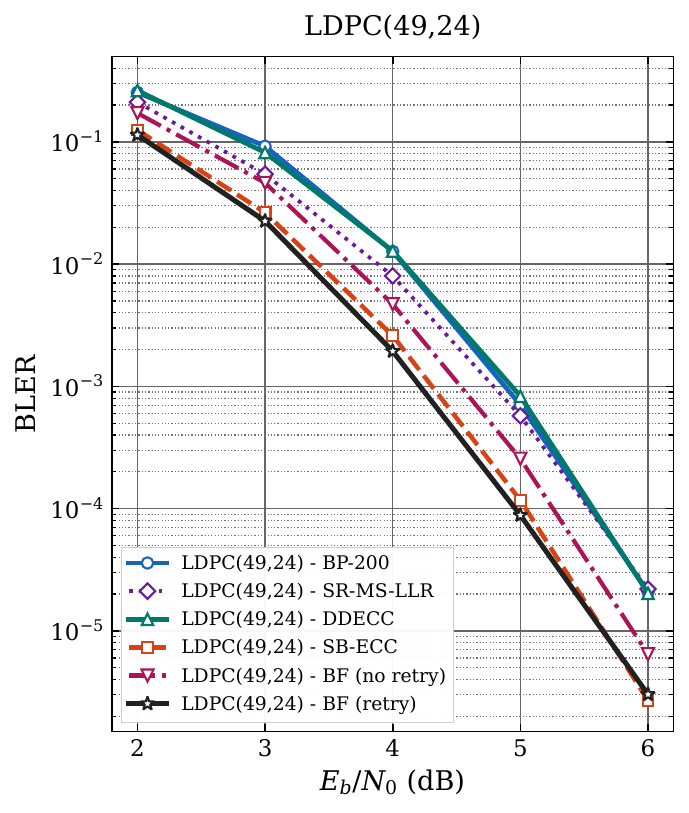}
       \includegraphics[width=0.37\linewidth]{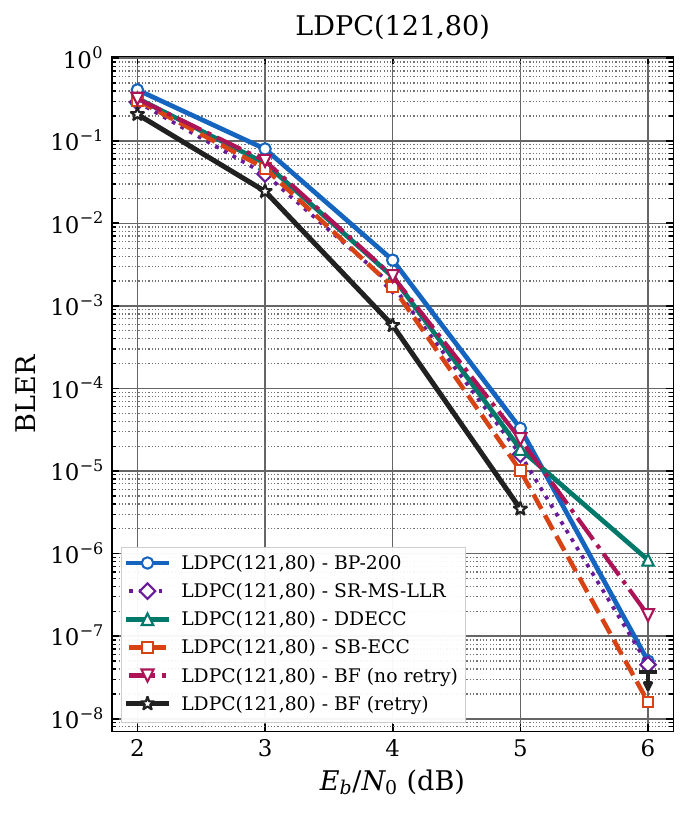}
       \caption{
       BLER versus $E_b/N_0$ for LDPC$(49,24)$ (left) and LDPC$(121,80)$ (right).
       Comparisons include BeliefFlow with and without retry decoding, BP and SR-MS-LLR (at most $200$ iterations),
       DDECC, and SB-ECC.
       The DDECC and SB-ECC curves were digitized from Fig.~3 of \citet{helvits2026score}.
       }
       \label{fig:bler-curves}
\end{figure}

\Cref{fig:bler-curves} compares the BLER curves of BeliefFlow with and without retry decoding
on LDPC$(49,24)$ and LDPC$(121,80)$.
The baselines include BP and SR-MS-LLR with at most $200$ iterations,
as well as the neural decoders DDECC and SB-ECC~\citep{choukroun2023denoising,helvits2026score}.
At $6\,\mathrm{dB}$ on LDPC$(121,80)$, the horizontal cap marks the upper endpoint
of the two-sided $95\%$ BLER confidence interval for zero observed
frame errors over $10^8$ decoded codewords. The downward arrow length is schematic.

\FloatBarrier
\subsection{Experiments on training with different solvers and step sizes}\label{app:training-solver}
We evaluate Euler and DOPRI5 as alternatives to RK4 during training.
\Cref{tab:solver-solver} reports results with matched training
and inference solvers on LDPC$(49,24)$ and MacKay$(96,48)$
at $E_b/N_0\in\{4,5,6\}\,\mathrm{dB}$.
Euler achieves scores broadly comparable to those of RK4,
with differences of at most $0.31$ in $-\ln(\mathrm{BER})$.
Some DOPRI5 training runs encountered non-finite values during
adjoint integration. No such failures were observed with RK4 or Euler.
We repeated DOPRI5 training using different random seeds and, for each code, report results
from a run that successfully completed the full $800$-epoch schedule.
These models nevertheless yield lower scores than the default
RK4 models trained for the same number of epochs.

\begin{table}[htbp!]
  \definecolor{heathigh}{HTML}{D55E00}
  \definecolor{heatlow}{HTML}{0072B2}
  \providecommand{\relheat}[2]{}
  \renewcommand{\relheat}[2]{%
    \pgfmathsetmacro{\relscore}{#1/#2}%
    \pgfmathtruncatemacro{\heatpct}{min(80,round(250*abs(\relscore-1)))}%
    \ifdim\relscore pt<1pt
      \edef\heatcolor{heatlow!\heatpct!white}%
    \else
      \edef\heatcolor{heathigh!\heatpct!white}%
    \fi
    \expandafter\cellcolor\expandafter{\heatcolor}#1%
  }
  \providecommand{\relheatit}[2]{}
  \renewcommand{\relheatit}[2]{%
    \pgfmathsetmacro{\relscore}{#1/#2}%
    \pgfmathtruncatemacro{\heatpct}{min(80,round(250*abs(\relscore-1)))}%
    \ifdim\relscore pt<1pt
      \edef\heatcolor{heatlow!\heatpct!white}%
    \else
      \edef\heatcolor{heathigh!\heatpct!white}%
    \fi
    \expandafter\cellcolor\expandafter{\heatcolor}\textsl{#1}%
  }
    \centering
    \caption{Decoding performance ($-\ln(\mathrm{BER})$) with
  matched training and inference solvers.
  Cell colors indicate relative score differences from RK4/RK4.}
    \label{tab:solver-solver}
    \small
    \setlength{\tabcolsep}{4pt}
    \begin{tabular}{r*{9}{c}}
      \toprule
        & \multicolumn{3}{c}{Euler/Euler}
        & \multicolumn{3}{c}{RK4/RK4}
        & \multicolumn{3}{c}{DOPRI5/DOPRI5} \\
      \cmidrule(lr){2-4}
      \cmidrule(lr){5-7}
      \cmidrule(lr){8-10}
        Code$(n,k)$& 4 & 5 & 6
        & 4 & 5 & 6
        & 4 & 5 & 6 \\
      \midrule
      LDPC$(49,24)$
        & \relheat{7.82}{8.11} & \relheat{10.88}{11.19} & \relheat{14.48}{14.54}
        & 8.11 & 11.19 & 14.54
        & \relheat{7.63}{8.11} & \relheat{10.58}{11.19} & \relheat{13.37}{14.54} \\
      MacKay$(96,48)$
        & \relheat{10.07}{10.20} & \relheat{13.30}{13.33} & \relheat{16.31}{16.34}
        & 10.20 & 13.33 & 16.34
        & \relheat{9.74}{10.20} & \relheat{13.10}{13.33} & \relheat{16.04}{16.34} \\
      \bottomrule
    \end{tabular}
  \end{table}

We also evaluate different integration step sizes $\Delta t$
during training and inference.
Each entry in \cref{tab:training-stepsize} is obtained by training
and testing with the step size indicated in the corresponding column.
For each setting, the integration horizons are set to
$T_{\mathrm{train}}=50\times\Delta t$ and $T_{\mathrm{test}}=200\times\Delta t$.
This gives $50$ integration steps during training and at most
$200$ integration steps per decoding attempt at test time.
The default step size $\Delta t=0.1$ corresponds to
$T_{\mathrm{train}}=5$ and $T_{\mathrm{test}}=20$,
as in the main experiments.

\begin{table}[htbp!]
  \definecolor{heathigh}{HTML}{D55E00}
  \definecolor{heatlow}{HTML}{0072B2}
  \providecommand{\relheat}[2]{}
  \renewcommand{\relheat}[2]{%
    \pgfmathsetmacro{\relscore}{#1/#2}%
    \pgfmathtruncatemacro{\heatpct}{min(80,round(250*abs(\relscore-1)))}%
    \ifdim\relscore pt<1pt
      \edef\heatcolor{heatlow!\heatpct!white}%
    \else
      \edef\heatcolor{heathigh!\heatpct!white}%
    \fi
    \expandafter\cellcolor\expandafter{\heatcolor}#1%
  }
  \centering
  \caption{Decoding performance ($-\ln(\mathrm{BER})$) at $E_b/N_0=4\,\mathrm{dB}$ with
  matched training and inference step sizes for the RK4 solver.
  The integration horizons are $T_{\mathrm{train}}=50\Delta t$
  and $T_{\mathrm{test}}=200\Delta t$.
  The default setting ($\Delta t=0.1$) is bold.
  Cell colors indicate relative score differences from the default setting.}
  \label{tab:training-stepsize}
  \small
  \begin{tabular}{r*{7}{c}}
    \toprule
    $\Delta t=$
    & 0.05 & \textbf{0.1} & 0.2 & 0.4
    & 0.6 & 0.8 & 1 \\
    \midrule
    LDPC$(49,24)$
    & \relheat{8.16}{8.11} & \textbf{8.11}
    & \relheat{7.81}{8.11} & \relheat{2.87}{8.11}
    & \relheat{2.81}{8.11} & \relheat{0.67}{8.11}
    & \relheat{0.67}{8.11} \\
    MacKay$(96,48)$
    & \relheat{10.24}{10.20} & \textbf{10.20}
    & \relheat{9.73}{10.20} & \relheat{3.32}{10.20}
    & \relheat{2.84}{10.20} & \relheat{2.84}{10.20}
    & \relheat{0.70}{10.20} \\
    \bottomrule
  \end{tabular}
\end{table}

As shown in \cref{tab:training-stepsize}, $\Delta t=0.05$
yields decoding scores close to those of the default setting.
Increasing the step size to $\Delta t=0.2$ reduces
$-\ln(\mathrm{BER})$ by $0.30$ and $0.47$ on
LDPC$(49,24)$ and MacKay$(96,48)$, respectively.
Further increases to $\Delta t\geq0.4$ lead to substantial
performance degradation on both codes.
A comparison with \cref{tab:step-size} suggests that
using large step sizes during training is more detrimental than using them only at inference.
Specifically, training with $\Delta t\in[0.4,1]$ produces a much sharper decline in decoding performance
than observed in the inference-only experiment.

\subsection{Coupling between decoder training and retry perturbations}
\label{app:coupling}

We compare three configurations on the six codes at $E_b/N_0\in\{4,5\}\,\mathrm{dB}$.
``No bank (F-Retry)'' is trained without feature perturbations and introduces frozen-bank
perturbations only during retries.
``BF (F-Retry)'' is the default frozen-bank decoder (BF-F in \cref{tab:ablation-rpe}).
``BF (R-Retry)'' uses frozen-bank perturbations
during training, but uniform retry perturbations with the same mean and variance as the frozen-bank perturbations.

\begin{table}[htbp!]
  \definecolor{heathigh}{HTML}{D55E00}
  \definecolor{heatlow}{HTML}{0072B2}
  \providecommand{\relheat}[2]{}
  \renewcommand{\relheat}[2]{%
    \pgfmathsetmacro{\relscore}{#1/#2}%
    \pgfmathtruncatemacro{\heatpct}{min(80,round(250*abs(\relscore-1)))}%
    \ifdim\relscore pt<1pt
      \edef\heatcolor{heatlow!\heatpct!white}%
    \else
      \edef\heatcolor{heathigh!\heatpct!white}%
    \fi
    \expandafter\cellcolor\expandafter{\heatcolor}#1%
  }
  \centering
  \caption{Coupling between decoder training and retry perturbations.
  F-Retry uses frozen-bank perturbations for retry attempts,
  whereas R-Retry samples uniform perturbations matched to their mean
  and variance.
  Results are reported as $-\ln(\mathrm{BER})$ at
  $E_b/N_0\in\{4,5\}\,\mathrm{dB}$.
  Cell colors indicate relative score differences from the default
  ``BF (F-Retry)'' configuration.}
  \label{tab:bank-retry-comparison}
  \small
  \setlength{\tabcolsep}{4pt}
  \begin{tabularx}{.8\linewidth}{r*{6}{>{\centering\arraybackslash}X}}
    \toprule
    & \multicolumn{2}{c}{No bank (F-Retry)}
    & \multicolumn{2}{c}{BF (F-Retry)}
    & \multicolumn{2}{c}{BF (R-Retry)} \\
    \cmidrule(lr){2-3}
    \cmidrule(lr){4-5}
    \cmidrule(lr){6-7}
    Code$(n,k)$
    & 4 & 5 & 4 & 5 & 4 & 5 \\
    \midrule
    LDPC$(49,24)$
    & \relheat{7.40}{8.11} & \relheat{10.52}{11.19}
    & 8.11 & 11.19
    & \relheat{8.10}{8.11} & \relheat{11.19}{11.19} \\
    LDPC$(121,60)$
    & \relheat{4.15}{8.24} & \relheat{6.71}{13.10}
    & 8.24 & 13.10
    & \relheat{7.82}{8.24} & \relheat{12.93}{13.10} \\
    LDPC$(121,70)$
    & \relheat{5.04}{9.39} & \relheat{7.88}{14.24}
    & 9.39 & 14.24
    & \relheat{9.55}{9.39} & \relheat{14.29}{14.24} \\
    LDPC$(121,80)$
    & \relheat{5.09}{10.03} & \relheat{6.89}{15.19}
    & 10.03 & 15.19
    & \relheat{10.05}{10.03} & \relheat{15.40}{15.19} \\
    MacKay$(96,48)$
    & \relheat{7.38}{10.20} & \relheat{10.96}{13.33}
    & 10.20 & 13.33
    & \relheat{10.24}{10.20} & \relheat{13.13}{13.33} \\
    CCSDS$(128,64)$
    & \relheat{3.78}{10.77} & \relheat{5.42}{16.28}
    & 10.77 & 16.28
    & \relheat{11.32}{10.77} & \relheat{17.64}{16.28} \\
    \bottomrule
  \end{tabularx}
\end{table}

As shown in \cref{tab:bank-retry-comparison}, ``No bank (F-Retry)'' underperforms the default in all $12$ code/SNR settings,
with score reductions of $0.67$-$10.86$.
This highlights the importance of training with feature perturbations before applying perturbation-based retries.
Replacing frozen-bank retry perturbations with moment-matched
uniform samples produces much smaller changes.
This suggests that the decoder learns to accommodate feature perturbations without depending on the exact frozen-bank
entries used for retries.

Together with \cref{tab:ablation-rpe},
these results suggest that training with perturbations supports effective retry decoding,
despite its mixed effects on single-attempt performance.

\subsection{Results on different retry voting strategies}

When accepted retry candidates are available, the default decoder
forms the final prediction by bitwise majority voting.
Although each accepted candidate satisfies the parity-and-confidence
test in \cref{eq:pcs}, the resulting word may violate the parity checks.
We compare this strategy with framewise voting, which selects
the most frequently occurring decoded word among the accepted candidates.
This ensures a valid codeword whenever at least one candidate is accepted.

\label{app:bit-frame-voting}
\begin{table}[htbp!]
  \centering
  \caption{Comparison of bitwise and framewise voting for
  BeliefFlow's retry decoding at $E_b/N_0=4\,\mathrm{dB}$.
  Empirical BER and BLER are reported.}
  \label{tab:voting-comparison}
  \small
  \setlength{\tabcolsep}{3pt}
  \sisetup{
    exponent-mode = scientific,
    exponent-product = \times,
    table-number-alignment = center
  }
  \begin{tabular}{@{}r*{2}{S[table-format=1.2e-2]}|*{2}{S[table-format=1.2e-2]}@{}}
    \toprule
    Code$(n,k)$
    & {BER (bit vote)}
    & {BER (frame vote)}
    & {BLER (bit vote)}
    & {BLER (frame vote)}
     \\
    \midrule
    LDPC$(49,24)$
    & 3.00E-04 & 2.97E-04 & 1.92E-03 & 1.88E-03 \\
    LDPC$(121,60)$
    & 2.68E-04 & 2.68E-04 & 2.56E-03 & 2.56e-03 \\
    LDPC$(121,70)$
    & 8.15E-05 & 8.17E-05 & 8.98E-04 & 8.98E-04 \\
    LDPC$(121,80)$
    & 4.47E-05 & 4.47E-05 & 5.82E-04 & 5.82E-04 \\
    MacKay$(96,48)$
    & 3.90E-05 & 3.91E-05 & 4.28E-04 & 4.28E-04 \\
    CCSDS$(128,64)$
    & 2.03E-05 & 2.03E-05 & 1.90E-04 & 1.90E-04 \\
    \bottomrule
  \end{tabular}
\end{table}

As shown in \cref{tab:voting-comparison}, framewise and bitwise
voting yield comparable BER and BLER across the six codes at
$E_b/N_0=4\,\mathrm{dB}$.
The results for both strategies are obtained from the same test runs,
which differ from those used for \cref{tab:detailed-performance}.
Consequently, the reported BER and BLER may differ slightly
between the two tables.

\subsection{Effect of the kinetic-energy regularization term}\label{app:kinetic-energy}
We evaluate the effect of the kinetic-energy regularization term
in \cref{eq:totalloss} by setting the regularization weight
$\lambda$ to $0$ and $1$.
Experiments are conducted on LDPC$(49,24)$ and MacKay$(96,48)$
at $E_b/N_0\in\{4,5,6\}\,\mathrm{dB}$.
For each setting, we evaluate the decoding performance both with
and without retries and report the results in \cref{tab:kinetic-energy}.

As shown in \cref{tab:kinetic-energy}, the two settings yield
similar decoding performance at $4\,\mathrm{dB}$.
At $5$ and $6\,\mathrm{dB}$, $\lambda=1$ generally achieves
higher $-\ln(\mathrm{BER})$, although the improvement is modest.

\begin{table}[htb!]
  \definecolor{heathigh}{HTML}{D55E00}
  \definecolor{heatlow}{HTML}{0072B2}
  \providecommand{\relheat}[2]{}
  \renewcommand{\relheat}[2]{%
    \pgfmathsetmacro{\relscore}{#1/#2}%
    \pgfmathtruncatemacro{\heatpct}{min(80,round(250*abs(\relscore-1)))}%
    \ifdim\relscore pt<1pt
      \edef\heatcolor{heatlow!\heatpct!white}%
    \else
      \edef\heatcolor{heathigh!\heatpct!white}%
    \fi
    \expandafter\cellcolor\expandafter{\heatcolor}#1%
  }
  \centering
  \small
  \caption{
  Effect of kinetic-energy regularization.
  Results are reported as $-\ln(\mathrm{BER})$.
  Cell colors indicate relative score differences from the corresponding
  $\lambda=1$ baseline under the same retry setting.
  ``no retry, $\lambda=0$'' denotes BeliefFlow with $\lambda=0$
  and without retry decoding; the other labels follow the same convention.
  }
  \label{tab:kinetic-energy}
  \setlength{\tabcolsep}{3pt}
  \begin{tabularx}{0.9\linewidth}{r*{12}{>{\centering\arraybackslash}X}}
    \toprule
    & \multicolumn{3}{c}{no retry, $\lambda=0$}
    & \multicolumn{3}{c}{no retry, $\lambda=1$}
    & \multicolumn{3}{c}{retry, $\lambda=0$}
    & \multicolumn{3}{c}{retry, $\lambda=1$} \\
    \cmidrule(lr){2-4}
    \cmidrule(lr){5-7}
    \cmidrule(lr){8-10}
    \cmidrule(lr){11-13}
    Code$(n,k)$
    & 4 & 5 & 6
    & 4 & 5 & 6
    & 4 & 5 & 6
    & 4 & 5 & 6 \\
    \midrule
    LDPC$(49,24)$
      & \relheat{7.40}{7.39} & \relheat{10.11}{10.32} & \relheat{13.77}{14.00}
      & 7.39 & 10.32 & 14.00
      & \relheat{8.11}{8.11} & \relheat{11.15}{11.19} & \relheat{14.68}{14.54}
      & 8.11 & 11.19 & 14.54 \\
    MacKay$(96,48)$
      & \relheat{9.35}{9.29} & \relheat{12.71}{12.81} & \relheat{15.85}{15.97}
      & 9.29 & 12.81 & 15.97
      & \relheat{10.30}{10.20} & \relheat{13.19}{13.33} & \relheat{16.01}{16.34}
      & 10.20 & 13.33 & 16.34 \\
    \bottomrule
  \end{tabularx}%
\end{table}

\subsection{Ablation study of variable-node attention and check-node gating}
\label{app:attention-ablation}
We evaluate the contributions of the variable-node aggregation attention
and the check-node aggregation gate in BeliefFlow.
Three ablated variants are compared with the full model.
The ``no v-attn'' variant disables the variable-node attention,
while ``no c-gate'' disables the check-node gate.
The ``no attn/gate'' variant disables both components.
When either component is disabled, its message weights are fixed to $1$.
This yields an unweighted sum at variable nodes and ungated aggregation
at check nodes, following the corresponding BP aggregation rules.
Experiments are conducted on LDPC$(49,24)$ and MacKay$(96,48)$
at $E_b/N_0\in\{4,5,6\}\,\mathrm{dB}$.
We evaluate each variant both with and without retry decoding
to examine whether the effects of these components persist under retries.

Without retry decoding, removing both components reduces
$-\ln(\mathrm{BER})$ by $0.38$--$0.89$ relative to the full model,
as shown in \cref{tab:ablation-attn-no-retry}.
Removing only the variable-node attention also reduces performance
across all evaluated settings, with decreases ranging from
$0.13$ to $0.65$.
The effect of the check-node gate is less consistent.
Removing it produces mixed results on LDPC$(49,24)$
and improves performance on MacKay$(96,48)$ at all three SNRs.

With retry decoding, removing the variable-node attention still
reduces performance across all evaluated settings,
as reported in \cref{tab:ablation-attn-retry}.
Removing both components also yields lower scores throughout,
with the largest decrease of $1.10$ occurring for LDPC$(49,24)$
at $5\,\mathrm{dB}$.
Removing only the check-node gate again improves performance
on MacKay$(96,48)$ at all three SNRs,
while its effect on LDPC$(49,24)$ varies with SNR.

\begin{table}[htb!]
  \definecolor{heathigh}{HTML}{D55E00}
  \definecolor{heatlow}{HTML}{0072B2}
  \providecommand{\relheat}[2]{}
  \renewcommand{\relheat}[2]{%
    \pgfmathsetmacro{\relscore}{#1/#2}%
    \pgfmathtruncatemacro{\heatpct}{min(80,round(250*abs(\relscore-1)))}%
    \ifdim\relscore pt<1pt
      \edef\heatcolor{heatlow!\heatpct!white}%
    \else
      \edef\heatcolor{heathigh!\heatpct!white}%
    \fi
    \expandafter\cellcolor\expandafter{\heatcolor}#1%
  }
  \centering
  \small
  \caption{
  Ablation study of variable-node attention and check-node gating
  without retry decoding.
  ``v-attn'' denotes variable-node attention, ``c-gate'' denotes
  check-node gating, and ``no attn/gate'' disables both components.
  Results are reported as $-\ln(\mathrm{BER})$.
  Cell colors indicate relative score differences from the full model
  without retries.
  }
  \label{tab:ablation-attn-no-retry}
  \setlength{\tabcolsep}{3pt}
    \begin{tabular}{@{}r*{12}{c}@{}}
      \toprule
      & \multicolumn{3}{c}{no retry, no attn/gate}
      & \multicolumn{3}{c}{no retry, no c-gate}
      & \multicolumn{3}{c}{no retry, no v-attn}
      & \multicolumn{3}{c}{no retry} \\
      \cmidrule(lr){2-4}
      \cmidrule(lr){5-7}
      \cmidrule(lr){8-10}
      \cmidrule(lr){11-13}
      Code$(n,k)$
      & 4 & 5 & 6
      & 4 & 5 & 6
      & 4 & 5 & 6
      & 4 & 5 & 6 \\
      \midrule
      LDPC$(49,24)$
        & \relheat{6.80}{7.39} & \relheat{9.47}{10.32} & \relheat{13.21}{14.00}
        & \relheat{7.43}{7.39} & \relheat{10.24}{10.32} & \relheat{13.88}{14.00}
        & \relheat{6.97}{7.39} & \relheat{9.67}{10.32} & \relheat{13.39}{14.00}
        & \relheat{7.39}{7.39} & \relheat{10.32}{10.32} & \relheat{14.00}{14.00} \\
      MacKay$(96,48)$
        & \relheat{8.91}{9.29} & \relheat{12.18}{12.81} & \relheat{15.08}{15.97}
        & \relheat{9.50}{9.29} & \relheat{13.07}{12.81} & \relheat{16.13}{15.97}
        & \relheat{9.13}{9.29} & \relheat{12.56}{12.81} & \relheat{15.84}{15.97}
        & \relheat{9.29}{9.29} & \relheat{12.81}{12.81} & \relheat{15.97}{15.97} \\
      \bottomrule
    \end{tabular}%
\end{table}

\begin{table}[htb!]
  \definecolor{heathigh}{HTML}{D55E00}
  \definecolor{heatlow}{HTML}{0072B2}
  \providecommand{\relheat}[2]{}
  \renewcommand{\relheat}[2]{%
    \pgfmathsetmacro{\relscore}{#1/#2}%
    \pgfmathtruncatemacro{\heatpct}{min(80,round(250*abs(\relscore-1)))}%
    \ifdim\relscore pt<1pt
      \edef\heatcolor{heatlow!\heatpct!white}%
    \else
      \edef\heatcolor{heathigh!\heatpct!white}%
    \fi
    \expandafter\cellcolor\expandafter{\heatcolor}#1%
  }
  \centering
  \small
  \caption{
  Ablation study of variable-node attention and check-node gating
  with retry decoding.
  ``v-attn'' denotes variable-node attention, ``c-gate'' denotes
  check-node gating, and ``no attn/gate'' disables both components.
  Results are reported as $-\ln(\mathrm{BER})$.
  Cell colors indicate relative score differences from the full model
  with retries.
  }
  \label{tab:ablation-attn-retry}
  \setlength{\tabcolsep}{3pt}
    \begin{tabular}{@{}r*{12}{c}@{}}
        \toprule
        & \multicolumn{3}{c}{no attn/gate}
        & \multicolumn{3}{c}{no c-gate}
        & \multicolumn{3}{c}{no v-attn}
        & \multicolumn{3}{c}{BeliefFlow} \\
        \cmidrule(lr){2-4}
        \cmidrule(lr){5-7}
        \cmidrule(lr){8-10}
        \cmidrule(lr){11-13}
        Code$(n,k)$
        & 4 & 5 & 6
        & 4 & 5 & 6
        & 4 & 5 & 6
        & 4 & 5 & 6 \\
        \midrule
        LDPC$(49,24)$
        & \relheat{7.99}{8.11} & \relheat{10.09}{11.19} & \relheat{14.51}{14.54}
        & \relheat{8.23}{8.11} & \relheat{11.23}{11.19} & \relheat{14.40}{14.54}
        & \relheat{7.92}{8.11} & \relheat{10.85}{11.19} & \relheat{14.50}{14.54}
        & \relheat{8.11}{8.11} & \relheat{11.19}{11.19} & \relheat{14.54}{14.54} \\
        MacKay$(96,48)$
        & \relheat{10.19}{10.20} & \relheat{13.11}{13.33} & \relheat{15.96}{16.34}
        & \relheat{10.43}{10.20} & \relheat{13.47}{13.33} & \relheat{16.35}{16.34}
        & \relheat{10.12}{10.20} & \relheat{13.22}{13.33} & \relheat{16.08}{16.34}
        & \relheat{10.20}{10.20} & \relheat{13.33}{13.33} & \relheat{16.34}{16.34} \\
        \bottomrule
      \end{tabular}%
\end{table}

\subsection{Comparison with perturbation-based BP decoders}
\label{app:perturbation-bp-comparison}

\begin{table}[htbp!]
  \centering
  \caption{Empirical BER and BLER of NMS and BeliefFlow with
  and without retry decoding at
  $E_b/N_0\in\{4,5,6\}\,\mathrm{dB}$.
  NMS uses at most $200$ iterations per decoding attempt.
  Zero entries indicate no observed errors over
  $10^8$ decoded codewords.}
  \label{tab:perturbation-bp-comparison}
  \small
  \setlength{\tabcolsep}{2pt}
  \sisetup{
    mode = math,
    detect-weight = true,
    exponent-mode = scientific,
    exponent-product = \times,
    tight-spacing = true,
    table-number-alignment = center
  }
  \resizebox{\linewidth}{!}{%
  \begin{tabular}{@{}r*{8}{S[table-format=1.2e-2]}@{}}
    \toprule
    & \multicolumn{2}{c}{NMS-200}
    & \multicolumn{2}{c}{NMS-200 (retry)}
    & \multicolumn{2}{c}{BF (no retry)}
    & \multicolumn{2}{c}{BF (retry)} \\
    \cmidrule(lr){2-3}
    \cmidrule(lr){4-5}
    \cmidrule(lr){6-7}
    \cmidrule(lr){8-9}
    Code$(n,k)$
    & {BER} & {BLER}
    & {BER} & {BLER}
    & {BER} & {BLER}
    & {BER} & {BLER} \\
    \midrule

    &\multicolumn{8}{c}{$E_b/N_0=4\,\mathrm{dB}$} \\
    \addlinespace[2pt]
    LDPC$(49,24)$
    & 1.82e-03 & 1.19e-02
    & 1.96e-04 & 1.08e-03
    & 6.19e-04 & 4.70e-03
    & 3.00e-04 & 1.94e-03 \\
    LDPC$(121,80)$
    & 2.91e-04 & 3.86e-03
    & 1.76e-05 & 1.80e-04
    & 1.45e-04 & 2.29e-03
    & 4.42e-05 & 5.80e-04 \\
    MacKay$(96,48)$
    & 3.06e-04 & 3.62e-03
    & 2.06e-05 & 2.56e-04
    & 9.20e-05 & 1.17e-03
    & 3.73e-05 & 4.28e-04 \\
    CCSDS$(128,64)$
    & 2.09e-04 & 1.90e-03
    & 5.20E-06 & 3.91E-05
    & 1.66e-04 & 1.91e-03
    & 2.10e-05 & 1.96e-04 \\
    \midrule

    &\multicolumn{8}{c}{$E_b/N_0=5\,\mathrm{dB}$} \\
    \addlinespace[2pt]
    LDPC$(49,24)$
    & 1.16e-04 & 8.01e-04
    & 1.35e-05 & 7.29e-05
    & 3.30e-05 & 2.56e-04
    & 1.38e-05 & 8.84e-05 \\
    LDPC$(121,80)$
    & 2.74e-06 & 3.69e-05
    & 7.71e-08 & 8.50e-07
    & 1.37e-06 & 2.43e-05
    & 2.54e-07 & 3.48e-06 \\
    MacKay$(96,48)$
    & 8.68e-06 & 1.15e-04
    & 1.32e-06 & 1.92e-05
    & 2.72e-06 & 4.54e-05
    & 1.62e-06 & 2.29e-05 \\
    CCSDS$(128,64)$
    & 1.28e-06 & 1.32e-05
    & 7.11E-09 & 6.00E-08
    & 1.52e-06 & 2.29e-05
    & 8.54e-08 & 9.60e-07 \\
    \midrule

    &\multicolumn{8}{c}{$E_b/N_0=6\,\mathrm{dB}$} \\
    \addlinespace[2pt]
    LDPC$(49,24)$
    & 2.88e-06 & 2.02e-05
    & 4.58e-07 & 2.50e-06
    & 8.30e-07 & 6.45e-06
    & 4.84e-07 & 3.02e-06 \\
    LDPC$(121,80)$
    & 4.38e-09 & 7.00e-08
    & 9.92e-10 & 1.00e-08
    & 2.07e-09 & 1.80e-07
    & 0 & 0 \\
    MacKay$(96,48)$
    & 1.46e-07 & 2.20e-06
    & 7.38e-08 & 1.15e-06
    & 1.15e-07 & 2.35e-06
    & 8.00e-08 & 1.24e-06 \\
    CCSDS$(128,64)$
    & 2.97e-09 & 4.00e-08
    & 0 & 0
    & 2.22e-08 & 5.80e-07
    & 0 & 0 \\
    \bottomrule
  \end{tabular}%
  }
\end{table}

We compare BeliefFlow with and without retry decoding against
normalized min-sum (NMS) baselines.
The NMS retry strategy is adapted from the noise-assisted
decoding approach in \citet{gao2022noise}.
NMS approximates the BP check-node update using a scaled
min-sum rule.

For NMS-200 (retry), retries are triggered when the initial,
unperturbed decoding attempt fails the parity checks.
The total budget is $256$ decoding attempts.
Each retry adds a fresh, independent perturbation vector to
the original received signal, with i.i.d. entries drawn from tuned Gaussian noise
$\mathcal{N}(0,0.16\sigma_{\mathrm{channel}}^2)$.
Each parity-valid decoding output contributes one candidate,
with repeated codewords retained for framewise voting.
Retries stop after collecting $20$ accepted candidates or
exhausting the attempt budget.
Both NMS variants use at most $200$ iterations per decoding
attempt, and the single-attempt baseline is denoted NMS-200.
The NMS normalization factor is set to $0.75$ for both NMS variants.

As shown in \cref{tab:perturbation-bp-comparison},
retry decoding reduces both empirical BER and BLER for
NMS and BeliefFlow across all evaluated codes and SNRs.
However, the relative gains are generally larger for NMS
than for BeliefFlow, motivating further refinement of
BeliefFlow's retry strategy.

\subsection{Comparison with OSD-based decoders}
\label{app:OSD-decoder-comparison}

Ordered statistics decoding (OSD) can approach maximum-likelihood (ML)
performance for linear block codes when sufficiently large candidate
lists are used~\citep{fossorier1995soft,fossorier2001iterative}.
We compare BeliefFlow with standalone OSD~\citep{fossorier1995soft},
BP-OSD~\citep{fossorier2001iterative}, and standalone BP.
BP-OSD uses posterior log-likelihood ratios from BP to guide
OSD candidate generation following an unsuccessful BP decoding attempt.
Both the standalone BP baseline and the BP stage of BP-OSD
use at most $200$ iterations.
Experiments are conducted on LDPC$(49,24)$, LDPC$(121,80)$,
MacKay$(96,48)$, and CCSDS$(128,64)$ at
$E_b/N_0\in\{4,5,6\}\,\mathrm{dB}$.

BeliefFlow uses a retry pool of $N_{\mathrm{retry}}=256$ trajectories.
To obtain a comparable nominal candidate budget, both OSD variants
use order-$2$ decoding restricted to a search window of $23$ positions.
This yields
$1+23+\binom{23}{2}=277$ candidates,
slightly more than BeliefFlow's retry pool.
However, approximately matched candidate counts do not imply equal
computational cost.
OSD candidate evaluation and BeliefFlow retry decoding involve
different computations and are executed on different hardware platforms,
complicating direct comparisons of computational cost and runtime.

\begin{table}[htbp!]
  \centering
  \caption{Empirical BER and BLER of OSD, BP-200,
  BP-200 OSD, and BeliefFlow with retry decoding at
  $E_b/N_0\in\{4,5,6\}\,\mathrm{dB}$.
  Zero entries indicate no observed errors over $1.0\times 10^8$ decoded codewords.}
  \label{tab:osd-comparison}
  \small
  \setlength{\tabcolsep}{2pt}
  \sisetup{
    mode = math,
    detect-weight = true,
    exponent-mode = scientific,
    exponent-product = \times,
    tight-spacing = true,
    table-number-alignment = center
  }
  \resizebox{\linewidth}{!}{%
  \begin{tabular}{@{}r*{8}{S[table-format=1.2e-1]}@{}}
    \toprule
    & \multicolumn{2}{c}{OSD}
    & \multicolumn{2}{c}{BP-200}
    & \multicolumn{2}{c}{BP-200 OSD}
    & \multicolumn{2}{c}{BF (retry)} \\
    \cmidrule(lr){2-3}
    \cmidrule(lr){4-5}
    \cmidrule(lr){6-7}
    \cmidrule(lr){8-9}
    Code$(n,k)$
    & {BER} & {BLER}
    & {BER} & {BLER}
    & {BER} & {BLER}
    & {BER} & {BLER} \\
    \midrule

    &\multicolumn{8}{c}{$E_b/N_0=4\,\mathrm{dB}$} \\
    \addlinespace[2pt]
    LDPC$(49,24)$
    & \bfseries 1.43e-04 & \bfseries 7.61e-04
    & 1.97e-03 & 1.27e-02
    & 3.46e-04 & 1.57e-03
    & 3.00e-04 & 1.94e-03 \\
    LDPC$(121,80)$
    & 1.43e-03 & 1.27e-02
    & 2.93e-04 & 3.58e-03
    & 1.17e-04 & 9.45e-04
    & \bfseries 4.42e-05 & \bfseries 5.80e-04 \\
    MacKay$(96,48)$
    & 1.29e-03 & 8.73e-03
    & 1.98e-04 & 1.96e-03
    & 7.68e-05 & 5.46e-04
    & \bfseries 3.73e-05 & \bfseries 4.28e-04 \\
    CCSDS$(128,64)$
    & 3.55e-03 & 1.88e-02
    & 2.52e-04 & 2.15e-03
    & 1.09e-04 & 5.59e-04
    & \bfseries 2.10e-05 & \bfseries 1.96e-04 \\
    \midrule

    &\multicolumn{8}{c}{$E_b/N_0=5\,\mathrm{dB}$} \\
    \addlinespace[2pt]
    LDPC$(49,24)$
    & \bfseries 1.01e-05 & \bfseries 5.92e-05
    & 1.10e-04 & 7.05e-04
    & 2.67e-05 & 1.31e-04
    & 1.38e-05 & 8.84e-05 \\
    LDPC$(121,80)$
    & 2.44e-04 & 2.40e-03
    & 2.58e-06 & 3.29e-05
    & 1.63e-06 & 1.32e-05
    & \bfseries 2.54e-07 & \bfseries 3.48e-06 \\
    MacKay$(96,48)$
    & 2.06e-04 & 1.48e-03
    & 6.76e-06 & 7.01e-05
    & 3.78e-06 & 3.73e-05
    & \bfseries 1.62e-06 & \bfseries 2.29e-05 \\
    CCSDS$(128,64)$
    & 8.00e-04 & 4.35e-03
    & 1.78e-06 & 1.75e-05
    & 1.38e-06 & 6.89e-06
    & \bfseries 8.54e-08 & \bfseries 9.60e-07 \\
    \midrule

    &\multicolumn{8}{c}{$E_b/N_0=6\,\mathrm{dB}$} \\
    \addlinespace[2pt]
    LDPC$(49,24)$
    & \bfseries 4.35e-07 & \bfseries 2.62e-06
    & 3.48e-06 & 2.08e-05
    & 1.11e-06 & 5.35e-06
    & 4.84e-07 & 3.02e-06 \\
    LDPC$(121,80)$
    & 2.21e-05 & 2.17e-04
    & 1.20e-08 & 5.00e-08
    & 3.47e-09 & 3.00e-08
    & \bfseries 0 & \bfseries 0 \\
    MacKay$(96,48)$
    & 3.13e-05 & 2.20e-04
    & 1.86e-07 & 2.36e-06
    & 1.70e-07 & 1.95e-06
    & \bfseries 8.00e-08 & \bfseries 1.24e-06 \\
    CCSDS$(128,64)$
    & 1.13e-04 & 6.19e-04
    & 4.69e-09 & 6.00e-08
    & 5.31e-09 & 3.00e-08
    & \bfseries 0 & \bfseries 0 \\
    \bottomrule
  \end{tabular}%
  }
\end{table}

The BER and BLER results are reported in \cref{tab:osd-comparison}.
On LDPC$(49,24)$, standalone OSD achieves the lowest BER and BLER
at all three SNRs.
The fixed-order, window-restricted search may be particularly
effective for this relatively short code.
BeliefFlow nevertheless achieves lower BER than BP-OSD
at all three SNRs, and lower BLER at $5$ and $6\,\mathrm{dB}$.

On the three longer codes, standalone OSD yields higher BER
and BLER than BP-200 throughout the evaluated SNR range.
The limited decoding order and search window may contribute
to this performance gap as the number of information bits increases.
BeliefFlow achieves the lowest empirical BER and BLER among
the compared decoders in all nine code/SNR settings for these codes.

\subsection{Preliminary results on longer codes}\label{app:long-code}
\begin{table}[htbp!]
    \centering
    \small
    \caption{
  Preliminary decoding results on longer LDPC codes,
  reported as $-\ln(\mathrm{BER})$ at
  $E_b/N_0\in\{4,5\}\,\mathrm{dB}$.
  The models for WRAN$(384,320)$ and LDPC$(648,540)$ are trained
  for $400$ epochs, and the model for LDPC$(1056,880)$ for $200$ epochs.
  Flooding BP uses at most $200$ iterations.
  ``BF (no retry)'' denotes BeliefFlow without retry decoding.
  }
    \label{tab:long-code}
    \begin{tabular}{rcccccc}
      \toprule
        & \multicolumn{2}{c}{BP (200 its)}
        & \multicolumn{2}{c}{BF (no retry)}
        & \multicolumn{2}{c}{BeliefFlow} \\
      \cmidrule(lr){2-3}
      \cmidrule(lr){4-5}
      \cmidrule(lr){6-7}
        Code$(n,k)$& 4 & 5 & 4 & 5 & 4 & 5 \\
      \midrule
      WRAN$(384,320)$
        &7.76 &12.06 & 7.96 & 12.16 & 8.61 & 12.84 \\
      LDPC$(648,540)$
        &8.85 &16.54 & 9.28 & 16.28 & 10.70 & 18.54 \\
      LDPC$(1056,880)$
        &11.42 &17.33 & 11.11 & 16.19 & 13.02 & 18.57 \\
      \bottomrule
    \end{tabular}
\end{table}
We evaluate BeliefFlow on three longer LDPC codes:
WRAN$(384,320)$, LDPC$(648,540)$, and LDPC$(1056,880)$.
To limit computational cost, the models for WRAN$(384,320)$
and LDPC$(648,540)$ are trained for $400$ epochs,
while the model for LDPC$(1056,880)$ is trained for $200$ epochs.
These schedules are one half and one quarter of the default
$800$-epoch schedule, respectively.
Each random feature bank contains exactly $n$ entries,
where $n$ denotes the codeword length.
At inference, we use $N_{\mathrm{retry}}=128$ retry trajectories
and a candidate-count stopping threshold of $K=10$,
both half their default values.

As shown in \cref{tab:long-code}, BeliefFlow without retries
achieves scores broadly comparable to those of flooding BP
with at most $200$ iterations at $E_b/N_0=4\,\mathrm{dB}$.
At $5\,\mathrm{dB}$, it slightly outperforms BP on WRAN$(384,320)$
but yields lower scores on LDPC$(648,540)$ and LDPC$(1056,880)$.
Retries improve the scores for all three codes at both SNRs.
With retries, BeliefFlow outperforms BP in all six code/SNR
settings, with gains of $0.78$--$2.00$ in $-\ln(\mathrm{BER})$.

\subsection{Confidence bounds when no bit errors are observed}
\label{app:zero-error-bound}
For evaluations with no observed bit errors, we report a
lower confidence bound on $-\ln(\mathrm{BER})$.
Let $N_{\mathrm{cw}}$ denote the number of evaluated
codewords and $n$ the codeword length.
The total number of evaluated coded bits is
$N_{\mathrm{bit}}=nN_{\mathrm{cw}}$.
Under a bitwise binomial model, the bit-error indicators
are independent Bernoulli variables with a common error
probability $p=\mathrm{BER}$.
The total number of bit errors therefore satisfies
\begin{equation}
    X\sim\operatorname{Binomial}(N_{\mathrm{bit}},p),
\end{equation}
and the probability of observing no errors is
\begin{equation}
    \Pr(X=0\mid p)=(1-p)^{N_{\mathrm{bit}}}.
\end{equation}

For $X=0$, the exact one-sided $100(1-\alpha)\%$ upper confidence limit on $p$ is obtained
by solving
\begin{equation}
    (1-p_{\mathrm{U}})^{N_{\mathrm{bit}}}=\alpha.
\end{equation}
Thus,
\begin{equation}
    p_{\mathrm{U}}=1-\alpha^{1/N_{\mathrm{bit}}}.
\end{equation}
Since $-\ln(p)$ is monotonically decreasing, this upper
limit yields a lower confidence limit on
$-\ln(\mathrm{BER})$.
Setting $\alpha=0.05$ gives
\begin{equation}
    L_{0.95}
    =-\ln\!\left(p_{\mathrm{U}}\right)
    =-\ln\!\left(1-0.05^{1/N_{\mathrm{bit}}}\right).
    \label{eq:zero-error-confidence-bound}
\end{equation}

For $N_{\mathrm{cw}}=1.0\times10^8$, the expression yields
$L_{0.95}\approx 22.12$ and $22.18$ for $n=121$ and $128$,
respectively, as reported in \cref{tab:main_comparison}.

It is worth noting that this bound is exact under the bitwise binomial model,
which assumes independent bit errors.

\subsection{Implementation details of the neural update}
\label{app:implementation}

This section specifies the normalization, feature transformations,
and numerical safeguards omitted from
\cref{fig:neural_continuous_time_message_propagation}.

\paragraph{Feature dimensions and multi-head operations.}
The message dimension is $d_m=128$, with $h=8$ attention heads
and $d_h=d_m/h=16$ features per head.
The variable- and check-node stages use separate query, key,
and value projections.
Head outputs are concatenated along the feature dimension.
After check-node aggregation, a linear output projection produces
the neural update target $f_\theta$.
The linear projections and feed-forward layers use no additive biases.

\paragraph{Normalization and residual feed-forward network.}
RMS normalization is applied independently to each edge feature:
\begin{equation}
    \operatorname{RMSNorm}_j(\bm x)
    =
    \bm\gamma_j \odot
    \frac{\bm x}{
        \sqrt{d_m^{-1}\|\bm x\|_2^2+\epsilon_{\mathrm{norm}}}
    },
    \qquad
    \epsilon_{\mathrm{norm}}=10^{-5}.
\end{equation}
Each normalization layer has its own learnable scale
$\bm\gamma_j$, initialized to an all-ones vector.

The integrated edge states are normalized before variable-node
attention.
Let $\bm z_{v\to c}$ denote the concatenated attention output
after adding the channel embedding and the projected endpoint
features.
The intermediate variable-to-check feature is
\begin{equation}
\begin{aligned}
    \bm m_{v\to c}
    &=
    \operatorname{RMSNorm}_2
    \left(
        \bm z_{v\to c}
        + \operatorname{sigmoid}(a)\,
          \operatorname{FFN}
          \bigl(\operatorname{RMSNorm}_1(\bm z_{v\to c})\bigr)
    \right),\\
    \operatorname{FFN}(\bm x)
    &= \bm W_2\operatorname{GELU}(\bm W_1\bm x).
\end{aligned}
\end{equation}
The FFN has dimensions $128\to512\to128$, and $a$ is
a learnable residual-scaling parameter.
No additional FFN is applied within the check-node stage
in this configuration.

\paragraph{Attention weights, gates, and offsets.}
Both stages aggregate over destination-excluded neighborhoods.
Variable-node attention uses dot-product scores scaled by
$1/\sqrt{d_h}$, followed by a softmax over the aggregation
neighborhood.
Check-node gates instead use unscaled dot products.
For destination edge $e$, neighboring edge $e'$, and head $r$,
\begin{equation}
\begin{aligned}
    g_{e,e'}^{(r)}
    &=
    2\operatorname{sigmoid}
    \left(
        {\bm q_e^{(r)}}^{\mathsf T}\bm k_{e'}^{(r)}
    \right),\\
    \bm u_{e,e'}^{(r)}
    &= g_{e,e'}^{(r)}\bm v_{e'}^{(r)},\\
    \bm z_{e,e'}^{(r)}
    &=
    \operatorname{sgn}(\bm u_{e,e'}^{(r)})
    \odot
    \max\left(
        |\bm u_{e,e'}^{(r)}|-\beta,\bm 0
    \right).
\end{aligned}
\end{equation}
The offset is therefore applied after gating.
The learnable scalar $\beta$ is initialized to $0.01$
and shared across heads and feature coordinates within the block.
No nonnegativity constraint is imposed on $\beta$.

\paragraph{Numerical evaluation of the check interaction.}
Before numerical safeguards, the element-wise check interaction
uses the box-plus
\begin{equation}\textstyle
    \mathop{\boxplus}_{i=1}^{s}(z_i) = 2
    \operatorname{atanh}
    \left(\prod_{i=1}^{s}\tanh ({z_i}/{2})\right),
\end{equation}
where $\boxplus$ denotes the conventional LLR-domain operator
defined in the main text.

Inputs are clipped to $[-10,10]$ before applying $\tanh$.
The resulting values are clipped to
$[-1+\epsilon_{\mathrm{num}},1-\epsilon_{\mathrm{num}}]$,
with $\epsilon_{\mathrm{num}}=10^{-5}$.
The product magnitude is evaluated by summing logarithms of
absolute values, floored at $\epsilon_{\mathrm{num}}$,
and then exponentiating.
Its sign is determined by the parity of the number of negative
inputs.
The product is clipped again before applying $\operatorname{atanh}$,
and empty aggregation neighborhoods return zero.
During inference, the ODE derivative is additionally clipped
element-wise to $[-10,10]$.

\paragraph{Other hyperparameters.}
Training uses the adjoint sensitivity method~\citep{chen2018neuralode},
which computes parameter gradients by integrating an augmented
adjoint system backward in time.
During both training and inference, the confidence parameter in \cref{eq:pcs}
is set to $\delta=0.1$.
The EMA decay rate in \cref{eq:ema} is set to $\rho=0.99$.
We use AdamW~\citep{loshchilov2018decoupled} with an initial
learning rate of $10^{-4}$, weight decay of $0.01$,
and a cosine annealing schedule.
For DOPRI5, both the absolute and relative tolerances
are set to $10^{-3}$.

\subsection{Model size and inference cost}\label{app:model-size}
BeliefFlow uses $0.34\,\mathrm{M}$ parameters at a
feature dimension of $128$, $N_{\mathrm{bank}}=128$, compared with approximately
$1.2\,\mathrm{M}$ for the six-layer, $128$-dimensional
ECCT and CrossMPT configurations used for short codes
\citep{choukroun2022ecct,park2025crossmpt}.
This corresponds to approximately $72\%$ fewer parameters.

\subsubsection{Inference-time distributions and retry decoding}\label{app:inference-time}

\begin{figure}[htbp!]
    \centering
    \begin{subfigure}{1\linewidth}
        \centering
        \includegraphics[width=.327\linewidth]{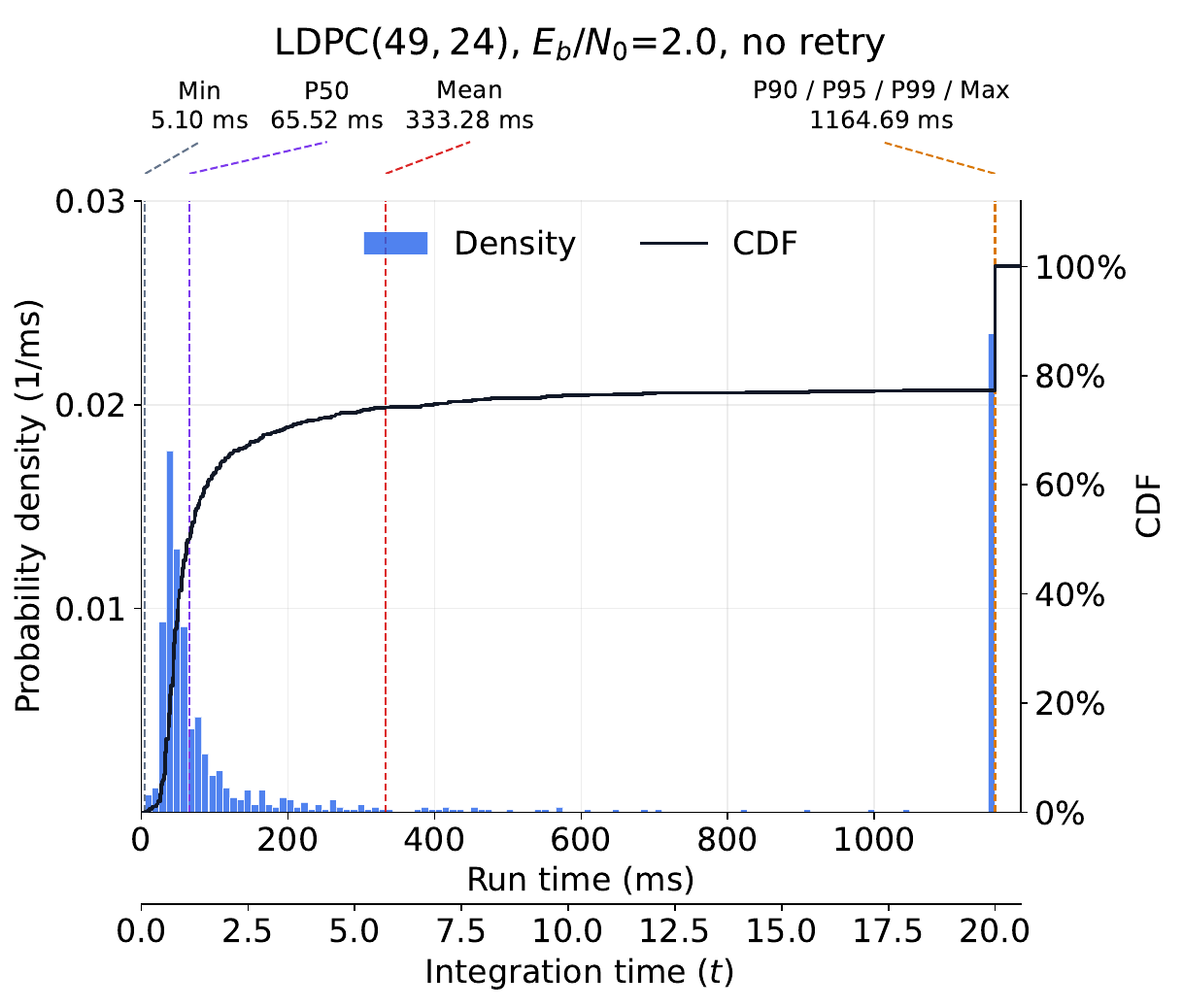}
        \includegraphics[width=.327\linewidth]{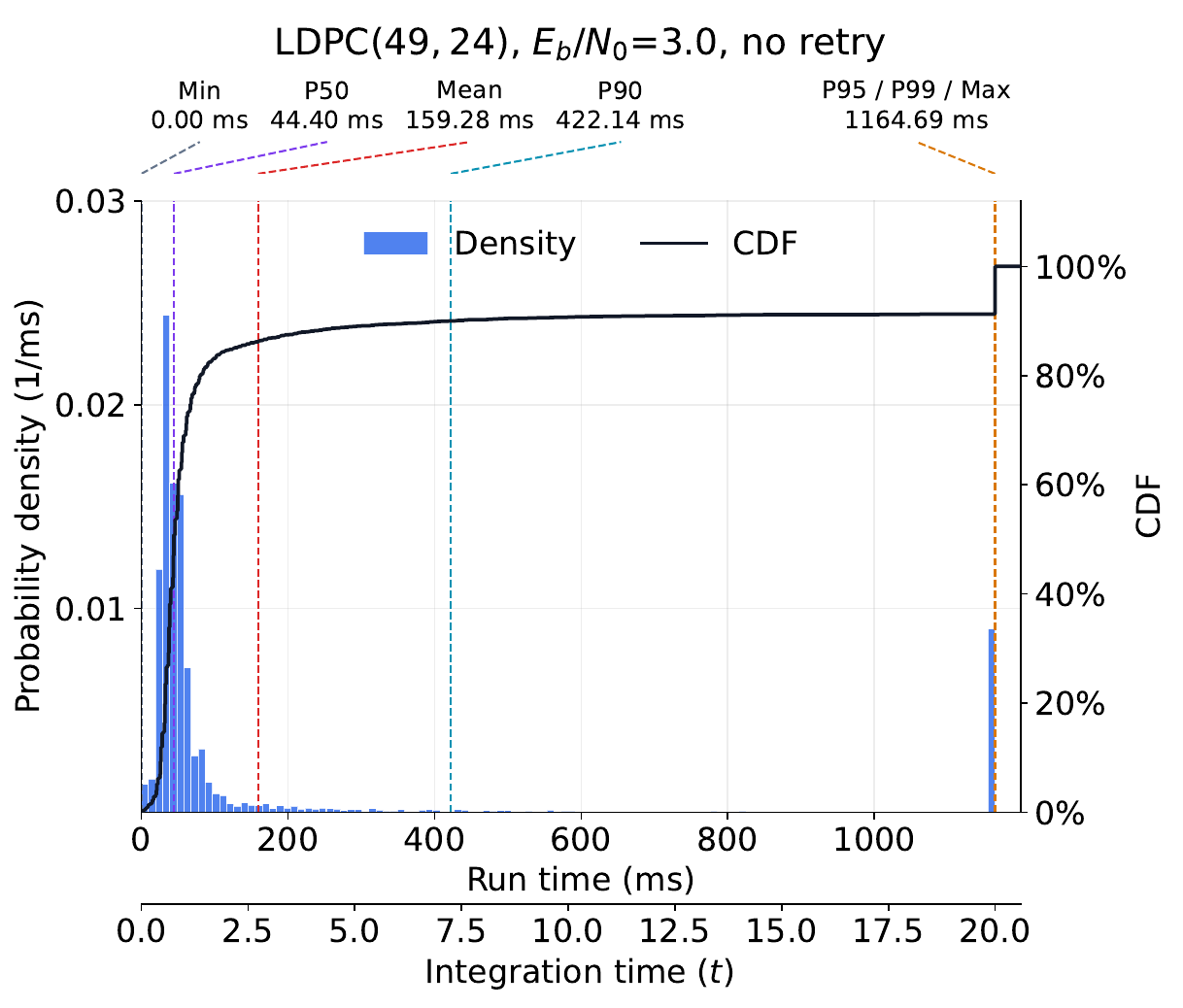}
        \includegraphics[width=.327\linewidth]{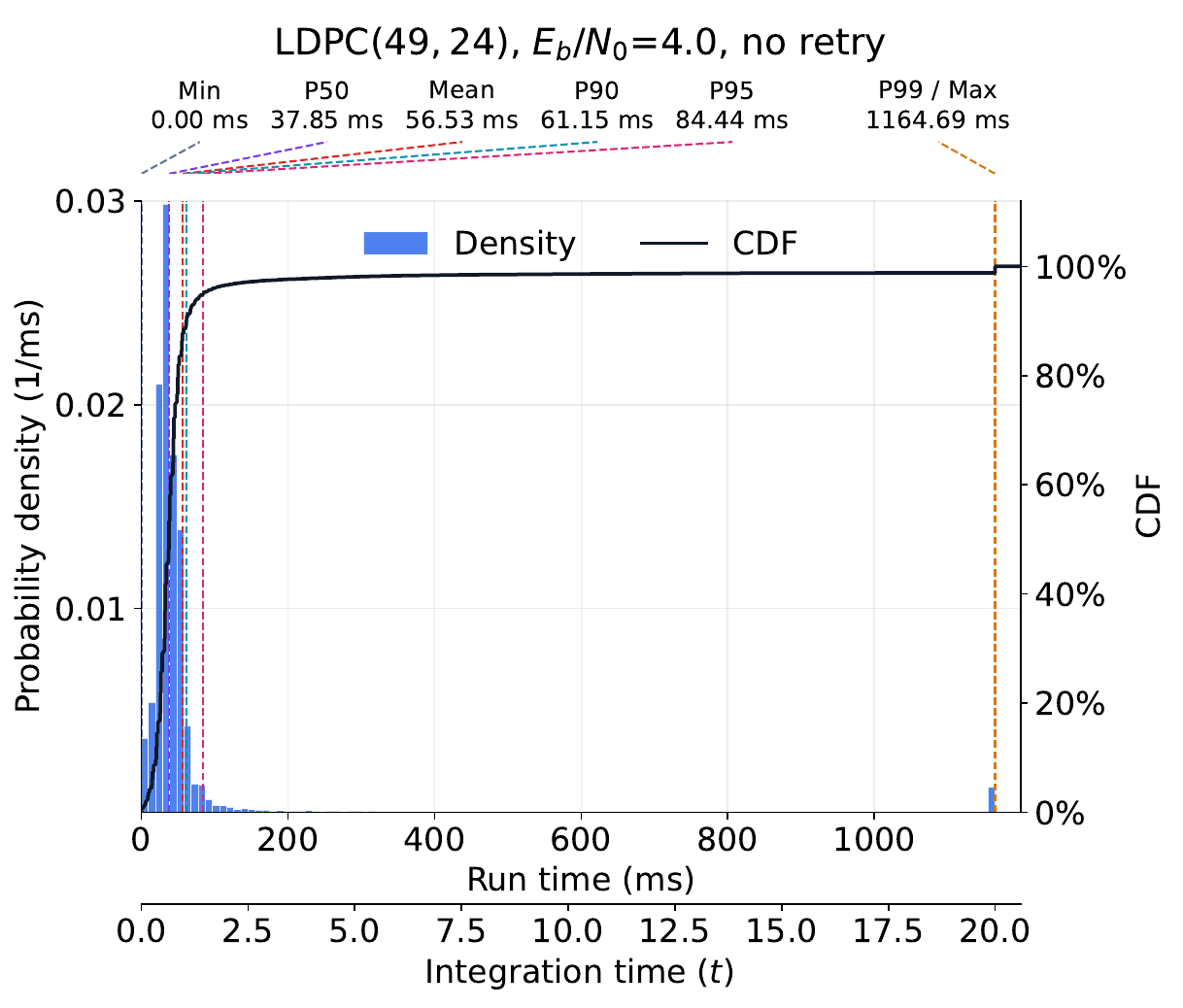}
        \caption{
        Inference-time distributions for LDPC$(49,24)$.}
        \vspace{0. in}
    \end{subfigure}
    \begin{subfigure}{1\linewidth}
        \centering
        \includegraphics[width=.327\linewidth]{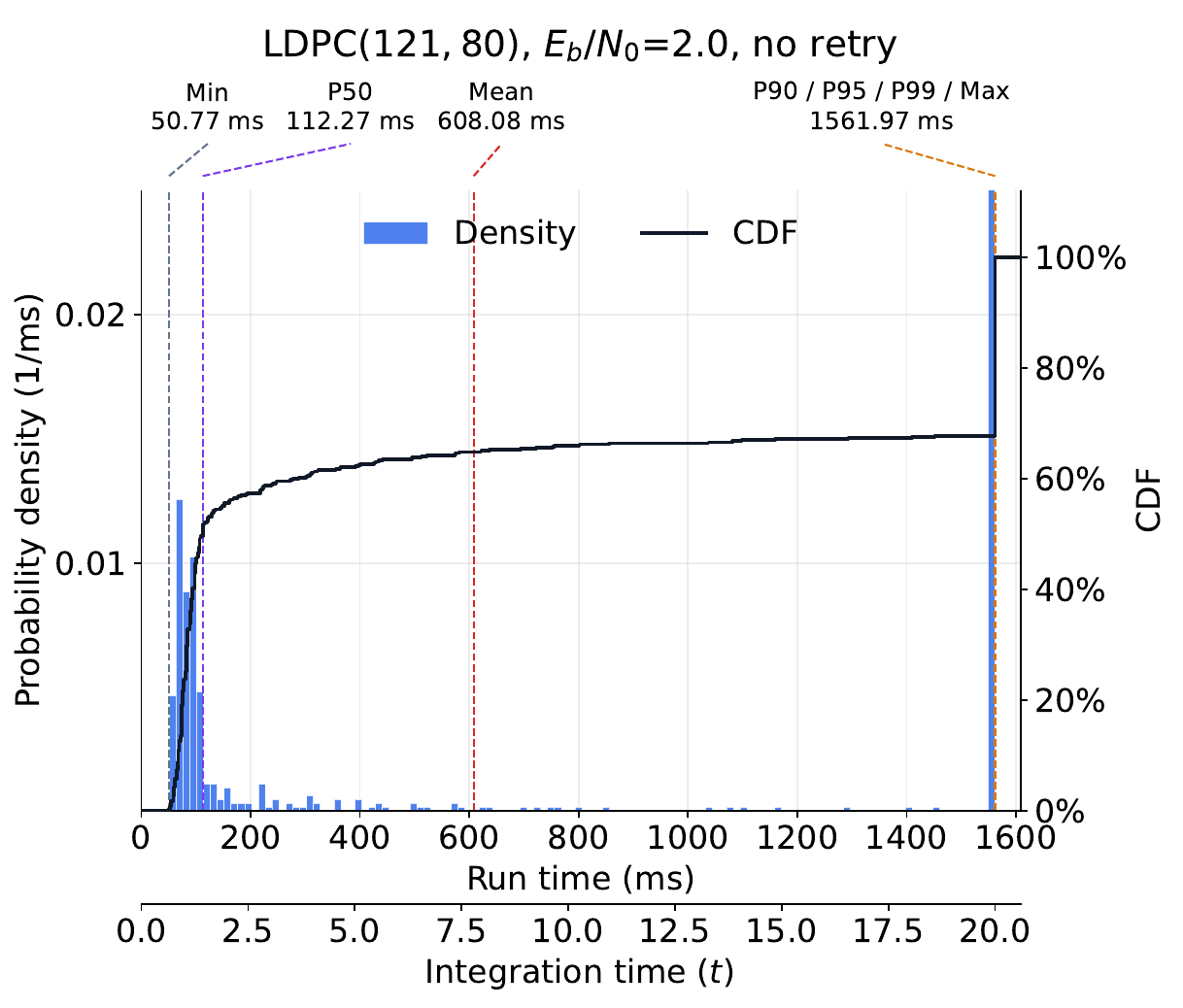}
        \includegraphics[width=.327\linewidth]{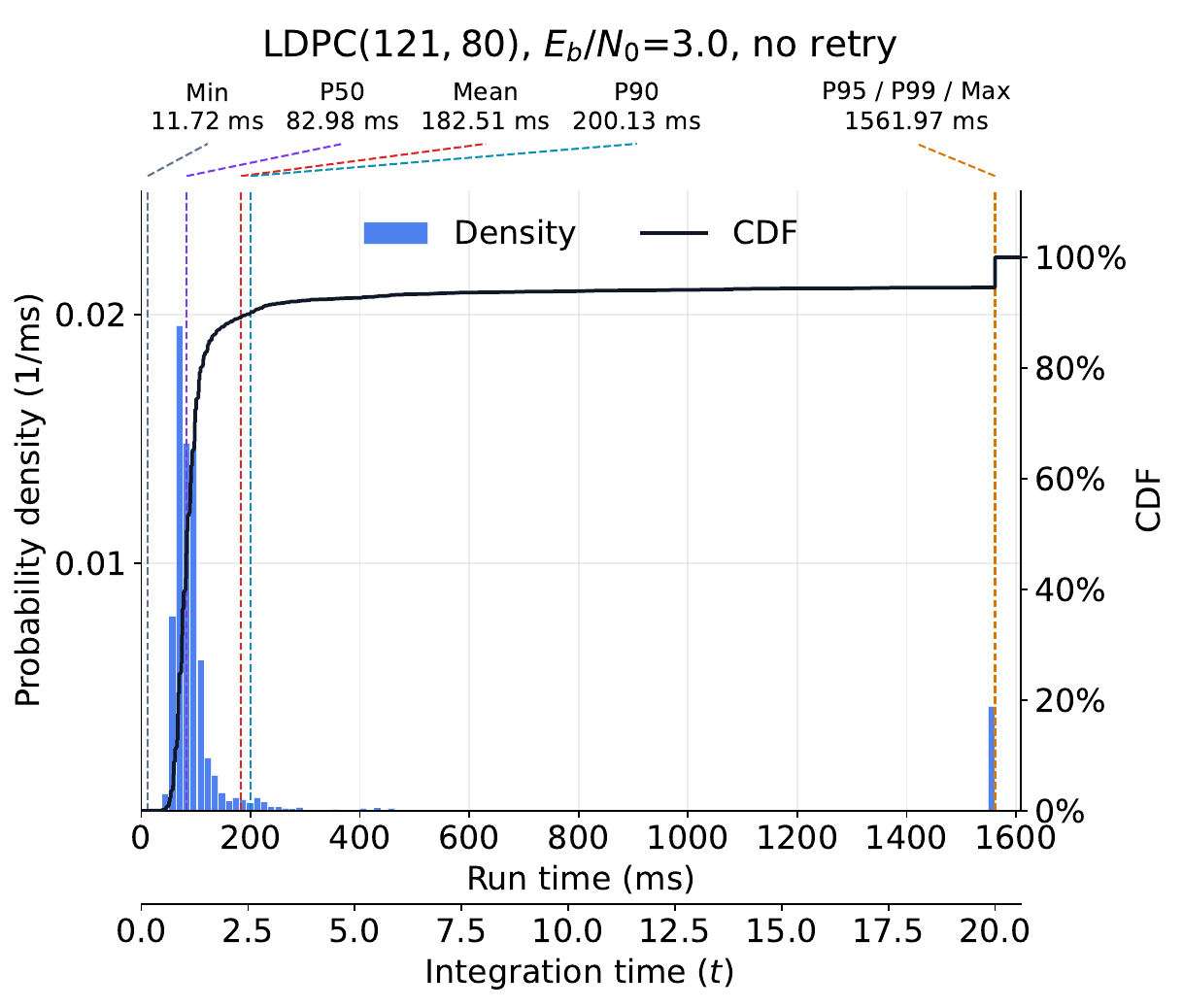}
        \includegraphics[width=.327\linewidth]{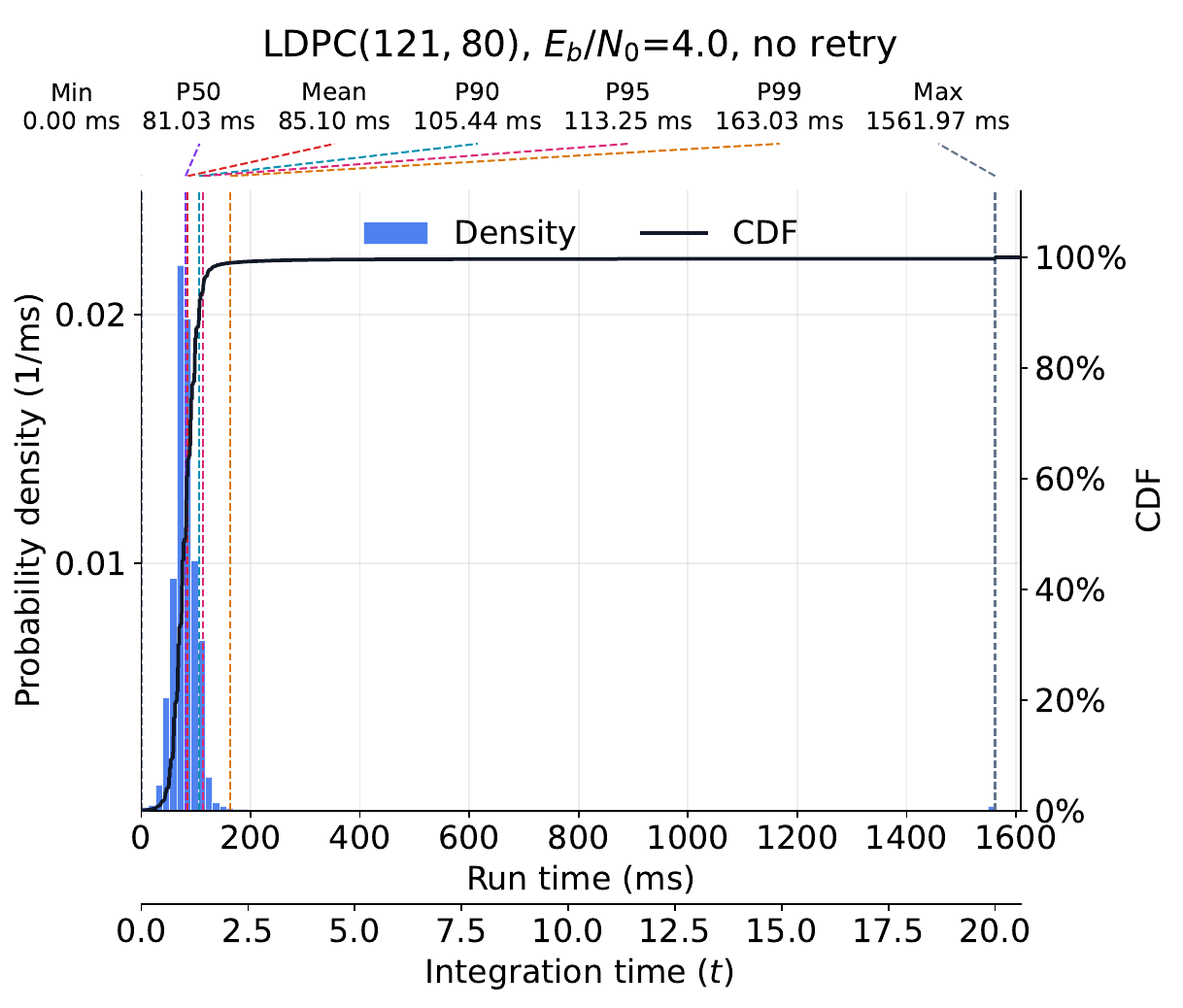}
        \caption{
          Inference-time distributions for LDPC$(121,80)$.}
    \end{subfigure}
    \caption{Distributions of per-codeword inference time for BeliefFlow
            without retry decoding.
            In each row, panels correspond to
            $E_b/N_0\in\{2,3,4\}\,\mathrm{dB}$ from left to right.}\label{fig:latency-noretry}
\end{figure}

\begin{figure}[htbp!]
    \centering
    \begin{subfigure}{1\linewidth}
        \centering
        \includegraphics[width=.327\linewidth]{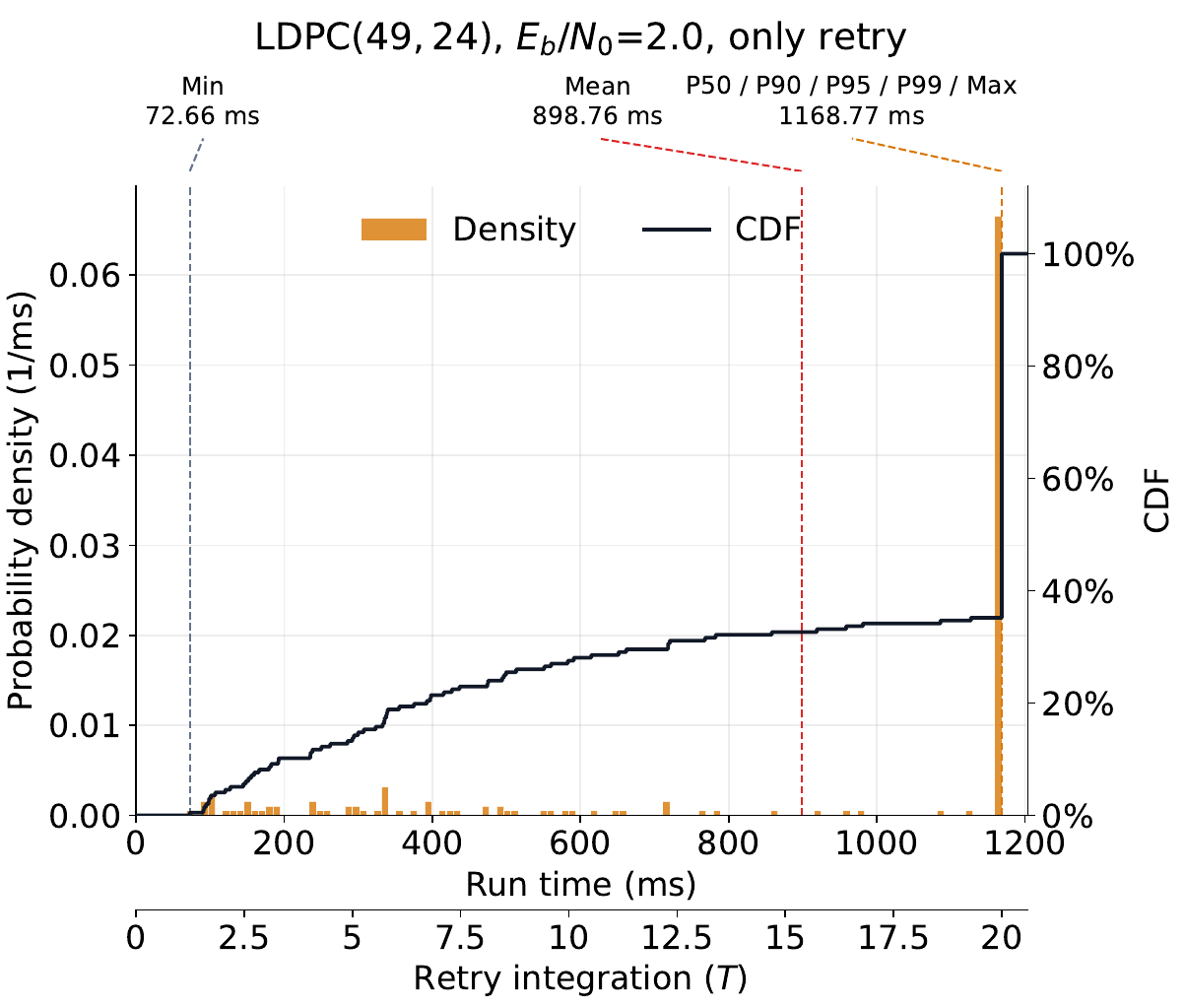}
        \includegraphics[width=.327\linewidth]{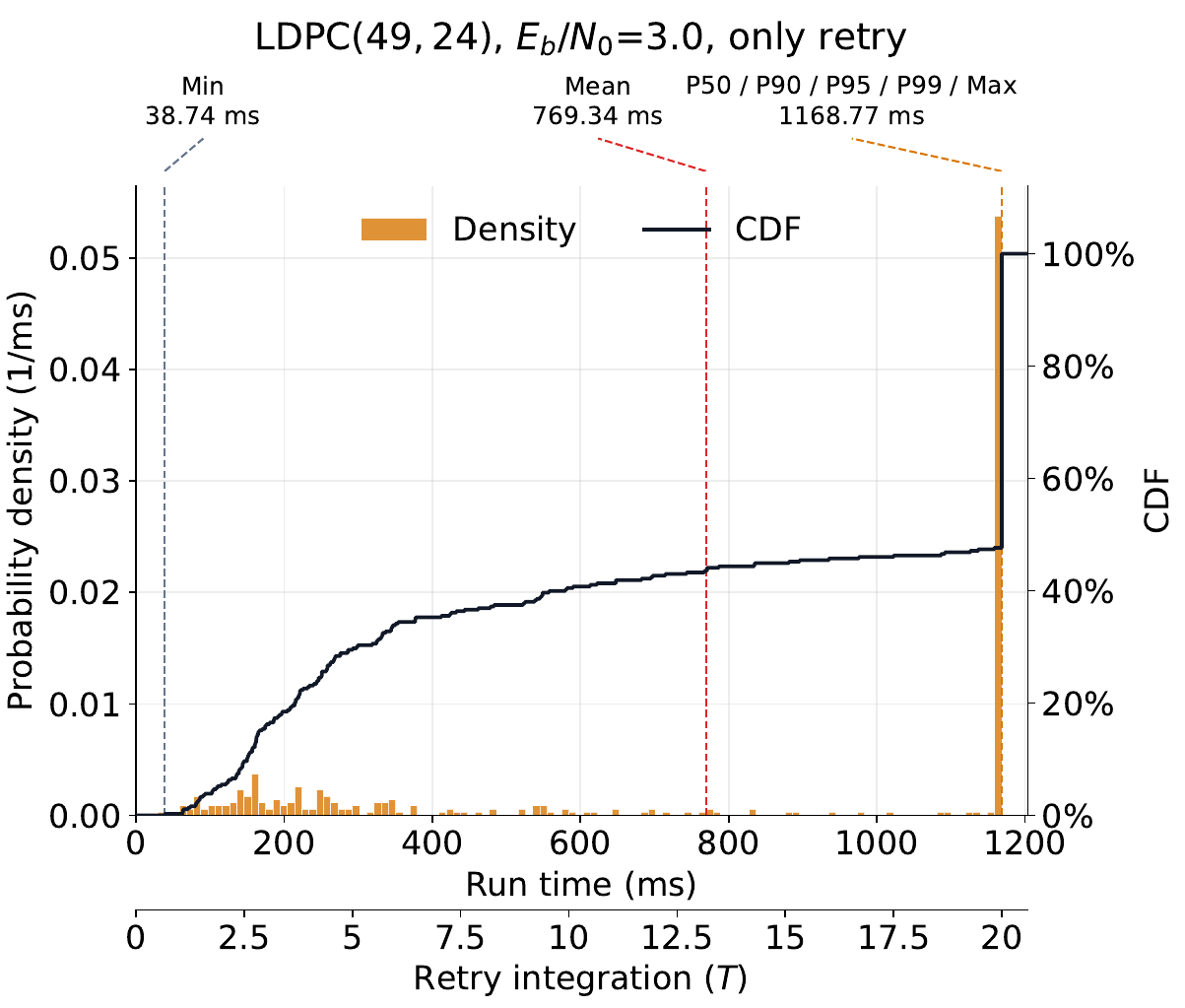}
        \includegraphics[width=.327\linewidth]{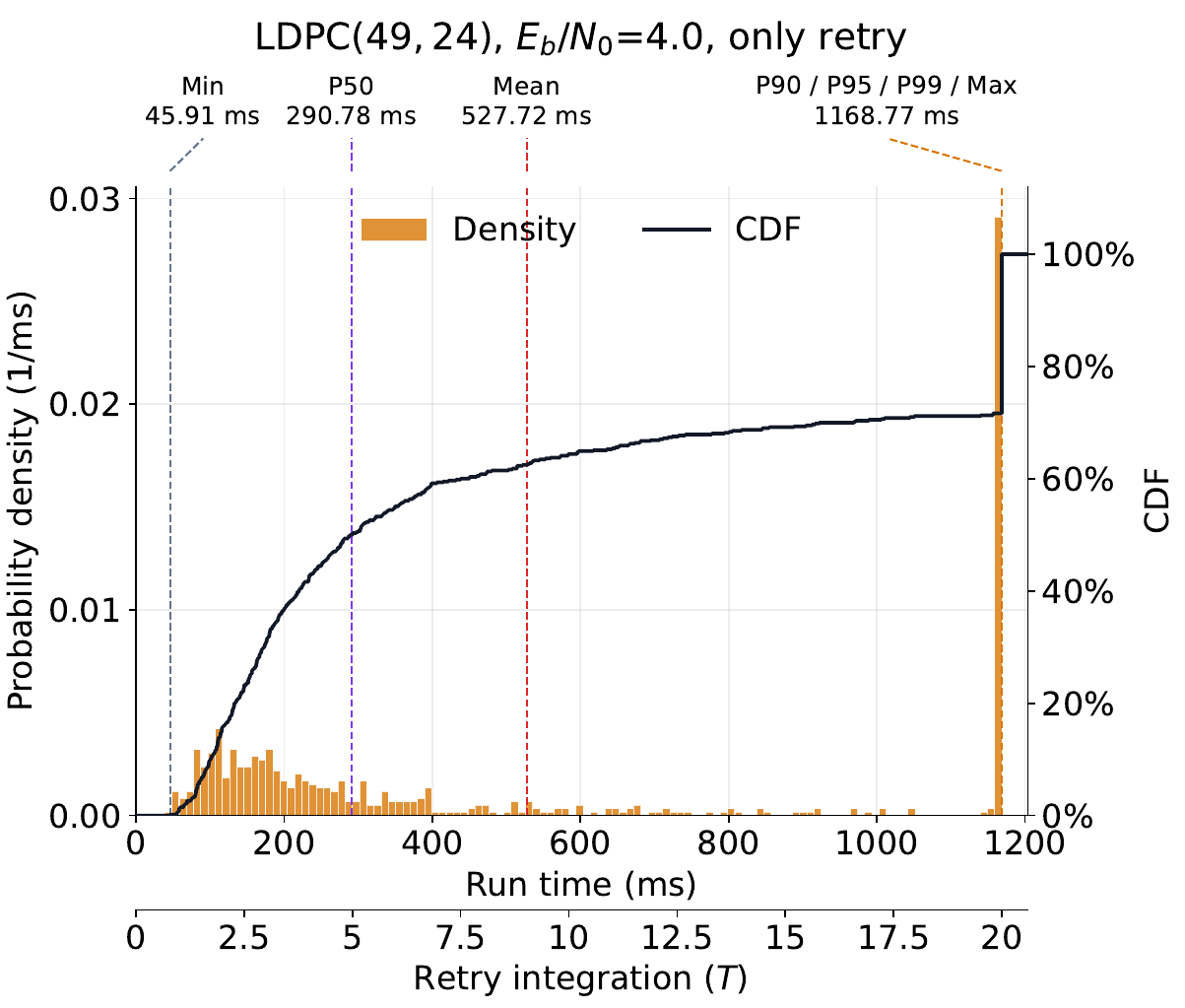}
        \caption{
        Inference-time distributions for LDPC$(49,24)$.}
        \vspace{-0.0 in}
    \end{subfigure}
    \begin{subfigure}{1\linewidth}
        \centering
        \includegraphics[width=.327\linewidth]{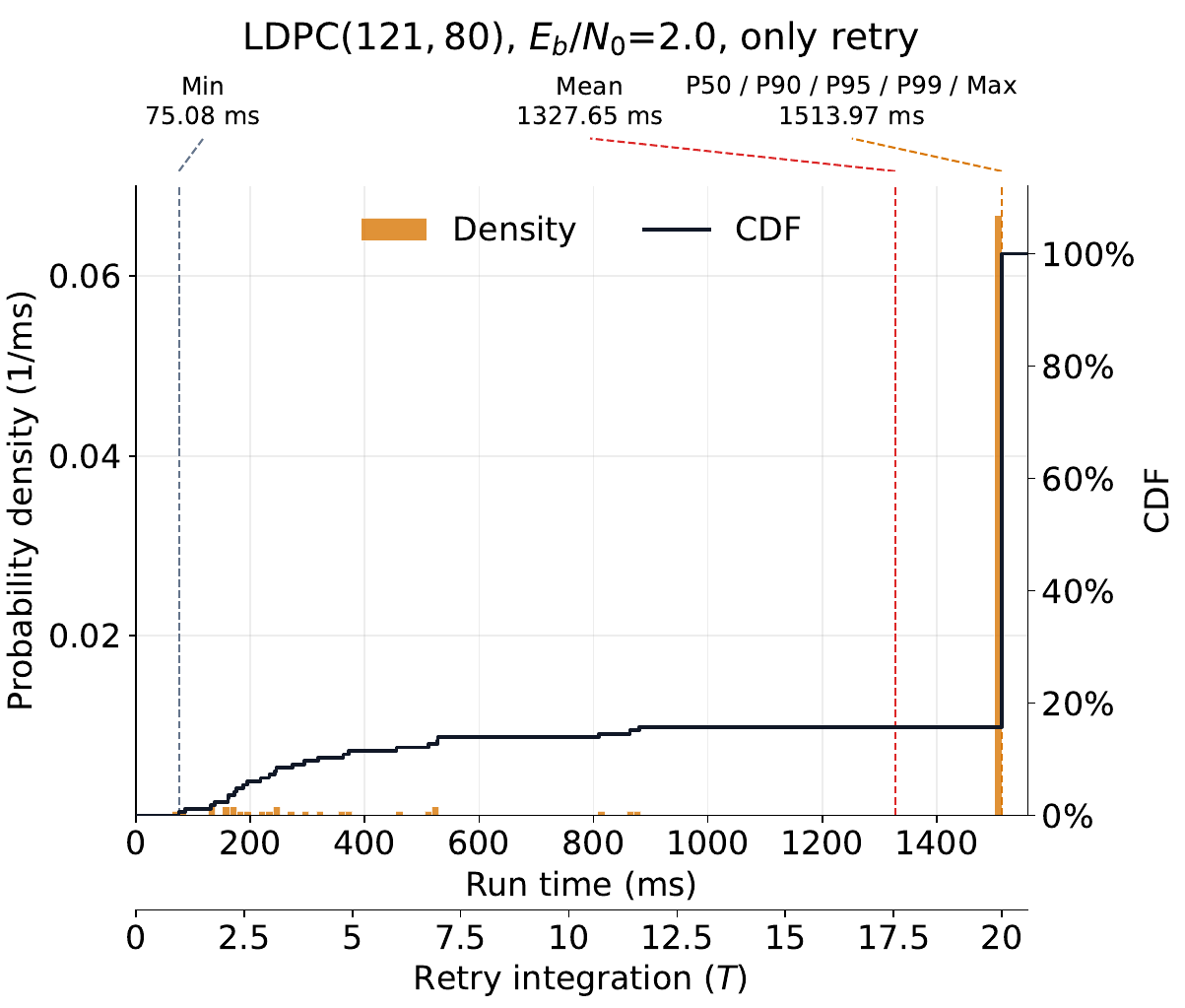}
        \includegraphics[width=.327\linewidth]{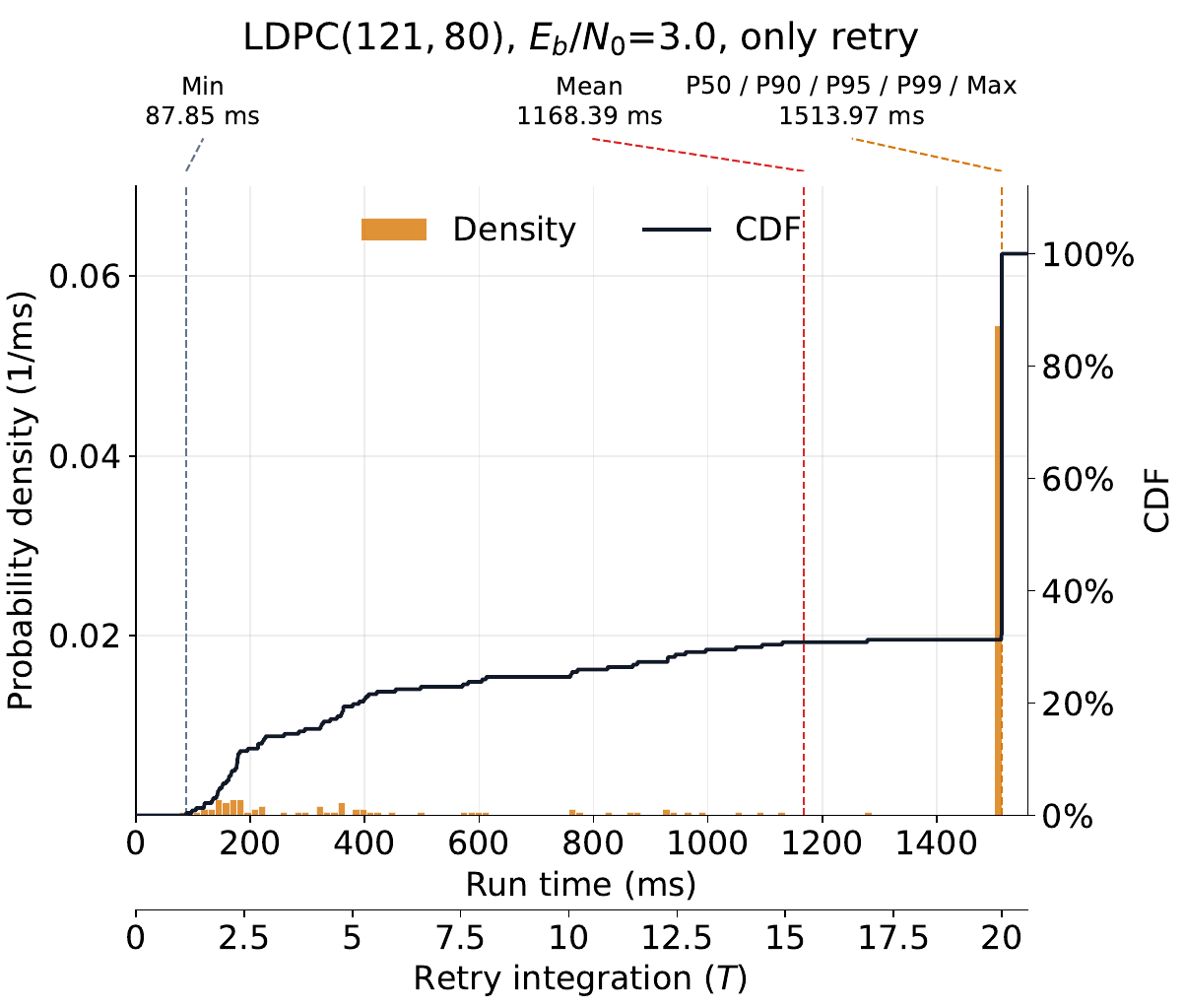}
        \includegraphics[width=.327\linewidth]{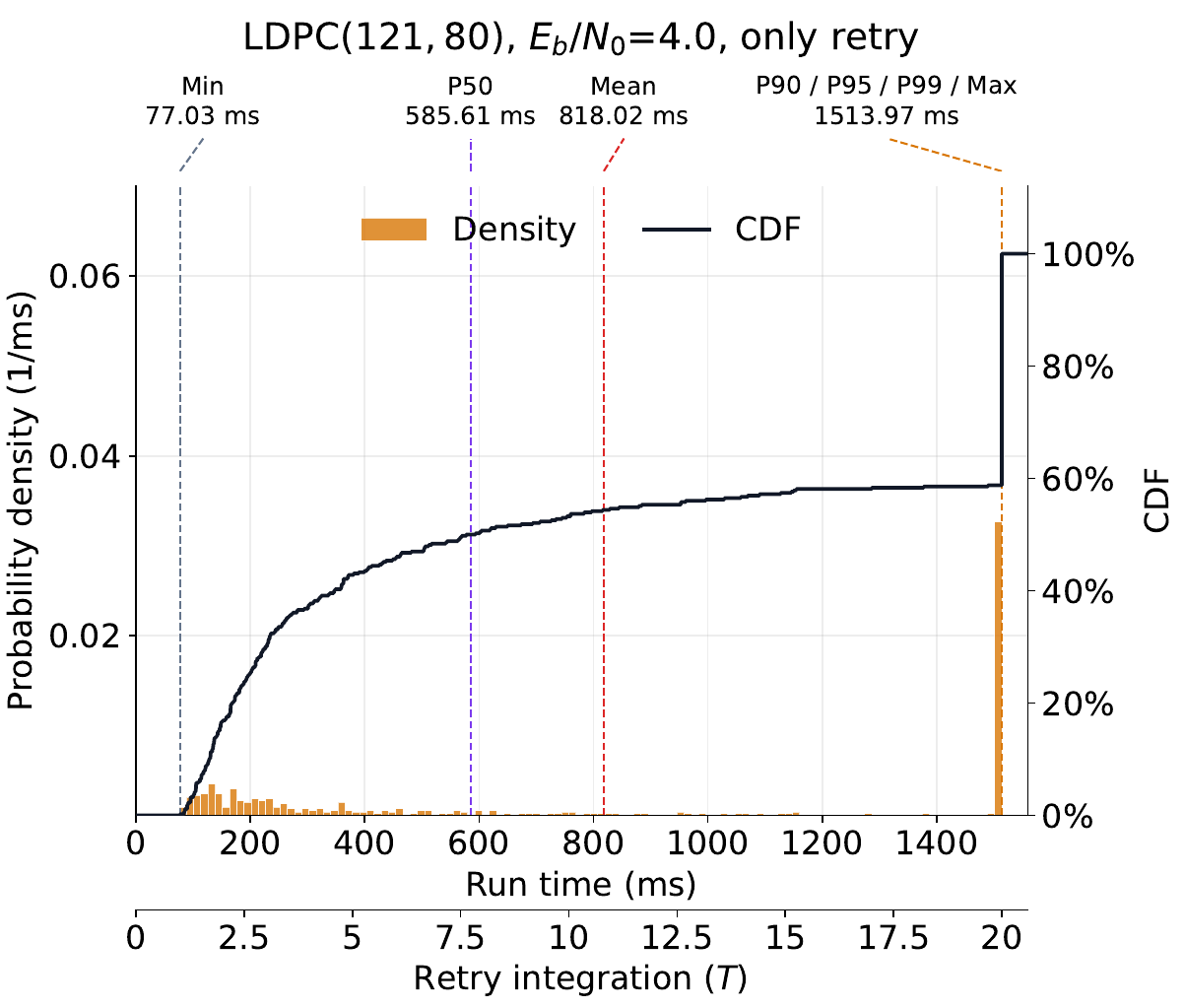}
        \caption{
          Inference-time distributions for LDPC$(121,80)$.}
    \end{subfigure}
    \caption{Distributions of retry-stage inference time for BeliefFlow,
    measured per retried codeword and excluding the initial-attempt time.
    In each row, panels correspond to
    $E_b/N_0=2$, $3$, and $4\,\mathrm{dB}$ from left to right.}
    \label{fig:latency-onlyretry}
\end{figure}

\begin{figure}[p]
    \centering
    \includegraphics[height=0.29\textheight,width=\linewidth,keepaspectratio]{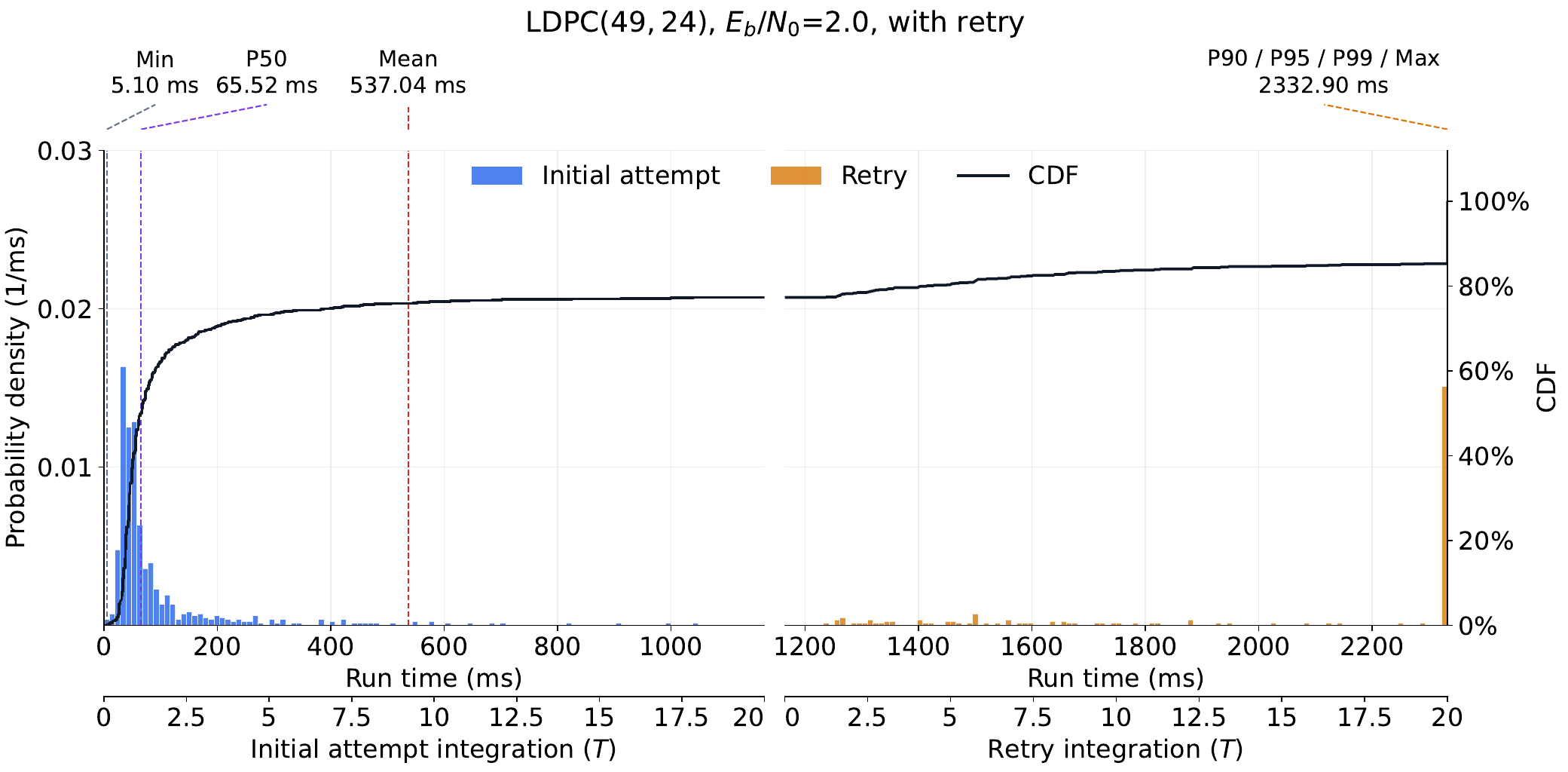}\par
    \includegraphics[height=0.29\textheight,width=\linewidth,keepaspectratio]{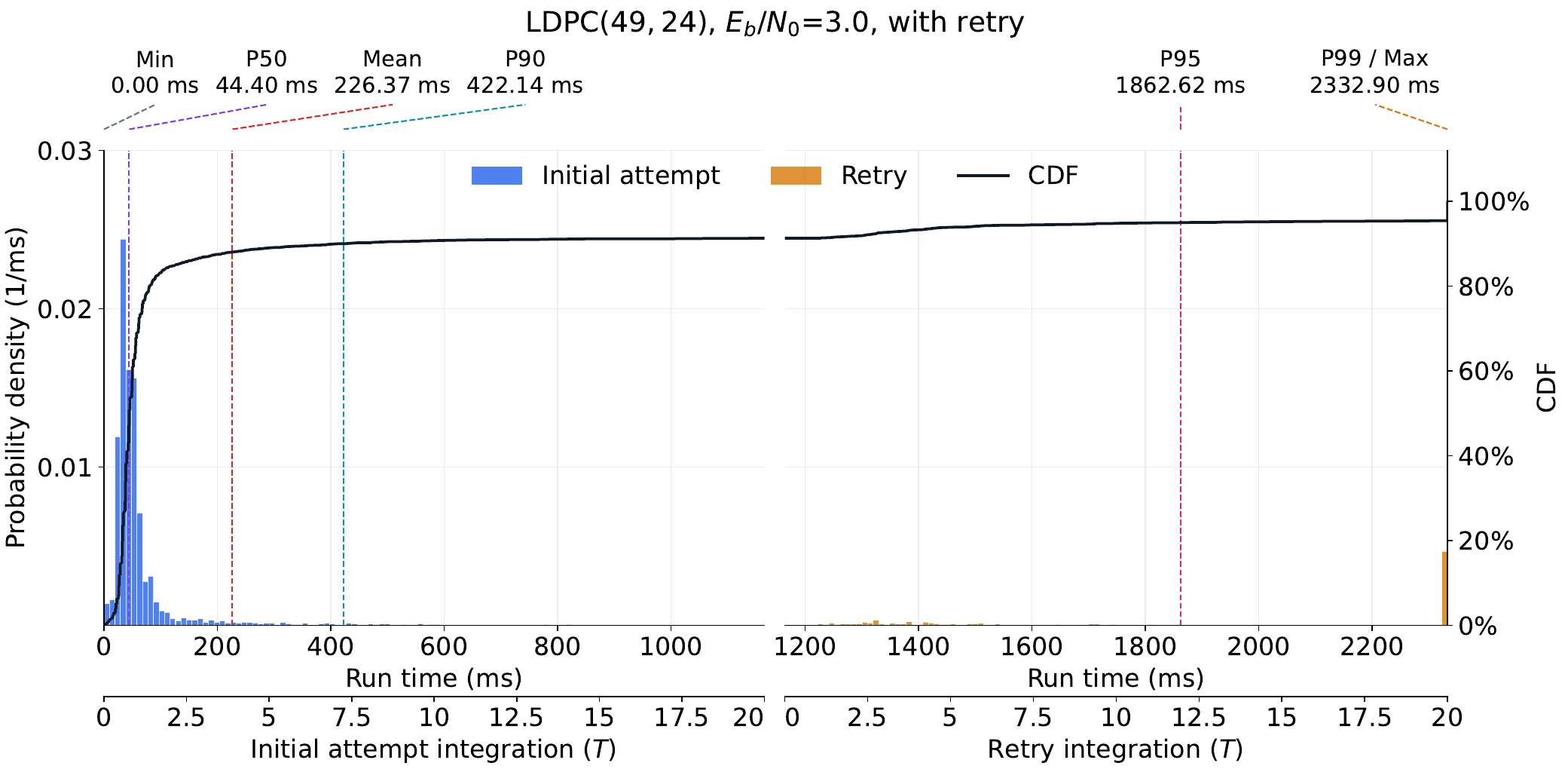}\par
    \includegraphics[height=0.29\textheight,width=\linewidth,keepaspectratio]{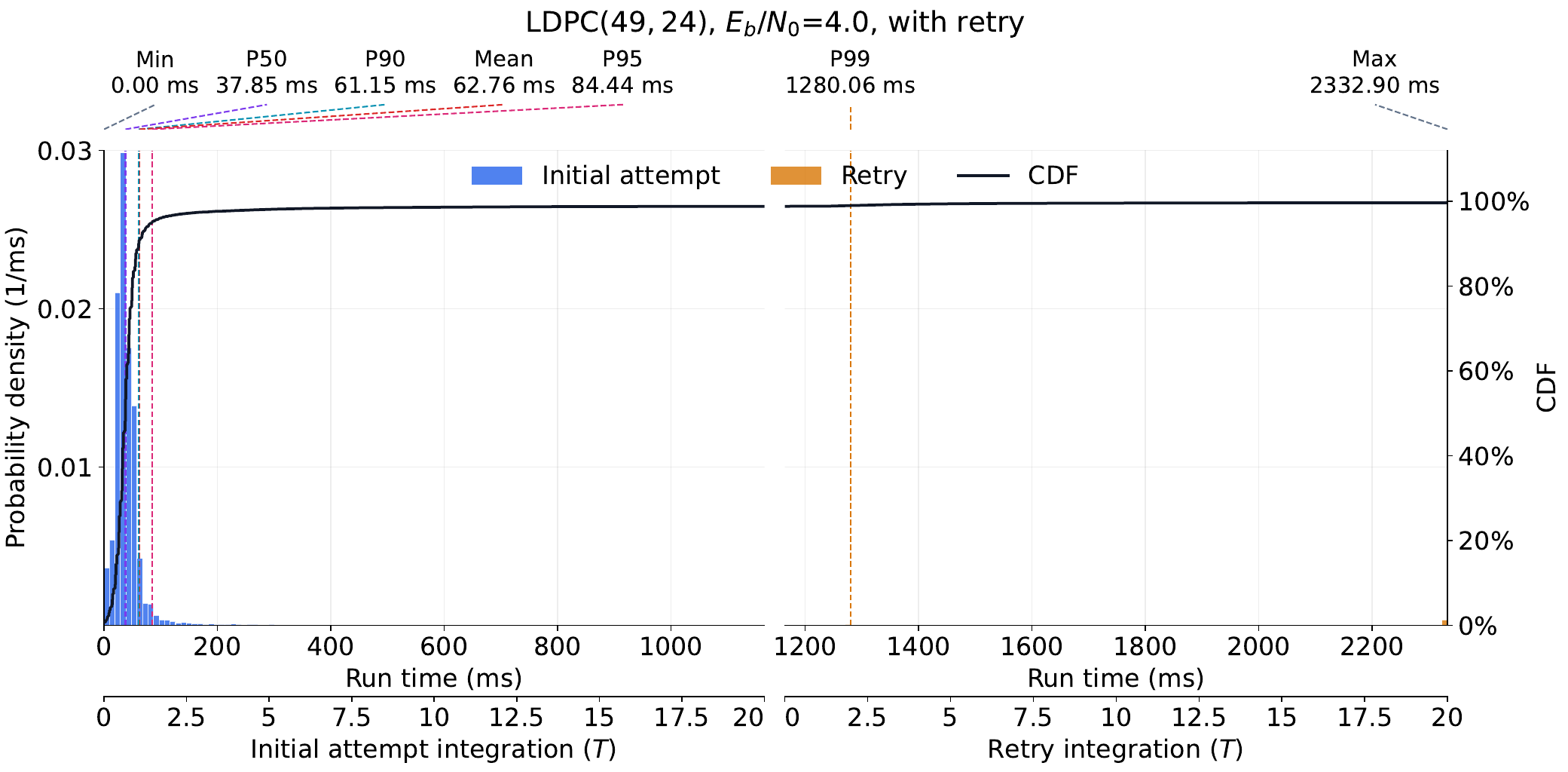}\par
    \caption{Distributions of per-codeword inference time for BeliefFlow
    with retry decoding on LDPC$(49,24)$.
    Panels correspond to $E_b/N_0\in\{2,3,4\}\,\mathrm{dB}$
    from top to bottom.}\label{fig:latency-retry24}
\end{figure}

\begin{figure}[p]
    \centering
    \includegraphics[height=0.29\textheight,width=\linewidth,keepaspectratio]{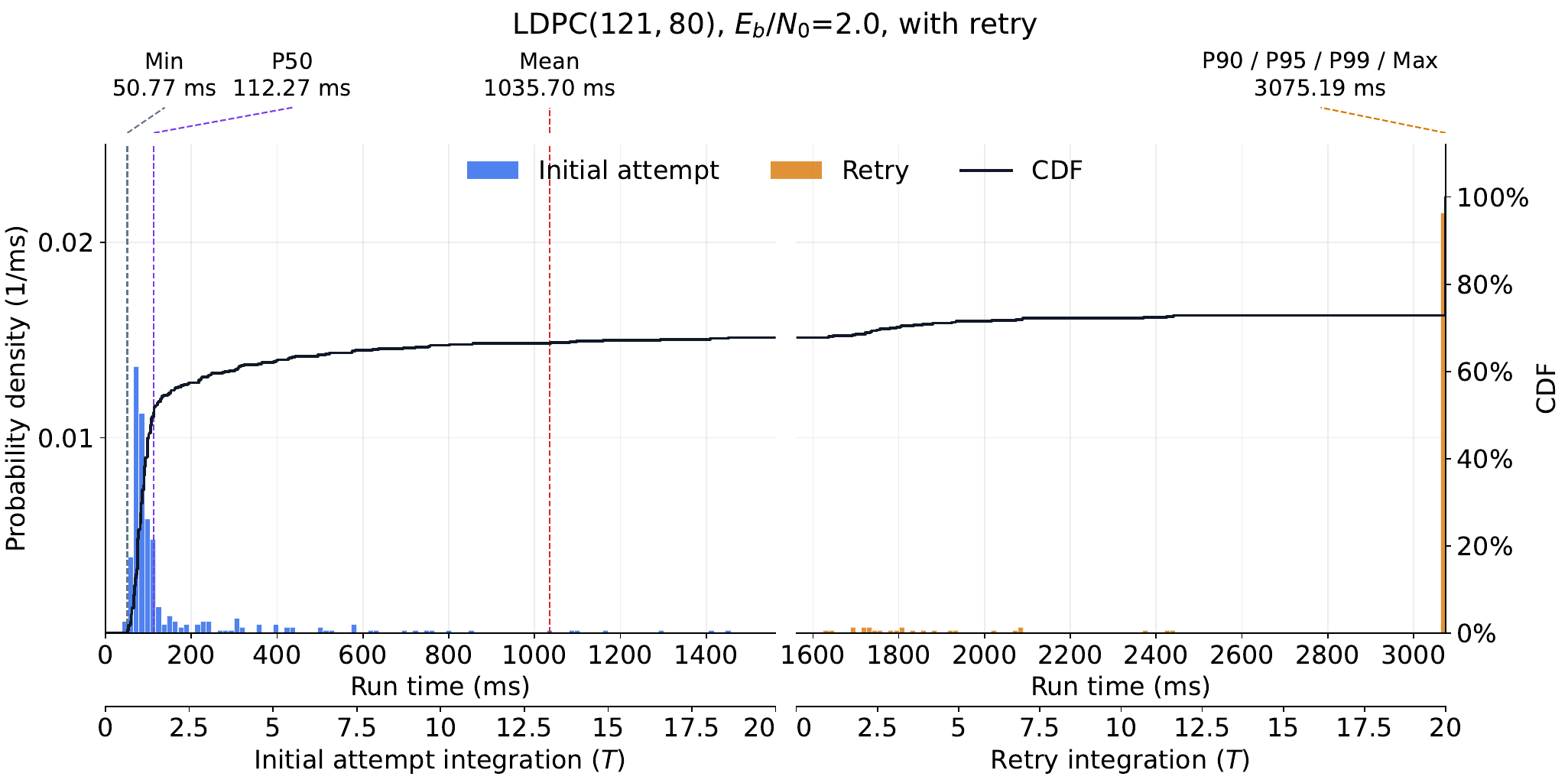}\par
    \includegraphics[height=0.29\textheight,width=\linewidth,keepaspectratio]{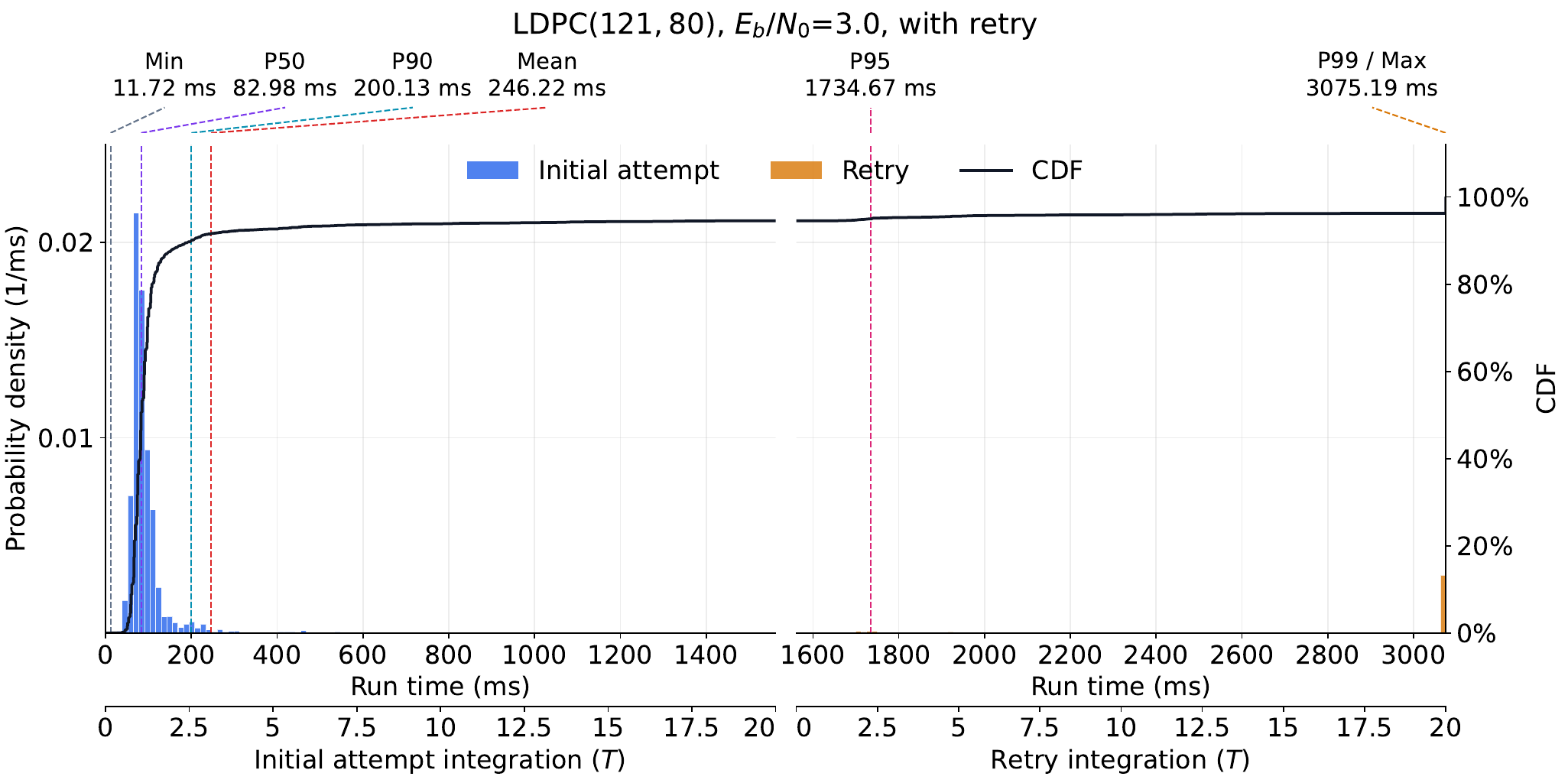}\par
    \includegraphics[height=0.29\textheight,width=\linewidth,keepaspectratio]{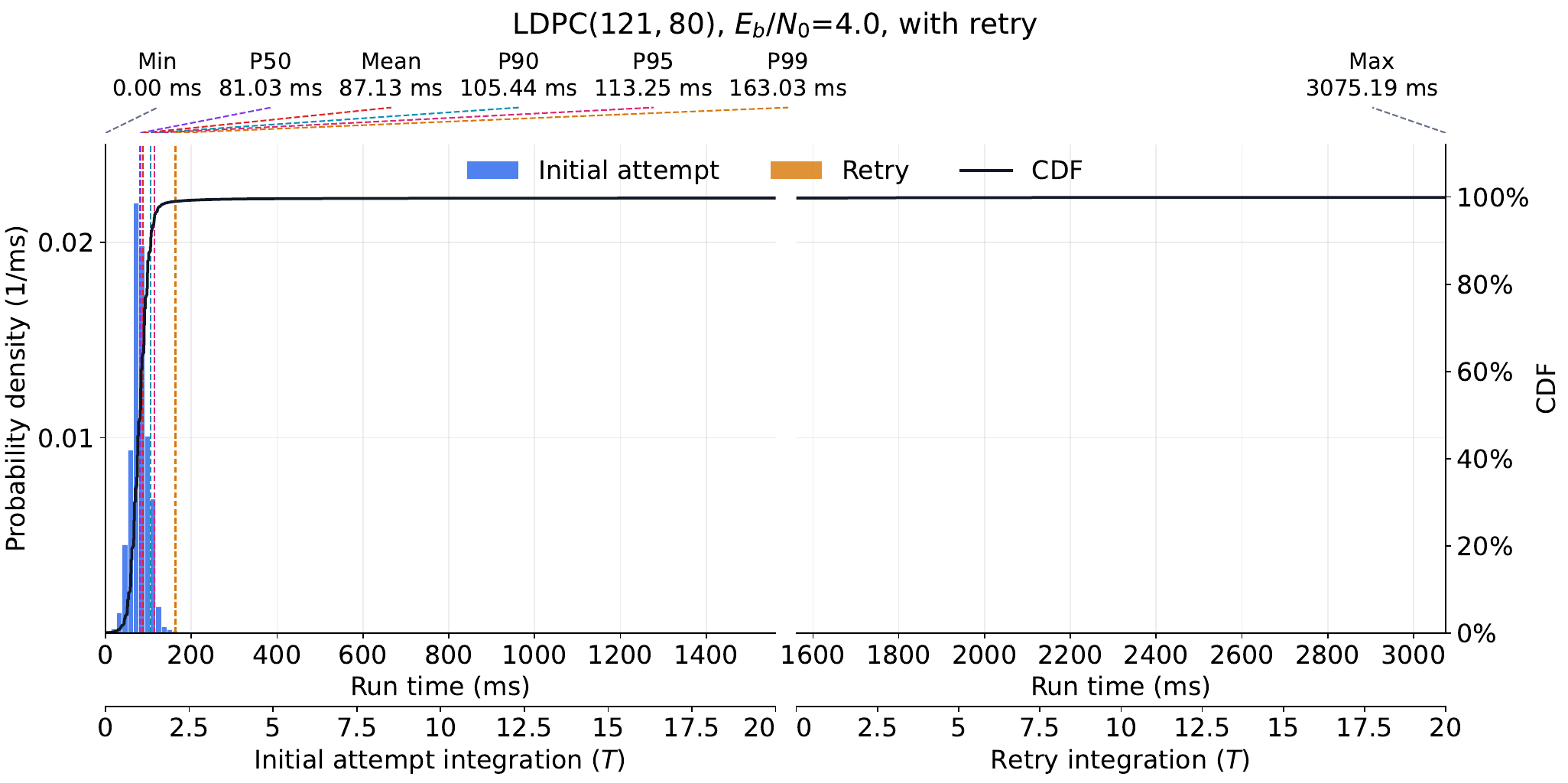}\par
    \caption{Distributions of per-codeword inference time for BeliefFlow
    with retry decoding on LDPC$(121,80)$.
    Panels correspond to $E_b/N_0\in\{2,3,4\}\,\mathrm{dB}$
    from top to bottom.}\label{fig:latency-retry80}
\end{figure}

To characterize inference-time variability and examine performance
at lower SNRs, we evaluate BeliefFlow on LDPC$(49,24)$ and
LDPC$(121,80)$ on an NVIDIA RTX 3090 GPU with batch size $1$ for first attempt
and batch size $N_{\mathrm{retry}}=256$ for retry decoding.
The inference-time distributions without retry decoding are shown
in \cref{fig:latency-noretry}.
\Cref{fig:latency-onlyretry} shows the retry-only inference-time
distributions for codewords that enter retry decoding.
The overall per-codeword inference-time distributions, including
the initial attempt and any retries, are shown in
\cref{fig:latency-retry24,fig:latency-retry80}.
The time distributions are estimated from logged integration durations using
separately measured runtime-per-duration calibration factors for batch sizes 1 and 256.

As shown in \cref{fig:latency-noretry}, initial decoding attempts
either terminate early after passing the parity-and-confidence test
in \cref{eq:pcs} or reach the maximum integration horizon.
Samples that terminate early are typically concentrated at shorter
inference times.
Together with the results in \cref{tab:integration-time},
this observation suggests that shortening the integration horizon
may reduce inference cost with a modest loss in decoding performance.
For the retry stage alone, \cref{fig:latency-onlyretry} shows that
inference times cluster at the value corresponding to the maximum
integration horizon, particularly at higher SNRs.

To further illustrate the inference cost of retry decoding,
we present the inference-time distributions with retries in
\cref{fig:latency-retry24,fig:latency-retry80}.
The inference time and integration time associated with retries
are highlighted in orange.
These figures suggest that, especially at higher SNRs,
most of the inference time is wasted waiting for unsuccessful
decoding attempts to reach the maximum integration horizon.
We therefore expect substantial scope for tuning both the
initial-attempt and retry integration horizons to further reduce
overall inference cost and even improve decoding performance.

Moreover, hyperparameters such as the retry batch size
$N_{\mathrm{retry}}$ and the candidate-count stopping threshold
$K$ (set to $20$ here) can be optimized to reduce inference cost.
As retry decoding is not the primary focus of this work,
we leave these optimizations to future work.

\clearpage

\subsubsection{Inference-time comparison with existing methods}\label{app:inference-time-comparison}

\begin{table}[htbp!]
  \centering
  \caption{Decoding performance and inference cost at
  $E_b/N_0=4\,\mathrm{dB}$.
  OSD-$p$ denotes order-$p$ ordered statistics decoding.
  ``With retry'' includes the initial attempt. BeliefFlow uses
  $B=256$ parallel retry trajectories; NMS executes retries sequentially until $K=20$ parity-valid candidates
  have been collected or the attempt budget is exhausted.}
  \label{tab:inference-cost}
  \small
  \setlength{\tabcolsep}{3pt}
  \definecolor{costshade}{RGB}{242,244,247}
  \sisetup{
    mode = math,
    detect-weight = true,
    exponent-mode = input,
    exponent-product = \times,
    round-mode = none,
    table-auto-round = false,
    group-digits = none,
    tight-spacing = true,
    table-align-exponent = false,
    table-number-alignment = center
  }
  \resizebox{0.84\linewidth}{!}{%
  \begin{tabular}{r*{5}{S[table-format=1.2e-1]}}
    \toprule
    & & \multicolumn{2}{c}{Time (ms/cw)} & & \\
    \cmidrule(lr){3-4}
    Method
    & {BER}
    & {Initial attempt}
    & {With retry}
    & {Memory (MB)}
    & {GOps/cw} \\
    \midrule
    &\multicolumn{5}{c}{LDPC$(49,24)$} \\
    \addlinespace[2pt]
    OSD-1
    & 3.88E-04 & 3.22E-02 &  & 9.32E-03 & 1.38E-05 \\
    BP-200 OSD-1
    & 5.79E-04 & 7.47E-02 &  & 1.33E-02 & 1.62E-05 \\
    NMS-200
    & 1.82E-3 & 2.00e-2 &  & 6.59e-3 & 1.45e-5 \\
    NMS-200 (retry)
    & 1.96E-04 & 2.00e-2 & 7.85e-1 & 8.91e-3 & 1.15e-3 \\
    \cmidrule(lr){1-6}
    SB-ECC
    & 4.35E-04 & 1.76E+01 &  & 1.43E+01 & 5.26E-01 \\
    BF (RK4, $\Delta t=0.1$, no retry)
    & 6.19E-04 & 5.65E+01 &  & 1.37E+01 & 3.80E+00 \\
    BF (RK4, $\Delta t=0.1$, retry)
    & 3.00E-04 & 5.65E+01 & 6.28E+01 & 7.59E+02 & 4.97E+02 \\
    \midrule
    &\multicolumn{5}{c}{LDPC$(121,80)$} \\
    \addlinespace[2pt]
    OSD-2
    & 1.89E-05 & 1.75E-01 &  & 1.60E-02 & 1.08E-04 \\
    BP-200 OSD-3
    & 3.25E-05 & 1.53E-01 &  & 2.56E-02 & 3.25E-05 \\
    NMS-200
    & 2.91e-4 & 3.02e-2 &  & 1.60e-2 & 2.22e-5 \\
    NMS-200 (retry)
    & 1.76e-5 & 3.02e-2 & 8.72e-1 & 1.96e-2 & 8.14e-4 \\
    \cmidrule(lr){1-6}
    SB-ECC
    & 1.45E-04 & 2.02E+01 &  & 1.54E+01 & 1.04E+00 \\
    BF (RK4, $\Delta t=0.1$, no retry)
    & 1.45E-04 & 8.51E+01 &  & 2.52E+01 & 1.21E+01 \\
    BF (RK4, $\Delta t=0.1$, retry)
    & 4.42E-05 & 8.51E+01 & 8.71E+01 & 2.35E+03 & 2.88E+02 \\
    \bottomrule
  \end{tabular}%
  }
\end{table}

We compare BeliefFlow with the SOTA neural decoder
SB-ECC and conventional OSD, BP-OSD, and NMS decoders in terms of
inference cost and memory usage.

For inference-cost evaluation, we run SB-ECC with $10$ decoding steps.
We train the model ourselves using the authors' implementation,
as pretrained weights were unavailable.
The BER values are taken from the original paper~\citep{helvits2026score},
whereas runtime, memory usage, and operation counts are measured
using our locally trained model.
For the short codes, OSD orders are chosen to obtain BERs
of the same order of magnitude as the default BeliefFlow
configuration with retry decoding.
For NMS, we use the settings described in \cref{app:perturbation-bp-comparison},
with at most $200$ iterations per decoding attempt.
The ``With retry'' configuration allows up to $256$ decoding attempts.
No search-window restriction is imposed on either OSD or BP-OSD
in these inference-cost experiments.
The reference BeliefFlow configuration uses RK4 integration
with a step size of $\Delta t=0.1$.
Specifically, we use OSD-1 and BP-200 OSD-1 for LDPC$(49,24)$,
and OSD-2 and BP-200 OSD-3 for LDPC$(121,80)$.
The BP stage of BP-OSD uses at most $200$ iterations.

BeliefFlow and SB-ECC run on an NVIDIA RTX 3090 GPU,
whereas OSD, BP-OSD, and NMS run on an Intel Xeon Silver 4215R
CPU at $3.20\,\mathrm{GHz}$.
OSD, BP-OSD, and NMS are implemented in C++ with Python wrappers.
NMS retries are executed sequentially.
The neural decoders process one received codeword at a time.
BeliefFlow processes retry trajectories in parallel with a batch
size of $256$.
For BeliefFlow, the ``With retry'' inference time includes both the initial attempt
and the parallel retry batch.
Larger batches may improve throughput and reduce amortized
inference time per codeword when GPU memory permits.

We report operation counts in GOps/cw ($10^9$ operations per codeword).
These counts include floating-point operations for SB-ECC and BeliefFlow,
and both floating-point and integer operations for OSD and BP-OSD.
For BeliefFlow with retries, the counts include operations
from all retry trajectories.

Memory usage denotes peak GPU memory usage during inference
for SB-ECC and BeliefFlow, and peak allocated RAM for OSD, BP-OSD, and NMS.
For SB-ECC and BeliefFlow without retries, GPU memory is measured
with an inference batch size of $1$.
For BeliefFlow with retries, the measurement uses an initial-attempt
batch size of $1$ and a parallel retry batch size of $256$.

The results for LDPC$(49,24)$ and LDPC$(121,80)$ at
$E_b/N_0=4\,\mathrm{dB}$ are summarized in
\cref{tab:inference-cost}.
On both codes, the OSD-based implementations have lower
measured runtime, memory usage, and reported operation counts
than the neural decoders.
This is consistent with OSD being particularly well suited
to short block codes, for which near-ML performance can be
achieved with manageable search complexity.
Compared with SB-ECC, the default BeliefFlow configuration (RK4, $\Delta t=0.1$, retry)
achieves lower BER on both codes but requires more inference
time and operations.

\begin{table}[htbp!]
  \centering
  \caption{Decoding performance and inference cost on longer codes
  at $E_b/N_0=4\,\mathrm{dB}$.
  OSD-$p$ denotes order-$p$ ordered statistics decoding.
  ``With retry'' includes the initial attempt and batched retry decoding
  with $B=128$ parallel trajectories.}
  \label{tab:long-code-inference-cost}
  \small
  \setlength{\tabcolsep}{3pt}
  \definecolor{costshade}{RGB}{242,244,247}
  \sisetup{
    mode = math,
    detect-weight = true,
    exponent-mode = input,
    exponent-product = \times,
    round-mode = none,
    table-auto-round = false,
    group-digits = none,
    tight-spacing = true,
    table-align-exponent = false,
    table-number-alignment = center
  }
  \resizebox{0.84\linewidth}{!}{%
  \begin{tabular}{r*{5}{S[table-format=1.2e-1]}}
    \toprule
    & & \multicolumn{2}{c}{Time (ms/cw)} & & \\
    \cmidrule(lr){3-4}
    Method
    & {BER}
    & {Initial attempt}
    & {With retry ($B=128$)}
    & {Memory (MB)}
    & {GOps/cw} \\
    \midrule

    &\multicolumn{5}{c}{WRAN$(384,320)$} \\
    \addlinespace[2pt]
    OSD-2
    & 3.07E-04 & 1.17 & & 2.65E-02 & 1.57E-03 \\
    BP-200 OSD-2
    & 1.54E-04 & 7.10E-01 & & 5.62E-02 & 2.07E-04 \\
    \cmidrule(lr){1-6}
    BF (RK4, $\Delta t=0.1$, no retry)
    & 3.50E-04 & 1.79E+02 & & 8.72E+01 & 7.60E+01 \\
    BF (RK4, $\Delta t=0.1$, retry)
    & 1.82E-04 & 1.79E+02 & 1.96E+02 & 6.09E+03 & 9.84E+02 \\
    \midrule

    &\multicolumn{5}{c}{LDPC$(648,540)$} \\
    \addlinespace[2pt]
    OSD-3
    & 1.44E-04 & 5.90E+02 & & 6.03E-02 & 1.23E+00 \\
    BP-200 OSD-3
    & 2.38E-05 & 3.22E+00 & & 1.08E-01 & 5.51E-03 \\
    \cmidrule(lr){1-6}
    BF (RK4, $\Delta t=0.1$, no retry)
    & 9.30E-05 & 1.57E+02 & & 2.10E+02 & 1.84E+02 \\
    BF (RK4, $\Delta t=0.1$, retry)
    & 2.25E-05 & 1.57E+02 & 1.58E+02 & 1.22E+04 & 3.74E+02 \\
    \midrule
    &\multicolumn{5}{c}{LDPC$(1056,880)$} \\
    \addlinespace[2pt]
    OSD-3
    & 5.34E-04 & 3.44E+03 & & 1.09E-01 & 8.18E+00 \\
    BP-200 OSD-3
    & 4.68E-06 & 3.61E+00 & & 1.81E-01 & 6.26E-03 \\
    \cmidrule(lr){1-6}
    BF (RK4, $\Delta t=0.1$, no retry)
    & 1.50E-05 & 1.13E+02 & & 3.73E+02 & 2.33E+02 \\
    BF (RK4, $\Delta t=0.1$, retry)
    & 2.22E-06 & 1.13E+02 & 1.14E+02 & 1.69E+04 & 3.30E+02 \\
    \bottomrule
  \end{tabular}%
  }
\end{table}

We also extend the comparison to longer codes, including WRAN$(384,320)$,
LDPC$(648,540)$, and LDPC$(1056,880)$ at
$E_b/N_0=4\,\mathrm{dB}$, as reported in
\cref{tab:long-code-inference-cost}.
We use order-$2$ OSD for WRAN$(384,320)$ and order-$3$
OSD for the other two codes, both standalone and within BP-OSD.
Order-$4$ OSD is not evaluated on LDPC$(648,540)$
or LDPC$(1056,880)$ because of its large search space.
Increasing the OSD order from $3$ to $4$ is estimated
to increase the search cost by factors of approximately
$134$ and $220$, respectively.
Extrapolating from the measured order-$3$ runtimes gives
approximately $79$ and $757$ seconds per codeword
on our machine.
We therefore evaluate standalone order-$3$ OSD on these
two codes, despite its higher BER than BeliefFlow
with retry decoding.

As suggested in \cref{tab:long-code-inference-cost}, on LDPC$(648,540)$ and LDPC$(1056,880)$, standalone OSD
yields higher BER and longer measured runtime than
BeliefFlow with and without retry decoding.
For WRAN$(384,320)$, standalone OSD is faster but has higher BER than BeliefFlow with retry decoding.
BP-OSD is faster than BeliefFlow on all three codes,
whereas the lowest BER among the compared decoders is achieved by BP-OSD on WRAN$(384,320)$ and by BeliefFlow on
LDPC$(648,540)$ and LDPC$(1056,880)$.
BP-OSD retains the worst-case search cost of its OSD stage,
but invokes this stage only after a detected BP failure.
A two-stage decoder that applies BP first and invokes
BeliefFlow after a detected BP failure may likewise
reduce average inference cost.
\end{document}